\documentclass[11pt]{article}
\ifdefined\pdfinfoomitdate\pdfinfoomitdate=1\fi
\ifdefined\pdftrailerid\pdftrailerid{}\fi
\usepackage[a4paper,textwidth=166mm,textheight=249mm,top=23mm,footskip=12mm]{geometry}
\usepackage[T1]{fontenc}
\usepackage{times}
\usepackage{microtype,graphicx,booktabs,amsmath,amssymb,mathtools,amsthm,tikz}
\usepackage[font=small,labelfont=bf,labelsep=quad]{caption}
\usepackage[authoryear,round]{natbib}
\usepackage[unicode,bookmarksnumbered]{hyperref}
\makeatletter
\g@addto@macro\UrlBreaks{\do\a\do\b\do\c\do\d\do\e\do\f\do\0\do\1\do\2\do\3\do\4\do\5\do\6\do\7\do\8\do\9}
\makeatother
\newtheorem{theorem}{Theorem}

\newtheorem{corollary}[theorem]{Corollary}
\newtheorem{proposition}[theorem]{Proposition}
\newcommand{\E}{\mathbb E}
\newcommand{\PP}{\mathbb P}
\newcommand{\eps}{\varepsilon}
\newcommand{\cX}{\mathcal X}
\newcommand{\cF}{\mathcal F}
\newcommand{\cM}{\mathcal M}
\newcommand{\capS}{\beta_s}
\newcommand{\silent}{C_{\rm silent}}
\newcommand{\full}{C_{\rm full}}
\newcommand{\free}{C_{\rm any}}
\newcommand{\KL}{D_{\rm KL}}
\newcommand{\diff}{\mathcal D}
\newcommand{\ind}{\mathbf 1}
\newcommand{\pos}[1]{[#1]_+}
\definecolor{deep}{HTML}{155477}
\definecolor{rust}{HTML}{AC451F}
\definecolor{teal}{HTML}{00765C}

\hypersetup{pdftitle={The Cost of Selective Reporting under Limited Verification},pdfauthor={Yian Wang},colorlinks=true,linkcolor=deep,citecolor=teal,urlcolor=deep}
\allowdisplaybreaks[2]
\title{\bfseries The Cost of Selective Reporting\\under Limited Verification}
\author{Yian Wang\\\normalsize Guangzhou University}
\date{}
\begin{document}
\maketitle
\begin{abstract}
A search service can show a verifier one genuine match and leave a better one unreported. How often must the verifier consult a human if it can inspect only a few entries? We minimize consultations under a specified reporting rule and bound the error in each class under every reporting strategy. For independent, identically distributed items on finite alphabets, we characterize the least communication needed to attain the minimum consultation rate. A report can serve several records if the same verification rule is cheapest on each of them and the other reports remain safe to offer. This gives a linear program with set entropies as costs. For records with several matches we show how to test whether an arbitrarily weak signal about human and machine errors raises the required rate. Two search problems with the same entry frequencies, record entropy and cost without communication have limiting rates of 0.777 and 1.267 bits per item. We also quantify the reduction in communication when a small increase in consultations is allowed.
\end{abstract}

\section{Introduction}
A classifier predicts that an image depicts an animal. A retrieval system returns a similar image labeled as an animal. One lookup verifies the score. Determining whether the system omitted a closer match labeled as a vehicle may require searching the entire collection.

Suppose the verifier has time for two lookups. The service could name a pair of images containing a match, or it could give the exact address. The pair can take fewer bits to describe. An address leaves one lookup for an independent check. Which should the verifier ask for?

In learning to defer, a rule uses input features to decide whether to rely on a classifier or consult a human \citep{mozannar2020}. Here the retrieval system, or \emph{sender}, influences which features the verifier sees. We count consultations when the sender follows an agreed rule, such as returning a nearest neighbor. If the sender departs from that rule, the error rate in each class must still be at most $\eps$ above the human error. A human can also make mistakes. A sender who knows when only the machine is right can withhold a match on just those items, leaving the verifier to follow the wrong human judgment.

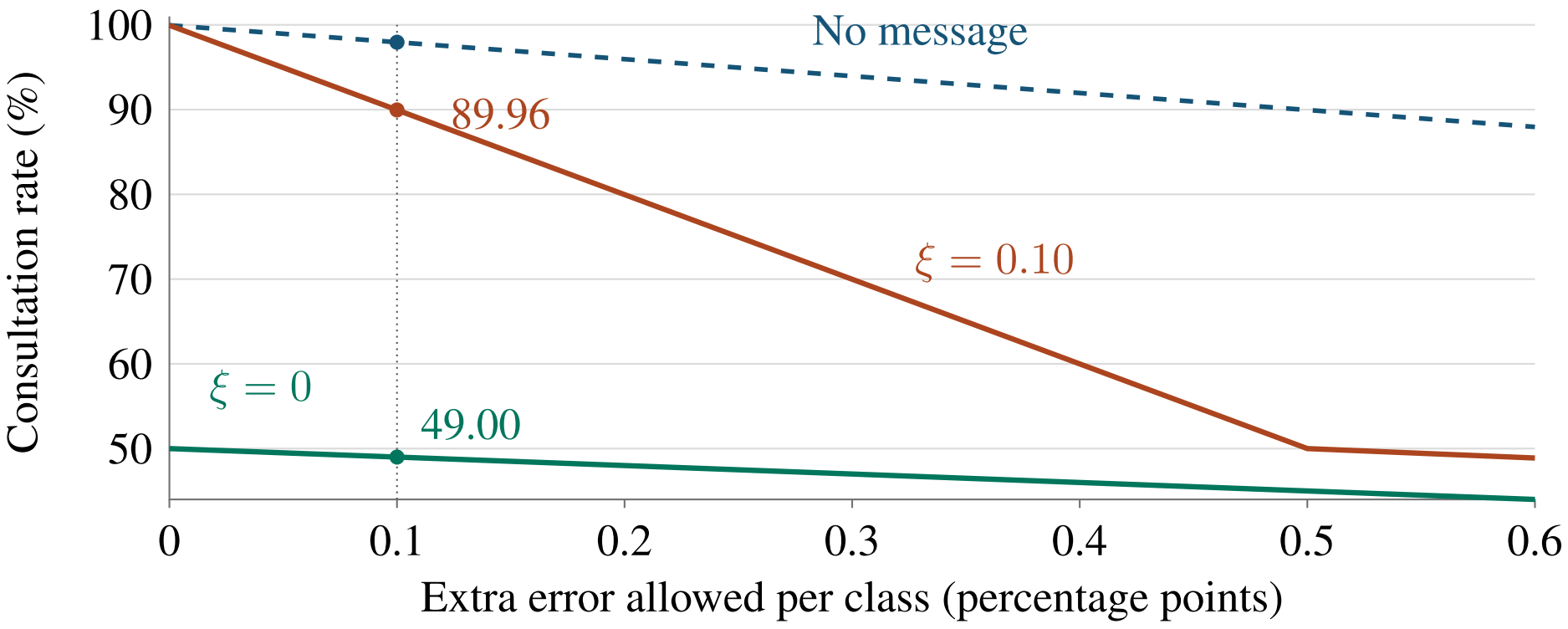
\begin{figure}[htbp]
\centering
\begin{tikzpicture}[x=18cm,y=0.067cm,font=\small]
\foreach \y in {50,60,70,80,90,100}{
 \draw[black!14] (0,\y)--(0.60,\y);
 \node[left] at (0,\y) {\y};
}
\foreach \x in {0,0.1,0.2,0.3,0.4,0.5,0.6}{
 \draw[black!55] (\x,44)--(\x,43);
 \node[below] at (\x,43) {\x};
}
\draw[black!55] (0,101)--(0,44)--(0.60,44);
\node[rotate=90] at (-0.063,72) {Consultation rate (\%)};
\node at (0.30,32) {Extra error allowed per class (percentage points)};
\draw[densely dotted,black!65] (0.1,44)--(0.1,100);
\draw[deep,line width=1.05pt,dashed] (0,99.95117)--(0.60,87.95703);
\draw[rust,line width=1.2pt] (0,99.95117)--(0.50,50)--(0.60,48.88889);
\draw[teal,line width=1.2pt] (0,50)--(0.60,44);
\fill[deep] (0.1,97.95215) circle(1.7pt);
\fill[rust] (0.1,89.96094) circle(1.7pt);
\fill[teal] (0.1,49) circle(1.7pt);
\node[deep,above right] at (0.275,94.5) {No message};
\node[rust,right] at (0.116,89.5) {89.96};
\node[teal,above right] at (0.103,49) {49.00};
\node[rust,right] at (0.32,72) {$\xi=0.10$};
\node[teal,right] at (0.01,57) {$\xi=0$};
\end{tikzpicture}
\caption{Both signals agree with the machine 51\% of the time. On marked items, only $\xi=0.10$ helps identify which judgment is correct on disagreements within each class. Curves show the minimum consultation rate with one inspection among 1,024 entries. The dotted line marks $\eps=0.001$.}
\label{fig:frontier}
\end{figure}

Consider two studies. Both record the input, class and prediction. One also records the human judgment, the other a private signal available to the sender. Even with unlimited data neither study could distinguish the two cases in Figure~\ref{fig:frontier}. In both cases the signal agrees with the prediction 51\% of the time. Yet at an error allowance of 0.1 percentage points the minimum consultation rates are 49.00\% and 89.96\%. The missing observation is how the signal and human judgment are paired on the same item.

\paragraph{What must the message distinguish?}
A report need not identify the record. It only has to select a verification rule. At minimum cost the same rule may serve several records equally well. The difficulty is that the sender can also choose that rule on every other record. Sections~\ref{sec:model} and~\ref{sec:structure} derive a communication curve that accounts for both uses of a report. Section~\ref{sec:sharing} separates the information needed to name a set of records from the cost of offering its rule alongside other rules. This gives a criterion for a jump in the exact rate even when the consultation curve changes continuously.

\paragraph{Which checks remain available?}
Section~\ref{sec:patterns} answers this question when a record contains any of a finite collection of patterns of matches. Two collections with identical entry frequencies can require different reports because different matches occur together. Section~\ref{sec:mark} gives a closed form for a single match and shows how much communication a few more consultations can save. We then ask what can be learned from paired judgments, compare two retrieval tasks and discuss which claims can be checked when the reporting system is a black box.

\section{What can the sender choose?}\label{sec:model}
A search service has access to the whole record. A verifier can read only a few entries. The verifier fixes how it will use each possible message before seeing which message arrives. A sender who deviates can select any of these messages, including one the search service would almost never send.

A batch contains $N$ i.i.d.\ items $(X_i,S_i,G_i,H_i,Z_i)$ on a finite alphabet. The verifier reads the record $X$ (taking values in a finite alphabet $\cX$) one entry at a time. The class $S$, machine prediction $G$ and potential human answer $H$ are binary, and both classes have positive probability. The joint law, including the sender's signal $Z$, is otherwise unrestricted.

The sender transmits one message $m\in\cM$ for the batch, where $|\cM|\le M$. The nominal encoder $e(m\mid X^N)$ observes all records. A deviation $\sigma(m\mid X^N,Z^N)$ may also use the signals but cannot alter any record, prediction or answer.

At item $i$, the verifier $V$ observes $G_i$ and may inspect up to $K$ entries of $X_i$ and consult once for $H_i$, in any order. It can use the message and its full history of observations and decisions. It cannot inspect future items or transfer unused inspections. Both parties randomize privately, independently of each other and the data. Under the \emph{no-reversal} constraint, the decision $A_i$ equals $G_i$ without consultation and belongs to $\{G_i,H_i\}$ after consultation.

Let $Q_i$ indicate whether the verifier consults on item $i$. For each class $s$, we allow error up to $\capS=b_s+\eps$, where $b_s=\PP(H\ne s\mid S=s)$ and $\eps\ge0$. Given the joint law, we minimize the nominal consultation rate
\begin{equation}\label{eq:cost}
 C_{N,K,M}(\eps)=\min_{e,V}\frac1N\sum_{i=1}^N\E_{e,V} Q_i,
\end{equation}
subject to a separate constraint for each item and class,
\begin{equation}\label{eq:cap}
 \sup_\sigma \PP_{\sigma,V}(A_i\ne s\mid S_i=s)\le \capS .
\end{equation}
The maximizing deviation may vary with $i$ and $s$ but observes only $(X^N,Z^N)$. The constraint averages over histories and private randomness, leaving the consultation rate under deviation unrestricted (a deviating sender may drive consultations up to $100\%$). A verifier that always follows $H$ is feasible for every $\eps$.

\subsection{Reduction to a single item}\label{sec:direct}
A deterministic single-item tree observes $G$ and branches on the entries it inspects and the human answer if obtained. Omitting redundant reads gives a finite set $\cF$ of trees. For a distribution $p$ on $\cF$ and $\mu_x=\PP(X=x)$, define
\begin{align*}
 \mu_x c_x(p)&=\E_p[Q\,\ind\{X=x\}],\\
 \ell_{sxz}(p)&=\PP_p(X=x,Z=z,A\ne s\mid S=s),
\end{align*}
with $c_x=0$ when $\mu_x=0$. In a \emph{direct} mechanism the sender reports $r\in\cX$, nominally $r=x$, and the verifier samples a tree from row $p_r\in\Delta(\cF)$. We choose $(p_r)_r$ by solving
\begin{equation}\label{eq:lp}
\begin{aligned}
 \full&=\min_{(p_r)} \sum_x \mu_x c_x(p_x)\\
 &\text{subject to}\quad
 \sum_{x,z}\max_r \ell_{sxz}(p_r)\le\capS\quad(\forall s).
\end{aligned}
\end{equation}
Since the sender cannot distinguish hidden judgments at a given $(x,z)$, we average over them before maximizing over reports. One auxiliary variable per maximum gives a linear program (LP). Requiring identical rows yields the \emph{silent} (no-message) optimum $\silent$.

We will see that these two programs give the endpoints of the same communication curve. First we describe how a report affects the risk in a single row.

\subsection{Which errors can a report change?}\label{sec:excess}\label{lem:last}
The following simplification applies within a single row. In a batch, a consultation that leaves one decision unchanged may still affect the next.

In a direct row it suffices to inspect first, then use $G$ or consult and follow $H$.
To see why, for a fixed row, prediction $g$ and tape, simulate the tree on the actual record with human answer $1-g$. If it returns $g$, use $g$ without consulting. Otherwise consult and follow $H$. The simulation is exact on disagreements, and both decisions equal $g$ on agreements. It uses at most $K$ reads and never increases consultations, since both paths coincide until the original tree consults.

Let $d_r(x,g)$ be the probability of skipping consultation and write $P_s,\E_s$ for probability and expectation given $S=s$. The two types of disagreement have masses $B_{sxz}=P_s(x,z,G=1-s,H=s)$ and $C_{sxz}=P_s(x,z,G=s,H=1-s)$. The nominal consultation rate is $1-\E d_X(X,G)$. Subtracting $b_s$ from the worst-case class error gives
\begin{equation}\label{eq:excess}
 \diff_s(d)=\sum_{x,z}\max_r
 \{B_{sxz}d_r^- - C_{sxz}d_r^+\}.
\end{equation}
Here $d_r^-=d_r(x,1-s)$ and $d_r^+=d_r(x,s)$. Both terms use the \emph{same} report, so gains can offset losses and the excess may be negative. When $Z$ reveals $G$, at most one term is nonzero for each $(s,x,z)$. Further signals then leave the risk of every fixed menu unchanged.

If agreement could be overturned, a verifier could threaten to reverse the decision on a false report. In Appendix~\ref{app:free} this reduces consultations from $63/124$ to $125/248$. We require the verifier to respect agreements even off the nominal path.

\paragraph{The value of an extra signal to the sender.}
Fix a verifier, an item and a class. Let $L_m$ be the probability of error when we force message $m$, averaging only over the verifier's random tape. Write $Y$ for the observations available to the sender. Its largest attainable error is
\begin{equation}\label{eq:choice}
 \mathcal R_s(Y)=\E_s\max_m\E_s[L_m\mid Y].
\end{equation}
This is the posterior gain of \citet[Definitions 3.2--3.3]{alvim2012gain} with forced error as the gain function. On each observation the sender can choose a maximizing message. If $Y'$ refines $Y$, the increase is the expected gain from choosing after the refinement. It vanishes exactly when, in each positive-probability cell of $Y$, one message maximizes conditional loss in every positive-probability subcell of $Y'$. To see this, subtract the conditional loss of a coarse maximizer from the fine maximum. The integrand is nonnegative and must vanish almost surely for equality. This calculation holds the verifier fixed. In the next section the verifier is free to change its policy.

\section{How many consultations can a message save?}\label{sec:structure}
How many consultations can a message of $R$ bits per item save? A rare report costs little to encode on average. Yet the sender may use it on every disagreement where it does the most harm. We therefore keep track of both the reports a verifier accepts (a \emph{menu} of rows) and how often the sender uses them.

For a finite menu $\mathcal P=(p_u)_u$ and nominal channel $P_{U\mid X}$, define
\begin{align*}
 I &= I(X;U) \quad\text{in bits},\qquad L=\E[c_X(p_U)],\\
 B_s &=\sum_{x,z}\max_u\ell_{sxz}(p_u).
\end{align*}
Let $V_\eps(R)$ be the infimum of the average $L$ over finite mixtures of such triples $(I,(B_s)_s,L)$ with average information at most $R$ and average $B_s\le\beta_s$ for each class. The risk bound includes every report in a menu, regardless of its nominal probability. Four menus of at most $|\cX|+1$ rows each suffice to attain the infimum (Section~\ref{app:rate}).

\begin{theorem}[The consultation curve]\label{thm:rate}\label{thm:direct}
For each $N,M$,
\[
 \full\le V_\eps\bigl((\log_2 M)/N\bigr)
 \le C_{N,K,M}(\eps)\le\silent .
\]
Both endpoints are exact for every $N$. A one-element message alphabet gives $\silent$, and $|\cX|^N$ messages suffice for $\full$. Under no reversal, for every $R\ge0$,
\[
 \lim_{N\to\infty} C_{N,K,\lfloor 2^{NR}\rfloor}(\eps)=V_\eps(R).
\]
In particular $V_\eps(0)=\silent$.
\end{theorem}

\subsection{Why memory cannot lower the curve}
Fix a protocol, position $i$ and prefix $a=X^{i-1}$. For each message $m$, simulate the preceding items conditional on $a$ with the verifier's original random tape, forcing the message to equal $m$. The resulting state and unused randomness define a tree distribution $p_{iam}$ independent of the current item. Conditioning instead on the encoder having chosen $m$ could bias the simulated history.

For fixed $i,s$, a deviation can choose a message maximizing $\ell_{sxz}(p_{iam})$ at each $(a,x,z)$. Because this choice ignores past signals and future items, independence ensures that the simulated history has the required law. With $\pi_i(a)=\PP(X^{i-1}=a)$, feasibility implies
\begin{equation}\label{eq:prefix}
 \sum_a\pi_i(a)\sum_{x,z}\max_m\ell_{sxz}(p_{iam})\le\capS .
\end{equation}
For nominal reporting, let $\alpha_{ia}(m\mid r)=\PP_e(m\mid a,X_i=r)$ on the support, extending it to null records by copying any existing row. Conditional on this prefix and the current record, only future records and private sender randomness affect the nominal message. Hence the prefix menus with weights $\pi_i(a)/N$ and channels $\alpha_{ia}$ reproduce the nominal cost. For the nominal message $M_e$ their average information is
\[
 \frac1N\sum_i I(X_i;M_e\mid X^{i-1})
 =\frac{I(X^N;M_e)}N\le\frac{\log_2 M}N .
\]
Equation~\eqref{eq:prefix} bounds their average risks.

Any such mixture, even one chosen directly in the definition of $V_\eps$, gives a feasible direct program. For each record average the rows selected by the nominal channels over the mixture. A maximum of these averages cannot exceed the corresponding average of the menu maxima. This preserves cost and gives $\full\le V_\eps(R)$. At zero information each menu's channel is independent of the record, so the averaged rows coincide.

Conversely, the nominal encoder can transmit $X^N$ and the verifier can sample privately from each reported row. Conditional on $(X_i,Z_i)$, other items cannot improve the sender's choice beyond the pointwise maximum in~\eqref{eq:lp}. Identical rows require no message.

\subsection{Why the order of conditioning matters}
Suppose a message bit is the parity of the first two records, each a fair bit. Conditional on the message alone, the two bits are dependent. After fixing the first bit, conditioning also on the message determines the second. The resulting conditional law cannot tell us what would have happened had the sender used the same message on the other second bit. The forced simulation supplies both values, including those off the nominal path.

Testing only fixed messages in this argument can miss deviations that depend on the prefix (Appendix~\ref{app:history}). The endpoints and converse apply to any finite family of local trees with the same interface.

\subsection{How to give every position the same protection}\label{app:rate}
\paragraph{A finite minimum.}
Removing rows of zero nominal probability cannot increase risk. For each remaining row, fix its posterior $\pi_u=P_{X\mid U=u}$ and tree distribution while varying its weight $a_u=P_U(u)$. The constraints $\sum_u a_u\pi_u=\mu$ imply normalization. Because $I(X;U)=\sum_u a_u D_{\rm KL}(\pi_u\Vert\mu)$ in bits, one linear inequality ensures that information does not increase. Minimizing $\sum_u a_u\sum_x\pi_u(x)c_x(p_u)$ over this polytope gives an extreme solution with at most $|\cX|+1$ positive weights. Bayes' rule recovers the channel on these rows. For the outer weights, one normalization and at most three active inequalities (information and two class errors) give at most four menus. In either argument, more positive columns would allow a nonzero perturbation in both directions preserving the active constraints. Padding each menu with zero-weight copies of an existing row yields a compact product of finite simplexes. Continuity of cost, information and risks then gives attainment.

\begin{proof}[Achievability in Theorem~\ref{thm:rate}]
At zero rate, $I(X;U)=0$ in each positive-weight menu. The verifier can sample the menu and its marginal row privately, preserving nominal cost and bounding each error by the corresponding average menu bound. Conversely, every silent rule is a singleton menu, proving equality at zero rate.

\paragraph{The shared observation.}
For constant $X$ the nominal row is independent of the current judgments, so private sampling attains the silent rate. When $K=0$, applying Section~\ref{sec:excess} to each row gives skip probabilities $d_u(b)$ depending only on the prediction $b$ and row $u$. The silent rule $d^*(b)=\max_u d_u(b)$ has no higher cost. In class $s$, compare $d^*$ in~\eqref{eq:excess} with a row maximizing $d_u(1-s)$. The harmful term stays fixed and the subtracted term can only increase. Thus the silent rule respects the menu risk bound, and privately mixing these rules gives $V_\eps(R)=\silent$ at every rate. Otherwise $K\ge1$ and some entry of $X$ is nonconstant. The verifier can read a nonconstant indicator of that entry while always following $H$, providing the shared observation used below.

For $R>0$, choose a feasible finite mixture within $\eta$ of the infimum. If necessary, adding a sufficiently small positive weight on the singleton rule that follows $H$ makes the information rate strictly less than $R$. This preserves the risk constraints and costs less than $\eta$ extra. For the resulting positive weights $\theta_j$, menu information $I_j$, costs $L_j$ and risk bounds $B_{js}$, we can choose $\delta>0$ such that $\sum_j\theta_j(I_j+\delta)<R$.

\paragraph{A shared offset from the prefix.}
For sufficiently large $N$, the verifier reads the shared bit and follows the human on a prefix of length $b_N=2\lfloor\sqrt N\rfloor$, using fresh randomness and ignoring the message. This leaves $n=N-b_N$ suffix items. Both parties know the same binary observations from the prefix records. If the success probability is $\rho\in(0,1)$, each unequal pair among disjoint pairs supplies one fair bit, its first entry. Conditional on the pattern of unequal pairs, these bits are independent and fair. For $d=\lceil\log_2 n\rceil$, the law of large numbers gives at least $d^2$ bits with probability tending to one. The parties group the first $d^2$ bits into $d$ blocks of length $d$ and use the first block representing an integer below $n$. Each block succeeds with probability at least $1/2$, and conditional on success the offset is uniform on $0,\ldots,n-1$ and independent of the suffix. If there are too few bits or no block qualifies, the verifier follows $H$ throughout the suffix. No message can change the prefix observations or the resulting assignment.

Consider two menus, each of which exceeds the cap in a different class, while their average meets both caps. A deterministic assignment to the first and second halves would fail at every position. A common uniform shift makes the assignment random at each position. There is still a rounding problem if the required proportions are irrational.

\paragraph{Fixed lengths and fractional remainders.}
The common offset rotates consecutive groups of sizes $n_j=\lfloor n\theta_j\rfloor$ and $k=n-\sum_j n_j$ leftover slots. If $k>0$, the verifier ignores the message in each leftover slot, privately choosing menu $j$ with probability $(n\theta_j-n_j)/k$ and selecting a fixed row from it. These probabilities sum to one. For each regular group $j$, the finite-alphabet lossy coding theorem applied to the test channel and bounded single-item distortion $c_x(p_u)$ \citep{shannon} gives a deterministic block code for large $N$ with at most $\lfloor 2^{n_j(I_j+\delta)}\rfloor$ codewords and expected distortion at most $L_j+\delta$. One construction samples independent row sequences from the marginal law of $U$ and selects the first jointly typical sequence, with a fixed fallback if none qualifies. The covering failure probability vanishes, giving a deterministic codebook. The product of the codebook sizes fits $\lfloor2^{NR}\rfloor$, and unused messages map to a fixed tuple of codewords.

\paragraph{Per-position risk.}
The verifier uses fresh randomness in the suffix. In a regular slot of type $j$, the decoded row always belongs to that menu, even when the sender knows the prefix, offset and assignments and chooses a codeword tuple using the whole observed batch. Conditional on $(S_i,X_i,Z_i)$, the other items provide no further information about the hidden observations at $i$. Thus the error given $S_i=s$ and the prefix is at most $B_{js}$, with the corresponding mixture bound in leftover slots. Averaging over the uniform offset gives coefficient $(n_j+n\theta_j-n_j)/n=\theta_j$ on each $B_{js}$ at each suffix position, omitting the leftover term if $k=0$. Failure gives error $b_s$, and prefix items use the feasible rule without conditioning on success. Rounding therefore adds no error to any risk constraint. The prefix fraction, failure probability and fraction of leftovers vanish. Letting $\delta,\eta$ tend to zero gives the upper bound, and monotonicity of $V_\eps$ gives the converse at every $N$.
\end{proof}

\section{Which records can share a report?}\label{sec:sharing}

Two records need not look alike to admit the same report. What matters at the minimum consultation rate is whether one rule can be cheapest on both records, while the verifier remains free to offer the other rules it needs. Consider three records for which a report may serve any pair but cannot serve all three. No pair of records conflicts. Yet a constant report is impossible. We therefore keep track of sets of records, including sets of size greater than two.

\subsection{The information needed for a fixed family}

Use only the support $\mathcal X$ of $X$, with probabilities $\mu_x>0$. A cover $\mathcal S$ is a family of nonempty subsets of $\mathcal X$ whose union is $\mathcal X$. A report $U$ names one of these sets and must contain the observed record. The corresponding set entropy is
\begin{equation}\label{eq:entropy}
 h_{\mathcal S}=\min_{X\in U\ {\rm a.s.}}I(X;U)
 =\min_{\nu\in\Delta(\mathcal S)}
     \sum_x\mu_x\log_2\frac{1}{\sum_{A\ni x}\nu_A}.
\end{equation}
Here and below the first minimum is over channels with $U\in\mathcal S$. To obtain the second, minimize $\sum_x\mu_x D_{\rm KL}(P_{U|x}\Vert\nu)$ over both the channel and a reference law $\nu$. For a fixed channel the marginal is optimal. For fixed $\nu$ condition it on the sets that contain $x$. A zero denominator gives infinite cost. This is a set-system form of hypergraph entropy \citep{newman1995hypergraph,basu2020functional}. To see the correspondence, enlarge each report to a maximal member of the family containing it. This cannot increase information. The downward closure of the family is precisely the collection of independent sets of the hypergraph whose edges are the minimal excluded sets. Three equiprobable records and all three pairs give $\log_2(3/2)$ bits.

In our problem, the verifier has to implement all the sets in a cover at once. One might be able to serve two records together under one risk allocation and a second pair under another. Pooling the two reports makes both available to the same deviating sender. The following construction accounts for that choice.

\subsection{A finite program for the exact rate}\label{sec:face}

Write $C=\full$ and $R^*=\min\{R:V_\eps(R)=C\}$. For each cover $\mathcal S$, let $P_{\mathcal S}$ be the polytope of triples $(L,B_0,B_1)$ obtained as follows. Give each $A\in\mathcal S$ a distribution $v_A$ over local trees. Find $d_x,y_{sxz}\in[0,1]$ satisfying
\begin{align}
 c_x(v_A)&\ge d_x\quad\text{for all }x,A,
 &c_x(v_A)&=d_x\quad(x\in A),\nonumber\\
 \ell_{sxz}(v_A)&\le y_{sxz}\quad\text{for all }s,x,z,A,
 &B_s&=\sum_{x,z}y_{sxz}\le1,\qquad L=\sum_x\mu_xd_x .
 \label{eq:jointrows}
\end{align}
Thus $d_x$ is the lowest consultation probability offered on record $x$. The same $y_{sxz}$ must cover every report. A row may be cheapest on additional records. We do not need strict inequalities to distinguish accidental ties.

Let $W$ consist of the probability vectors $w$ on covers for which there exist scaled triples
$(l_{\mathcal S},b_{\mathcal S0},b_{\mathcal S1})\in w_{\mathcal S} P_{\mathcal S}$ with
\begin{equation}\label{eq:weights}
 \sum_{\mathcal S}l_{\mathcal S}=C,\qquad
 \sum_{\mathcal S}b_{\mathcal S s}\le\beta_s\quad(s=0,1).
\end{equation}
At zero weight take the zero triple. To form these constraints explicitly, give the row variables total mass $w_{\mathcal S}$ instead of one and replace the unit bounds by $w_{\mathcal S}$. All constraints remain linear. The rule that always consults witnesses nonemptiness of each unscaled polytope.

\begin{theorem}[Sharing a report at minimum cost]\label{thm:sharing}
For any finite law in Section~\ref{sec:model},
\begin{equation}\label{eq:share}
 R^*=\min_{w\in W}\sum_{\mathcal S} w_{\mathcal S}h_{\mathcal S}.
\end{equation}
An optimum uses at most three covers. In particular, changing the hidden signal law alone can change the feasible weights without changing any of the entropy coefficients.
\end{theorem}

\begin{proof}
Take a mixture attaining $C$ at rate $R^*$, which exists by minimizing information on the nonempty closed cost-$C$ slice of the compact representation in Section~\ref{app:rate}. In every positive-weight menu, every nominal row used on $x$ must minimize $c_x$ within that menu. Otherwise changing the nominal channel alone would strictly reduce consultations, with no increase in menu risk. Such a channel need not fit the old rate, but even with unrestricted communication it cannot improve on $C$.

Label each row by its set of minimizing records. Remove unused rows and merge equal labels, keeping a single representative. This preserves nominal cost, can only lower risk, and cannot increase information by data processing. The labels cover $\mathcal X$ and the nominal label contains $X$ almost surely. Taking the actual pointwise risk maxima in~\eqref{eq:jointrows} yields feasible triples. Equal covers can be grouped by convexity. Their average entropy lower bounds the original information.

Conversely, divide each positive-weight solution of~\eqref{eq:weights} by its weight. Use a channel attaining~\eqref{eq:entropy} to select among its rows. Every selected row costs $d_x$ on $x$, and the common bounds $y_{sxz}$ protect against any other choice. Theorem~\ref{thm:rate} implements this mixture at its average information rate.

For the support bound, freeze the unscaled witnessing triples on the positive support of an optimal mixture. Minimize cost under normalization and the two risk limits. The minimum is $C$, so the cost equality defines a face of this weight polytope. Minimizing entropy on the face has an optimum at a vertex of the original polytope. Such a vertex has at most three nonzero weights.
\end{proof}

The inner problems in~\eqref{eq:entropy} involve the input law alone. Once they have been solved, changes to the verifier or to the sender's signal enter a linear program. Enumerating every cover can be much more expensive than solving~\eqref{eq:lp}. The point of the representation is that it separates what the code must distinguish from what the verifier can offer. Section~\ref{sec:patterns} gives a way of testing this distinction directly from the entries that can be inspected.

\subsection{Which mixtures survive a small change in the signal?}\label{sec:stability}

Keep the law of $(X,S,G,H)$ fixed and let the full signal kernel $P_t(Z=z\mid X=x,S=s,G=g,H=h)$ on a fixed finite alphabet be affine on each positive-mass conditioning cell in $t\in[0,t_0]$. This includes a small chance of revealing an additional observation, with a flag recording whether it was revealed. Write $W_t,C_t,V_t,R_t^*$ for the corresponding weights, minimum cost, curve and exact rate. The subscript on $V_t$ now indexes the signal at fixed $\eps>0$.

The following finite-dimensional criterion assumes exact comparison of the entropies. It uses the coefficients of the programs at zero and from the right. In the scaled system~\eqref{eq:jointrows}--\eqref{eq:weights} enumerate all vertex bases feasible for all sufficiently small $t>0$. Project the limits of their solutions onto the weights and take the convex hull, denoted $W_+$. The definition uses a fixed list of trees and covers, including those with vanishing weight.

\begin{corollary}[A criterion for right continuity]\label{cor:survive}
The curves $V_t$ converge uniformly to $V_0$. We have $W_+\subseteq W_0$ and
\[
 \lim_{t\downarrow0} R_t^*=\min_{w\in W_+}h\cdot w,\qquad
 R_t^*\longrightarrow R_0^*
 \quad\Longleftrightarrow\quad
 W_+\cap\arg\min_{w\in W_0}h\cdot w\ne\varnothing .
\]
Here $h$ is the vector of the set entropies in~\eqref{eq:entropy}.
\end{corollary}
\begin{proof}
Let $\delta_t$ be the maximum over classes of the total variation distance between the two laws of $(X,G,H,Z)$ conditional on the class. For each fixed menu, the change in worst error is at most $\delta_t$. Indeed each fixed reporting strategy has a loss in $[0,1]$, and taking suprema preserves the bound. Mixing a feasible solution with the rule that always follows $H$, with weight $\delta_t/(\eps+\delta_t)$ on this latter rule, restores feasibility under the other law. Its information cannot increase. Reversing the two laws gives
\[
 \sup_R|V_t(R)-V_0(R)|\le\delta_t/(\eps+\delta_t).
\]
In particular $C_t\to C_0$.

For completeness, $C_t$ is rational in $t$ on some punctured interval to the right of zero. In the direct LP, bound the variables for the maxima by one. Each candidate vertex is the solution of a square system with affine coefficients. Cramer's rule gives rational functions wherever its determinant is nonzero. There are finitely many choices. Determinants, feasibility tests and comparisons between vertex costs have constant signs near zero after identically zero expressions are separated. This proves the assertion, including cases with persistent ties.

The scaled system therefore also has rational coefficients on this interval. The same argument, now for feasibility only, gives a fixed finite list of vertex functions. They are bounded, so each has a finite right limit. The limiting solutions satisfy the system at zero by continuity of $C_t$ and of the original constraints. Projection and minimization of the fixed linear functional $h$ over the convex hull of this finite list give both conclusions.
\end{proof}

A jump thus requires the loss of \emph{every} least-informative optimal mixture. The disappearance of a particular coding rule is insufficient. The test concerns attainment of the minimum. At a fixed communication budget the extra consultation cost tends to zero. No monotonicity assumption on the path is needed for this distinction.

\section{When several entries can supply the evidence}\label{sec:patterns}

Suppose that a search finds two matches among six entries. Every entry is a match one third of the time. With two reads, how much should the search service say? We will see that even the number of possible records, their probabilities and the least cost without a report can all agree, while the right limits of the rates needed at the optimum differ by a factor of $\log 6/\log 3$.

\subsection{Evidence and disagreement}

The record is blank with probability $\mu\in(0,1)$. Otherwise the positions of its ones form a nonempty set $A$ drawn from a finite family $\mathcal A$ with probabilities $\pi_A>0$. Write $p=1-\mu$. The sets may overlap and have different sizes. An inspection returns one bit of the record, and $1\le K<q$. The class is fair and independent of the record. On each record the joint correctness table for $G,H$ is the same in the two classes. On blanks the machine error exceeds the human error by $\Delta_0>0$ and the signal is unrestricted.

On record $A$ let $\gamma_{Az}$ be the conditional mass on which only $G$ errs minus the mass on which only $H$ errs, both with signal $z$, conditional on $A$ and a given class. For each $A$, assume that the \emph{two masses separately} agree across classes after a common relabeling of the signal alphabet for that record. Equality of their differences alone would not suffice when the rule can use $G$ (Appendix~\ref{app:counter}). We vary the signal at fixed correctness tables, writing
\[
 \Delta_A=\sum_z\gamma_{Az},\qquad \sum_z(-\gamma_{Az})_+=t h_A,\qquad 0\le h_A\le 1 .
\]
The scale $t$ is common but the advantage of using the machine in favorable signal groups can vary with the record. We assume the path is realizable for all sufficiently small $t\ge0$. For instance, split mass $t h_A$ from the cell where only $H$ errs into a separate signal. This works for $\Delta_A\ge0$ whenever that cell has sufficient mass. We use
\begin{equation}\label{eq:interior}
 0\le\Delta_A\le\Delta_{\max}<\Delta_0,\qquad
 p\bar\Delta<\eps<\mathcal E,\qquad
 \bar\Delta=\sum_A\pi_A\Delta_A,\quad
 D=\mu\Delta_0,\quad\mathcal E=D+p\bar\Delta .
\end{equation}
If the verifier could recognize every nonblank record, using the machine on those records would leave some error allowance. Using it on all records would exceed the limit.

\subsection{The checks left for an omission}

Let $Q$ be any set of at most $K$ indices, and write $m_Q(A)=\ind\{Q\cap A=\varnothing\}$. For a set $S$ of possible nonblank records, let
\[
 \mathcal Q(S)=\{Q: |Q|\le K,\ Q\cap A\ne\varnothing\ \text{for every }A\in S\}.
\]
One report can guarantee finding evidence throughout $S$ if $\mathcal Q(S)$ is nonempty. Let $\mathcal S$ be a cover of $\mathcal A$ by such sets. A verifier can draw a private query set from a distribution $\rho_S$ on $\mathcal Q(S)$, rely on $G$ on a hit, and follow $H$ on a miss. For each $A$ the sender may pick the report with the largest miss probability. Define the exposure of the cover by
\begin{equation}\label{eq:misslp}
 a(\mathcal S)=\min_{\rho,b}\sum_A\pi_A h_A b_A,\qquad
 b_A\ge\sum_{Q\in\mathcal Q(S)}\rho_S(Q)m_Q(A)\quad(A\in\mathcal A,\ S\in\mathcal S),
 \quad \rho_S\in\Delta(\mathcal Q(S)).
\end{equation}
We can take $0\le b_A\le1$. Write $a_*$ for the value for singleton reports, one for each $A$. It is the smallest possible exposure. A singleton report can always use the checks for a set containing that singleton.

Write $J(\mathcal S)$ for~\eqref{eq:entropy} under the conditional law $\pi$ on nonblank records. Two choices of cover matter:
\[
 J_0=\min_{\mathcal S}J(\mathcal S),\qquad
 J_+=\min_{\mathcal S:\,a(\mathcal S)=a_*}J(\mathcal S).
\]
The first allows any cover that guarantees a hit on the reported records. The second requires the checks for different reports to protect against omissions at the same time.

\begin{theorem}[The price of sharing a check]\label{thm:patterns}
Under~\eqref{eq:interior}, set $\zeta=(\mathcal E-\eps)/D$ and $\zeta_t=D\zeta/(D-pt a_*)$. For all sufficiently small realizable $t\ge0$ the minimum consultation rate and the least asymptotic rate attaining it are
\begin{equation}\label{eq:patternresult}
 C_t=\mu\zeta_t,\qquad
 R_t^*=
 \begin{cases}
 p\zeta J_0 & t=0,\\
 p\zeta_t J_+ & t>0.
 \end{cases}
\end{equation}
Consequently the exact rate is right continuous if and only if a single cover minimizes both information and exposure.
\end{theorem}

There is a geometric way to check the last condition. Form the convex hull of the incidence vectors $\ind_S$ of all admissible sets $S$. On this hull let $f^0$ minimize $\sum_A\pi_A\log_2(1/f_A)$. It exists and is unique by positive support and strict convexity. Given any optimal singleton budget vector $b$ in~\eqref{eq:misslp}, retain just the sets $S$ that admit a distribution on $\mathcal Q(S)$ with miss vector at most $b$. Continuity holds precisely when $f^0$ belongs to the retained hull for \emph{some} such $b$. Indeed any minimizing cover supplies a common $b$ and realizes $f^0$ by~\eqref{eq:entropy}. Conversely a convex representation of $f^0$ in a retained hull gives a cover since all its coordinates are positive. Its rows satisfy the same budget. This test needs no choice of a positive signal strength.

\subsection{Why ignoring a rare record cannot improve the minimum}\label{sec:rare}

\begin{proof}[Proof of Theorem~\ref{thm:patterns}]
For a row $r$, let $T_r(A)$ be the probability of skipping consultation averaged over the two predictions with equal weights, after the reduction in Section~\ref{sec:excess}. The predictions are fair conditional on the record. Write
\[
 w=\max_r T_r(\varnothing),\quad z=1-w,\quad
 U_A=\max_r T_r(A),\quad L_A=\min_r T_r(A),\quad
 e_A=1-U_A,\quad e=\sum_A\pi_A e_A .
\]
Here $z$ denotes a probability, distinct from a value of the signal. A menu costs at least $\mu z+pe$. In each class the sender can choose the row attaining $U_A$ on positive signed masses and the row attaining $L_A$ on negative ones. On blanks it may ignore its signal and maximize the average skip probability. For a pair of matched signal values, using the same row in both classes averages its two prediction branches separately in the harmful and beneficial terms. On blanks this cancellation uses only the unconditional table. Averaging the class bounds in~\eqref{eq:excess} gives the following lower bound on mean worst excess:
\begin{equation}\label{eq:patternrisk}
 D(1-z)+p\sum_A\pi_A\Delta_A(1-e_A)+pt W,\qquad
 W=\sum_A\pi_A h_A(U_A-L_A).
\end{equation}
This lower bound becomes exact in each class for rows independent of the prediction that agree on blanks.

\paragraph{A bound for arbitrary trees.}
For singleton reports, dualizing the miss constraints in~\eqref{eq:misslp} gives nonnegative numbers $y_{AB}$ with
\[
 \sum_A y_{AB}\le\pi_B h_B,\qquad
 \alpha_A=\min_{Q\in\mathcal Q(\{A\})}\sum_B y_{AB}m_Q(B),
 \qquad\sum_A\alpha_A=a_* .
\]
Indeed, with $b\ge0$ unbounded above, minimizing the Lagrangian in $b$ gives the column constraints, and minimizing in each row distribution gives the displayed minimum. Finite LP duality gives equality.

Fix a deterministic tree, including the prediction and random tape. Denote its skip indicators by $T$. If it consults on a blank and skips on $A$, the positions $Q$ inspected on the blank path must hit $A$. Otherwise the tree sees the same answers throughout. On every $B$ missed by $Q$ it consults. In all other cases $T(A)-T(\varnothing)\le0$. Thus
\[
 \sum_B y_{AB}(1-T(B))\ge\alpha_A\big(T(A)-T(\varnothing)\big).
\]
Average over the tape and prediction, then choose a row attaining $U_A$. The right side is at least $\alpha_A(z-e_A)$. Summing over $A$ and using $T_r(B)\ge L_B$ yields
\[
 W\ge a_*z-Me,\qquad M=\max_A(h_A+\alpha_A/\pi_A).
\]
The argument uses only the path followed on a blank. It allows the tree to adapt every later read to the earlier observations.

\paragraph{Equality at the minimum.}
With brackets denoting menu averages, eliminate $\langle z\rangle$ using~\eqref{eq:patternrisk} and feasibility. For $D>pt a_*$ we obtain
\begin{equation}\label{eq:rare}
 C\ge\mu\zeta_t+
 p\left(1-\frac{\mu(\Delta_{\max}+tM)}{D-pt a_*}\right)\langle e\rangle .
\end{equation}
Here $C$ is the cost of the proposed mixture. Sufficient conditions for the proof are
\[
 pt a_*<D(1-\zeta),\qquad \mu(\Delta_{\max}+tM)<D-pt a_*.
\]
Both hold strictly at zero. A rare record can make this sufficient interval small. In particular the assertion fixes the distribution before taking $t$ to zero.

For achievability, use the checks in~\eqref{eq:misslp} for a cover attaining $J_+$, or $J_0$ at $t=0$. On nonblank records send a set containing the record by an entropy-minimizing channel. On blanks draw a set from its marginal. The menu costs $\mu$ and has excess $p(\bar\Delta+t a_*)$ in each class, with the exposure immaterial at zero. Its information is $pJ(\mathcal S)$. Mix it with unconditional use of $G$, giving the checking menu weight $\zeta_t$. The resulting excess is $\eps$ and the cost is $\mu\zeta_t$.

At that cost,~\eqref{eq:rare} forces $e_A=0$ for every $A$ in each positive-weight menu, and $\langle z\rangle=\zeta_t$. The nominal cost bound must be tight. Thus every nominal report on a nonblank record skips there with certainty. At $t>0$ equality in the exposure bound is necessary in every such menu, so $W=a_*z$.

\paragraph{Recovering a cover without assuming a search rule.}
In a menu with $z>0$ take $S_r=\{A:T_r(A)=1\}$ and discard empty sets. These sets cover $\mathcal A$. In row $r$, condition the random tape and fair prediction on consulting on a blank, an event of probability $z_r\ge z$. Its blank-path query set must hit every member of $S_r$ almost surely, since missing any one would force a consultation there. Its conditional miss probability on $B$ is at most
\[
 \frac{1-T_r(B)}{z_r}\le\frac{1-L_B}{z}.
\]
The resulting cover has exposure at most $W/z$, hence exactly $a_*$ at positive $t$. By conditioning on whether the record is blank, the information in this menu is at least $pJ(\mathcal S)$. Menus with $z>0$ have total weight at least $\langle z\rangle=\zeta_t$. This proves the matching rate lower bound, including at $t=0$.
\end{proof}

\subsection{Same frequencies, different reports}\label{sec:examples}

Let each nonblank record be an edge chosen uniformly from a graph. Its two endpoints are marked. We may inspect two vertices and take $h_A=1$ throughout. With $n$ equiprobable edges, if a report can serve at most $k$ edges, then $I(A;U)\ge\log_2(n/k)$ since $H(A\mid U)\le\log_2 k$. Equality follows whenever a collection of $k$-edge sets covers all edges equally often. Use the uniform distribution on that collection conditional on containing the true edge.

\begin{figure}[tbp]
\centering
\begin{tikzpicture}[x=1cm,y=1cm,font=\small]
\foreach \i in {1,...,6}{
 \coordinate (x\i) at ({1.26*cos(150-60*\i)},{1.26*sin(150-60*\i)});}
\foreach \i/\j/\col in {1/2/deep,2/3/rust,3/4/deep,4/5/rust,5/6/deep,6/1/rust}
 \draw[\col,line width=1.55pt] (x\i)--(x\j);
\foreach \i in {1,...,6}
 \node[fill=white,circle,draw=black!55,inner sep=1.8pt] at (x\i) {\i};
\node[font=\bfseries] at (0,1.97) {One cycle};
\node at (0,-1.98) {$a_* = 1/2,\quad J_+=\log_2 3$};
\begin{scope}[shift={(6.1,0)}]
\foreach \x/\col/\i/\j/\k in {-1.26/deep/1/2/3,1.26/rust/4/5/6}{
 \draw[\col,line width=1.55pt] (\x,0.93)--(\x-0.93,-0.68)--(\x+0.93,-0.68)--cycle;
 \foreach \dx/\y/\v in {0/0.93/\i,-0.93/-0.68/\j,0.93/-0.68/\k}
  \node[fill=white,circle,draw=black!55,inner sep=1.8pt] at (\x+\dx,\y) {\v};}
\node[font=\bfseries] at (0,1.97) {Two triangles};
\node at (0,-1.98) {$a_* = 3/7,\quad J_+=\log_2 6$};
\end{scope}
\end{tikzpicture}
\caption{Each edge is an equally likely pair of matches. Reading a vertex finds evidence on its incident edges. The two graphs agree on every vertex frequency and on the optimal information at zero imbalance. At the weak positive optimum, in any menu that consults on blanks with positive probability, a report can serve two cycle edges but only one triangle edge.}\label{fig:graphs}
\end{figure}
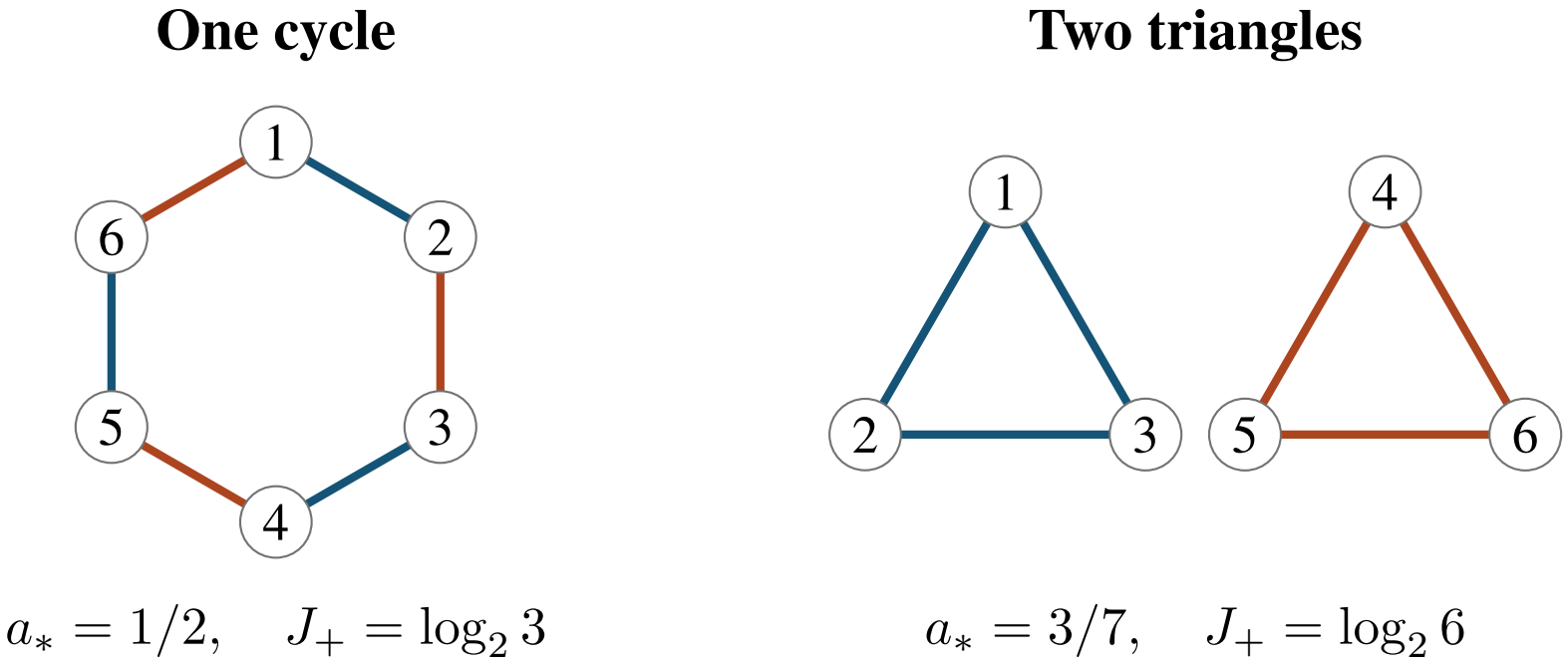

\paragraph{Four entries.}
If the only possible edges are $12$ and $34$, checking vertices 1 and 3 suffices. For the complete graph on four vertices, each vertex still appears half the time. Now each pair of checks misses exactly one of the six edges, and any edge can be missed. At zero imbalance $J_0=\log_2(6/5)$. To guarantee edge $i$ a row must distribute at least one unit of miss probability over the other five. Hence $\sum_{j\ne i}b_j\ge1$ for every $i$. Summing proves $a_*\ge1/5$. Equality requires $b_j=1/5$ for every $j$ and is attained by missing a uniformly chosen edge other than $i$. No row can then guarantee a second edge. Thus $J_+=\log_2 6$.

This argument transfers a bound from checks to records without identifying their decision trees. For instance, a verifier with five reads of six single-mark positions can skip exactly on positions labeled $12$ and $34$. A two-read verifier of four vertices cannot implement this rule while consulting on a blank. Whatever its first read, a zero leaves a triangle with just one desired edge. A second hit leaves two possible edges, and a second miss cannot be distinguished from a blank. Randomization cannot produce a missing deterministic vector.

\paragraph{Six entries.}
Now take a six-cycle and two disjoint triangles. Both have six possible records with entropy $\log_2 6$. Two reads hit at most four edges. Choosing uniformly among the pairs that hit four covers every edge equally often, so both have $J_0=\log_2(3/2)$. In the cycle, color edges alternately blue and red. In the second graph color one triangle blue and the other red. Write $B,D'$ for the sums of the three budgets $b_i$ of each color.

In the cycle every pair of reads misses at least one edge of each color. Every choice of one blue and one red edge can be the exact missed pair. Indeed, removing their endpoints leaves two vertices that hit every other edge if the edges are opposite. For adjacent edges choose the two outer vertices of the remaining three-vertex path. A report guaranteeing a blue edge $i$ therefore requires $B-b_i\ge1$. Summing gives $B\ge3/2$, and likewise $D'\ge3/2$. Equality forces all budgets to be $1/2$. Each report can guarantee at most one edge per color. For any designated blue and red edge, miss one of the other two of each color uniformly. This realizes all nine pairs, giving $a_*=1/2$ and $J_+=\log_2 3$.

For two triangles a row can also inspect two vertices of the same triangle, covering all its edges while missing the entire other triangle. For a row guaranteeing a blue edge $i$, let $u$ be the probability of using both reads on blue vertices. We may pad shorter searches to two distinct vertices. Both reads on red would miss $i$. Thus $B-b_i\ge1-u$ and $D'\ge1+2u$, whence $2(B-b_i)+D'\ge3$. Summing over the blue edges and then interchanging the colors gives
\[
 4B+3D'\ge9,\qquad 3B+4D'\ge9.
\]
Consequently $a_*\ge3/7$. At equality $B=D'=9/7$ and every $b_i=3/7$. For a designated blue edge inspect two blue vertices with probability $1/7$. Otherwise miss a uniformly chosen other blue edge and a uniformly chosen red edge by checking one vertex of each color. All five other edges are missed with probability $3/7$. The inequalities force this saturation for any row guaranteeing $i$, so it cannot guarantee a second edge. The same construction works for red. Hence $J_+=\log_2 6$.

With the table in Example~1 below, $\eps=0.001$ and $\mu=1/2$, the two graphs even have the same silent cost. A silent rule can hit at most four of six edges on its consulting blank paths. Its blank skip probability is at most $\eps/D=0.02$ by~\eqref{eq:patternrisk}. Using that probability to skip unconditionally and otherwise checking a pair that hits four achieves $(1-0.02)(1/2+1/6)=49/75$. At the exact optimum, the common zero-imbalance rate is $0.287$ bits per item. The right limits are $0.777$ and $1.267$ bits per item. The triangles permit fewer omissions at the optimum, but attaining that improvement requires a more precise report.

\subsection{How much is gained by allowing a few more consultations?}\label{sec:patternlimit}

Suppose we allow an additional $\eta$ consultations per item, keeping the risk limit fixed. Put $R_t(\eta)=\min\{R:V_t(R)\le C_t+\eta\}$. In the general model, if the signal law converges in total variation and $\eps>0$, any fixed $\eta>0$ removes the discontinuity. With $d_t=\delta_t/(\eps+\delta_t)$ as in Section~\ref{sec:stability},
\begin{equation}\label{eq:approxall}
 |R_t(\eta)-R_0(\eta)|\le H(X)\frac{2d_t}{\eta+2d_t}.
\end{equation}
Indeed a rate sufficient at zero gives cost at most $C_t+\eta+2d_t$ under the new law. Mixing in the new direct optimum with weight $2d_t/(\eta+2d_t)$ attains the required cost. Describing the record itself costs at most $H(X)$ in the menu representation. Interchange the laws to obtain the other direction. This bound only requires $\eps>0$ and a fixed law of $(X,S,G,H)$.

The scale at which $\eta$ matters can be found exactly for the records in Theorem~\ref{thm:patterns}. Put $h_{\rm av}=\sum_A\pi_A h_A$ and let $F(x)$ be the smallest mean $J(\mathcal S)$ among mixtures of covers whose mean exposure is at most $x$. This is the lower boundary of a finite convex hull with unused exposure allowed. It is continuous on $[a_*,h_{\rm av}]$ and has endpoint values $J_+$ and $J_0$.

\begin{corollary}\label{cor:patternslope}
For fixed record law and $t\downarrow0$, $\eta\to0$, $\eta/t\to c\in[0,\infty]$,
\begin{equation}\label{eq:patternlimit}
 R_t(\eta)\longrightarrow p\zeta F\left(\min\left\{h_{\rm av},a_*+\frac{\Delta_0 c}{p\zeta}\right\}\right).
\end{equation}
\end{corollary}
\begin{proof}
Take a sequence of optimal mixtures on a subsequence realizing the lower limit. By the finite bounds in Section~\ref{app:rate} we can take a further subsequence on which the menu weights, rows and channels converge. Using the cost bound and~\eqref{eq:patternrisk} without the dual estimate gives
\[
 C-\mu\zeta\ \ge\
 p(1-\Delta_{\max}/\Delta_0)\langle e\rangle+
 (pt/\Delta_0)\langle W\rangle .
\]
As $C\to\mu\zeta$, the mean of $e$ tends to zero. The same risk bound then gives $\liminf\langle z\rangle\ge\zeta$, while cost gives the reverse upper bound. Hence the nominal cost bound is tight in the limit. Each surviving limiting menu with $z>0$ induces a cover as in the proof above, with $W\ge z a(\mathcal S)$. Give it its limiting weight times $z/\zeta$. These weights sum to one. Since $C_t-\mu\zeta=(pt/\Delta_0)a_*\zeta_t$, their mean exposure is at most $a_*+\Delta_0 c/(p\zeta)$ when $c$ is finite. Their mean information multiplied by $p\zeta$ lower bounds the limiting rate because $z\le1$. For $c=\infty$ use the unrestricted endpoint.

Conversely take a mixture attaining $F(x)$ with actual mean exposure $\bar a\le x$. Use these checking menus with total weight $D\zeta/(D-pt x)$ and use $G$ unconditionally otherwise. The risk bound holds since $\bar a\le x$. The extra cost over $C_t$ is
\[
 (p\zeta/\Delta_0)t(x-a_*)+O(t^2).
\]
For finite positive $c$, approach the claimed argument of $F$ from below whenever it exceeds $a_*$. The strict first-order slack gives eventual feasibility at each such $x$. Use the exact endpoint for $c=0$ or $h_{\rm av}=a_*$ and the full budget for $c=\infty$. Continuity proves the claim.
\end{proof}

\section{When a single entry suffices}\label{sec:mark}
For one mark per nonblank record the common-budget test has a closed form. In the notation of Section~\ref{sec:patterns}, take $\mathcal A$ to consist of singletons, $h_A=1$, and all $\Delta_A=\Delta$. We denote $t$ by $\lambda$ in this calculation. If that entry is usually near the beginning of the record, the verifier might prefer to check the first few positions on every item. We ask which positions are worth checking regardless of the report and how much the sender must say about the rest.

A binary record of length $q$ is blank with probability $\mu\in(0,1)$ and otherwise has one mark. Conditional on a mark, its location $J$ has known probabilities $\pi_1\ge\cdots\ge\pi_q>0$. Write $p=1-\mu$ and take $1\le K<q$. The class is fair and independent of the record. On blanks the joint correctness table is the same in both classes, with machine error exceeding human error by $\Delta_0>0$. The blank signal is unrestricted.

On marks the joint law of correctness and signal is the same across locations and classes, up to relabeling signals within a class. Let $B_z,C_z$ be the conditional masses with signal $z$ on which only $G$ errs and only $H$ errs, respectively. For $\gamma_z=B_z-C_z$, define
\[
 \Delta=\sum_z\gamma_z,\qquad \lambda=\sum_z(-\gamma_z)_+ .
\]
Thus $\Delta$ measures the difference in error rates. The groups in which the machine is more accurate contribute a total advantage of $\lambda$, weighted by their frequencies. A signal revealing $G$ gives $\lambda=C_{\rm m}=\sum_z C_z$. With the correctness table fixed, any $\lambda$ from $(-\Delta)_+$ to $C_{\rm m}$ is possible. A binary signal can put mass $\lambda$ from the only-$H$-wrong cell alone in one group and all remaining mass in the other.

\subsection{How omissions use up the error allowance}
Apply the reduction in Section~\ref{sec:excess} within each row. For a menu row $r$, let $T_r(j)$ be its skip probability averaged over a fair prediction at location $j$, with $0$ denoting a blank. Write $w=\max_r T_r(0)$, $U_j=\max_r T_r(j)$, $L_j=\min_r T_r(j)$ and
\[
 u=\sum_j\pi_j U_j,\qquad W_\pi=\sum_j\pi_j(U_j-L_j).
\]
In assessing each class the sender can choose a row attaining $U_j$ when $\gamma_z>0$ and one attaining $L_j$ otherwise. Averaging the two class risks gives a necessary condition for a feasible menu,
\begin{equation}\label{eq:charge}
 Dw+p\Delta u+p\lambda W_\pi\le\eps,\qquad D=\mu\Delta_0.
\end{equation}
For mixtures the condition holds on average. The nominal skip probability is at most $\mu w+pu$. Increasing the chance of finding the mark saves consultations, but if the sender can also conceal it, the range $W_\pi$ carries a price.

\paragraph{The whole curve from the same menu.}
In fact we can attain the curve using menus for which the left side of~\eqref{eq:charge} is the exact excess. Take rows that use the same skip probabilities for both predictions and the same probability $w$ on blanks. Let $U$ index the nominal row on a mark, drawn from a channel given $J$. On blanks draw a row from its marginal law. For this menu the information, consultation rate and excess in \emph{each} class are
\begin{align}
 I&=p I(J;U),\quad L=1-\mu w-p\E[T_U(J)],\nonumber\\
 B_s-b_s&=Dw+p\Delta u+p\lambda W_\pi .\label{eq:common}
\end{align}
Here the expectation and mutual information use the joint law on marks. Theorem~\ref{thm:rate} applied to mixtures of these triples gives $V_\eps(R)$ exactly. In particular, the signal law enters the entire curve through the single number $\lambda$.

To see why this restriction costs nothing, first average the two prediction branches. Raise each row's blank skip probability to $w$ and, at location $j$, raise its skip probability to at least $\min\{w,U_j\}$. This leaves $U_j$ unchanged and can only reduce the range. The row remains implementable by the read constraints in Section~\ref{sec:sym}. All rows now agree on blanks, so matching the marginal report law there can only save information (Appendix~\ref{app:weighted}). In this form a report can save consultations through $\E[T_U(J)]$ while increasing the price of omissions through $W_\pi$. 

When locations are uniform, a pointer leaves $K-1$ reads to search elsewhere. If the sender names a wrong location, the mark escapes these reads with probability $t=(q-K)/(q-1)$. Appendix~\ref{app:hull} shows exactly when this rule improves on silence for any $\eps$. For example, when $\Delta=0$ and $0<\eps<D$, the pointer helps precisely when
$\lambda<\mu\Delta_0(q-1)/(q-pK)$.

\paragraph{Example 1.}\label{ex:table}
To vary what the sender knows while keeping both error rates fixed, take uniform locations, $\mu=1/2$ and the following table.
\begin{center}
\small\setlength{\tabcolsep}{3pt}
\begin{tabular}{lrrrr}
\toprule
 & both correct & only $G$ errs & only $H$ errs & both err\\
\midrule
Blank & 0.75 & 0.15 & 0.05 & 0.05\\
Mark  & 0.70 & 0.10 & 0.10 & 0.10\\
\bottomrule
\end{tabular}
\end{center}
Here $D=0.05$, $\Delta=0$ and $\lambda=\tfrac12\sum_z|\gamma_z|$ (denoted $\kappa$ in equal-accuracy calculations). To recover Figure~\ref{fig:frontier}, let binary $Z$ equal $G$ with probability $0.51$ on blanks (independent of all else given $G$), and on marks set $\PP(Z=G)$ across the four columns to
\begin{equation}\label{eq:xi}
 (0.50,\ 0.50+\xi,\ 0.50,\ 0.60-\xi),\quad 0\le\xi\le 0.10 .
\end{equation}
The two varying cells have equal mass, fixing both $(X,S,G,Z)$ and $(X,S,G,H)$, yet giving $\kappa=\xi/10$ and consultation rates $49.00\%$ vs.\ $89.96\%$ at $q=1024,K=1,\eps=0.001$. Even fixing three exact four-way marginals—$(X,S,G,H)$, $(X,S,G,Z)$ and $(X,G,H,Z)$—leaves $\full$ unidentified across $[49.00\%,97.95\%]$ (Proposition~\ref{prop:partial}, Appendix~\ref{app:partial}).

\subsection{How much of the address is needed?}\label{sec:boundary}
Return to an arbitrary location law. Write $C_\lambda=\full$ and let $R_\lambda(\eta)$ be the least rate at which $V_\eps(R)\le C_\lambda+\eta$ for this signal law. Here $\eta$ allows more consultations. The error allowance $\eps$ stays fixed. Suppose $0\le\Delta<\Delta_0$ and
$p\Delta<\eps<\mathcal E=D+p\Delta$. Thus using $G$ on every mark would meet the limit if marks were recognizable, but using $G$ on every item would not.

Suppose we always inspect the first $j$ positions. On the remaining positions we check a reported address and sample $K-j-1$ other positions uniformly. Conditional on a mark, the largest probability that it escapes inspection is
\[
 a_j=P_{>j}\frac{q-K}{q-j-1},\qquad P_{>j}=\sum_{i>j}\pi_i .
\]
Each additional fixed check removes a possible hiding place but leaves one fewer read to search elsewhere. Write $\pi_{>j}=(\pi_{j+1},\ldots,\pi_q)$. Let $s$ be the largest minimizer of $a_j$ over $0\le j<K$, and set
\[
 a_*=a_s,\quad \zeta=\frac{\mathcal E-\eps}{D},\quad
 \zeta_\lambda=\frac{D\zeta}{D-p\lambda a_*}.
\]

\begin{corollary}[Communication at the minimum]\label{thm:sharp}
For all sufficiently small realizable $\lambda\ge0$, $C_\lambda=\mu\zeta_\lambda$. For $\lambda>0$ in this range,
\[
 R_\lambda(0)=p\zeta_\lambda P_{>s} H(\pi_{>s}/P_{>s}),
\]
where $H(\cdot)$ denotes entropy in bits. At $\lambda=0$,
\[
 R_0(0)=p\zeta\min_{\substack{0<f_i\le1\\\sum_i f_i\le K}}
               \sum_i\pi_i\log_2(1/f_i).
\]
If $C_{\rm m}>0$, the exact rate is continuous from the right at zero if and only if $K=1$ or
\begin{equation}\label{eq:concentration}
 \pi_{K-1}\ \ge\ \sum_{i=K}^q\pi_i\qquad(K\ge2).
\end{equation}
\end{corollary}

\paragraph{Why the fixed checks suffice.}
On a mark outside the first $s$ positions the sender reports its address. On every other record it draws an address from the same tail distribution. The report thus carries information only about which tail position to inspect. In this menu we consult on a miss, giving $(w,u,W_\pi)=(0,1,a_*)$. The menu that always uses $G$ has $(1,1,0)$. Substituting both triples in~\eqref{eq:common}, the first menu costs $\mu$ consultations at excess $p(\Delta+\lambda a_*)$ and the second costs zero at excess $\mathcal E$. Their mixture in Theorem~\ref{thm:rate} meets the cap with equality when the first has weight $\zeta_\lambda$. Only this fraction of the items needs a description.

Why can we insist on finding a rare mark? Inequality~\eqref{eq:rare} shows that a positive average shortfall $\langle e\rangle$ strictly increases cost. The location-specific version~\eqref{eq:weighted-cost} in Appendix~\ref{app:weighted} makes this explicit even at ties. The blank-path argument then gives a cover. It remains to solve its exposure problem. Consider a rule that always consults on blanks and finds every nominally reported mark. Let $b_i$ be the largest probability of missing a mark at $i$ over reports. A report guaranteeing a hit at $j$ leaves at least $q-K$ other positions unchecked, so $\sum_{i\ne j} b_i\ge q-K$. Minimizing $\sum_i\pi_i b_i$ subject to these inequalities gives exactly $a_*$. At equality, a report can cover at most one of the remaining tail positions when the cutoff is strict. This forces the tail entropy in the theorem. Appendix~\ref{app:weighted} proves the bound for arbitrary mixtures, treats ties, and gives an explicit range in~\eqref{eq:weak-range}.

The interior assumption matters. With three equally likely locations, two reads, $\mu=0.5$, $\Delta_0=0.10$, $\Delta=0.05$ and $\eps=0.01$, the budget is below $p\Delta$. Equation~\eqref{eq:charge} bounds the skip probability by $\eps/\Delta=0.20$. A silent verifier checks a random pair with probability $0.6$ and skips only on a hit. It attains $0.20$ for every signal, although the location inequality fails.

With no signal imbalance, a report can instead identify any set of $K$ positions containing the mark. The $f_i$ in the theorem are inclusion probabilities under the marginal law of this set. The minimizer is $f_i=\min\{1,\pi_i/\tau\}$, where $\tau$ makes $\sum_i f_i=K$. In contrast, the exact positive-signal rate uses $f_i=1$ on the first $s$ positions and $f_i=\pi_i/P_{>s}$ elsewhere. These sum to $s+1$, so they can minimize the zero-signal rate only if $s=K-1$. They then coincide precisely when each fixed position is at least as likely as the whole remaining tail. For uniform locations, the rate per marked item in an active menu falls from $\log_2 q$ to $\log_2(q/K)$. 

\begin{figure}[htbp]
\centering
\begin{tikzpicture}[x=1.52cm,y=1.52cm,font=\small]
\begin{scope}
\node[anchor=west] at (-0.1,2.66) {Two reads, four locations};
\foreach \y/\lab in {2.05/Address,1.16/Fixed first,0.27/Pair}{
 \node[anchor=west] at (-0.1,\y) {\lab};
 \foreach \j in {1,2,3,4}{
  \draw[black!40,rounded corners=1pt] (1.01+0.44*\j,\y-0.195) rectangle (1.40+0.44*\j,\y+0.195);
  \node[black!65] at (1.205+0.44*\j,\y) {\j};
 }}
\foreach \y in {2.05,1.16,0.27}{
 \fill[deep,rounded corners=1pt] (2.33,\y-0.195) rectangle (2.72,\y+0.195);
 \node[white] at (2.525,\y) {3};}
\fill[rust,rounded corners=1pt] (1.45,0.965) rectangle (1.84,1.355);
\node[white] at (1.645,1.16) {1};
\fill[deep,rounded corners=1pt] (2.77,0.075) rectangle (3.16,0.465);
\node[white] at (2.965,0.27) {4};
\foreach \j in {1,2,4}{
 \draw[rust,very thick] (1.05+0.44*\j,1.79)--(1.36+0.44*\j,1.79);}
\node[anchor=west,deep] at (-0.10,-0.36) {Blue entries form the report.};
\end{scope}
\begin{scope}[shift={(4.43,0)}]
\foreach \y/\lab in {0.30/0.8,0.65/1.0,1.525/1.5,2.40/2.0}{
 \draw[black!13] (0,\y)--(3.02,\y);
 \node[left] at (0,\y) {\lab};}
\draw[black!65] (0,2.55)--(0,0.07)--(3.06,0.07);
\foreach \x/\lab in {0/0,0.70/{1/12},2.80/{1/3}}{
 \draw[black!60] (\x,0.07)--(\x,0.01);
 \node[below] at (\x,0.03) {$\lab$};}
\draw[deep,thick](0,2.4)--(0.70,0.98026)--(2.8,0.65)--(3.02,0.65);
\foreach \x/\y in {0/2.4,0.7/0.98026,2.8/0.65}{\fill[deep] (\x,\y) circle (1.4pt);}
\draw[teal,thick,dashed] (0,0.28684)--(3.02,0.28684);
\node[deep,anchor=west] at (0.6,1.93) {Uniform};
\node[teal,anchor=west,fill=white,inner sep=1pt] at (0.95,0.34) {First has mass $1/2$};
\node[rotate=90] at (-0.68,1.32) {$R/(p\zeta)$};
\node at (1.55,-0.52) {$\Delta_0 c_0/(p\zeta)$};
\end{scope}
\end{tikzpicture}
\caption{The mark is at 3. An address leaves one read to sample an underlined position. A fixed first check or a reported pair uses both reads. The right panel gives the limiting rates in~\eqref{eq:joint}. Under uniform locations the three corners correspond to the three rules on the left. With probabilities $(1/2,1/6,1/6,1/6)$, checking 1 in every active item minimizes both exposure and information.}
\label{fig:list}
\end{figure}
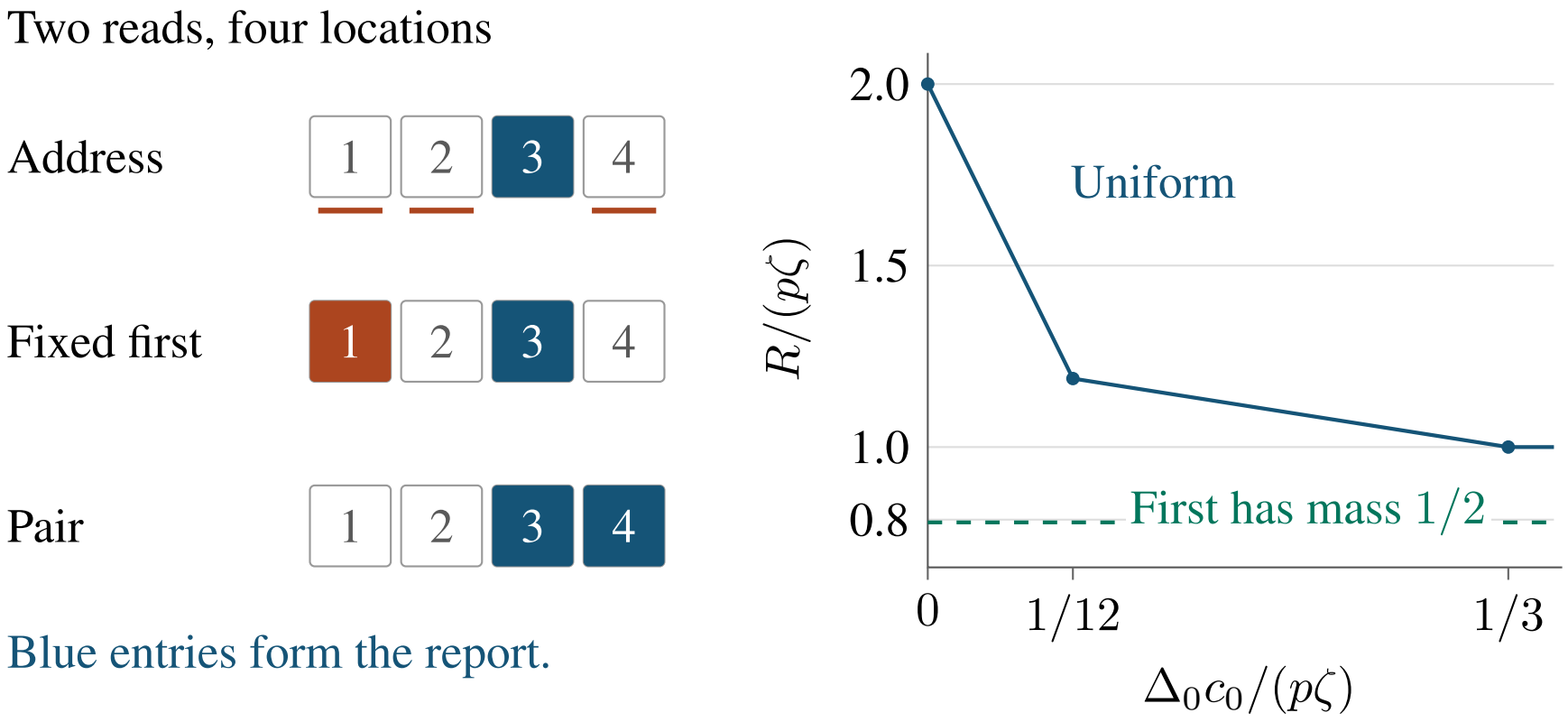

\paragraph{Four locations and two reads.}
Let the first location have probability $a\ge1/4$ and the other three share the remaining mass equally. For zero or one fixed check, the respective worst omission probabilities are $2/3$ and $1-a$. Once $a$ reaches $1/3$, it pays to check the first location on every active item. Yet the rate still jumps at zero signal until $a$ reaches $1/2$. These thresholds answer different questions. For instance, at $a=0.4$ the optimal positive-signal menu always checks the first location. At zero imbalance a random pair need include that location only $80\%$ of the time.

\subsection{Allowing a few more consultations}\label{sec:lists}
How much does it cost to send a list in place of an address? A family $\mathcal S$ of nonempty lists of size at most $K$ must cover all locations. Let $\mathcal I_\pi(\mathcal S)$ be the minimum mutual information between $J$ and a reported list containing it. Define the \emph{exposure} of the cover as the least average probability that an omitted mark escapes detection, taking the worst report at each location,
\[
 a_\pi(\mathcal S)=\min_{b\in[0,1]^q}\pi\cdot b
 \quad\text{s.t.}\quad
 \sum_{i\notin S'}b_i\ge q-K\quad(S'\in\mathcal S).
\]
Indeed, inspect the whole list and include each outside position $i$ with probability $1-b_i$. The budget permits these inclusion probabilities on every report (Section~\ref{sec:sym}).

Let $F_\pi(x)$ minimize average $\mathcal I_\pi$ over mixtures of covers with average $a_\pi$ at most $x$. For fixed $\alpha$ and small $\lambda$, replacing $a_*$ by $\alpha$ in the construction above costs an additional
\[
 \frac{p\zeta}{\Delta_0}\lambda(\alpha-a_*)+O(\lambda^2)
\]
in consultations above $C_\lambda$. Conversely, eliminating $w$ from the cost and risk in~\eqref{eq:common} gives, with brackets denoting menu averages,
\[
 C-\mu\zeta\ge p(1-\Delta/\Delta_0)(1-\langle u\rangle)
     +\frac{p\lambda}{\Delta_0}\langle W_\pi\rangle .
\]
Near the minimum the first term forces almost all nominal marks to be accepted. The locations accepted with certainty by each limiting row form its list. The second term bounds how often these lists let omissions escape inspection (Appendix~\ref{app:weighted}). This is the singleton case of Corollary~\ref{cor:patternslope}. It gives, for $C_{\rm m}>0$ as realizable $\lambda\downarrow0$, $\eta\to0$ and $\eta/\lambda\to c_0\in[0,\infty]$,
\begin{equation}\label{eq:joint}
 R_\lambda(\eta)\to p\zeta F_\pi\!\left(\min\left\{1,a_*+
             \frac{\Delta_0 c_0}{p\zeta}\right\}\right).
\end{equation}
Thus it matters how much extra consultation we allow relative to the signal. The consultation curve itself changes little. At every $R$, denoting the curve at imbalance $\lambda$ by $V_\lambda$, we have
\begin{equation}\label{eq:uniform}
 0\le V_\lambda(R)-V_0(R)\le\frac{p\lambda}{\eps+p\lambda}.
\end{equation}
This follows by using the same menus and mixing in enough human decisions to offset at most $p\lambda$ excess risk (Appendix~\ref{app:joint}).

For uniform locations, Appendix~\ref{app:joint} gives a lower bound on $F_\pi$ attained at $K$ distinct points. In Example~1 with $q=1024$, $K=512$, $\eps=0.001$ and $\lambda=10^{-5}$, exact optimality takes $4.90025$ bits per item. Lists need only $0.49005$ bits per item at the cost of about $24.5$ additional consultations per million items. 

If only an interval $[l,u]$ for $\lambda$ is known and the other parameters are fixed,~\eqref{eq:common} also tells us which curve to use. The upper endpoint sets the risk constraint, while the lower endpoint gives the smallest benchmark cost. The least worst-case regret is therefore
$V_u(R)-C_l=(C_u-C_l)+(V_u(R)-C_u)$ in the weak-signal range (Appendix~\ref{app:robust-budget}). The first difference remains even with unlimited communication.

\section{Learning and calibrating a policy}\label{sec:learn}
Theorem~\ref{thm:rate} assumes a known law. In applications we may have only a sample of paired judgments, and even the set of possible records may be too large to enumerate. We consider what can be computed or learned at the unrestricted endpoint, then return to a fixed communication budget.

\subsection{Implementing a row}\label{sec:sym}
On a blank record, a verifier can inspect at most $K$ positions. A mark elsewhere cannot affect its decision. For a fixed prediction, let $d_0$ and $d_j$ be the probabilities of skipping a consultation on a blank and on a mark at $j$. The exact restrictions on these probabilities are
\[
 \sum_j(d_j-d_0)_+\le K(1-d_0),\qquad
 \sum_j(d_0-d_j)_+\le Kd_0 .
\]
For instance, conditional on consulting on a blank, include position $j$ with probability $(d_j-d_0)_+/(1-d_0)$ and switch to $G$ on a hit. To realize these inclusion probabilities, place consecutive intervals of the prescribed lengths in $[0,K)$ and take those containing a point $U+i$ for $U$ uniform on $[0,1)$ and $i=0,\ldots,K-1$. The opposite switch works the same way.

This gives an $O(q^2|\mathcal Z|)$ LP for any single-mark law. With up to $m$ marks placed uniformly given their count, independently of the judgments, class and signal given that count, the verifier need only track hit counts inside and outside the reported set. The LP then has $O((m+1)^5)$ policy variables (Appendix~\ref{app:multi}).

\subsection{Learning the minimum}
Suppose the training sample contains i.i.d.\ observations of $(X,S,G,H,Z)$, including human answers on items the fitted rule would skip. How many observations suffice to meet both error limits and consult at most $\full+r$ of the time with probability $1-\delta$?

For class masses at least $p_{\min}$, tightening the empirical LP by a total variation bound suffices with
\[
 O\!\left(\frac{|\cX||\mathcal Z|+\ln(1/\delta)}
 {p_{\min}\eps^2r^2}\right)
\]
observations. On single-mark records with a fixed signal alphabet this dependence is minimax optimal up to constants for small positive $\eps,r,\delta$ and $1\le K\le q$. The lower bound allows the correctness table to vary by location.

The cost of learning what the sender knows depends on how much the verifier can read. At $K=q$ it can ignore the report and dispense with $Z$. For $1\le K\le q/64$, $|\mathcal Z|\ge3$, the corresponding lower bound for small $\eps,r,\delta$ is $\Omega((q\sqrt{|\mathcal Z|}+\ln(1/\delta))/(p_{\min}\eps^2 r^2))$. The dependence on the alphabet size remains open between these bounds. Appendix~\ref{app:learn} gives the ranges and proofs.

\subsection{Calibrating a given set of reports}\label{sec:cal}
Often we can specify the messages and a small set of rules in advance. We can then estimate their worst excess errors without learning the entire law. For instance, if the sender observes $G$, the paired loss for one rule in class $s$ is
\[
 Y=\bigl(\ind\{G\ne s\}-\ind\{H\ne s\}\bigr)
 \begin{cases}
 \max_r d_r(X,G)&G\ne s,\\
 \min_r d_r(X,G)&G=s .
 \end{cases}
\]
Its mean equals~\eqref{eq:excess} and bounds the excess for any weaker signal. Agreements contribute zero, so the variance is at most the probability of disagreement in that class.

We use one-sided bounds on these paired means and order statistics for score thresholds. On an independent i.i.d.\ calibration sample, simultaneous bounds allow us to choose the mixture with the fewest empirical consultations subject to both risk limits. With probability at least $1-\delta$, every feasible mixture meets both population limits. The verifier draws its rule privately after the report. All rules must use the same message, or the cost of sending their joint report must be counted (Appendix~\ref{app:cal}). Calibration alone gives no guarantee of closeness to $V_\eps(R)$.

\section{Evidence in two retrieval tasks}\label{sec:data}
We compare particular policies at the same read budget. Their costs need not attain the minimum in Theorem~\ref{thm:rate}. The sender alone can search the full index. If the verifier had free access to the same scores, it could reproduce the nominal ranking without a message. We use existing human judgments and let a deviating sender observe $G$. The comparisons are retrospective. Repeated splits share data, so we report empirical errors separately from the i.i.d.\ guarantee in Section~\ref{sec:cal}.

\subsection{Which references may be reported?}\label{sec:c10n}
On CIFAR-10N \citep{cifarn}, a verifier that checked just one preselected reference per prediction and rank consulted less often than one that accepted a pointer to any of 1,024 references. Restricting which references could be reported reversed the comparison (Table~\ref{tab:nested}).

\begin{table}[t]
\centering
\caption{CIFAR-10N consultation rates (\%) over ten splits. The last two rows hold the silent options fixed and add screened reports. All five rules met both empirical error limits on every split.}\label{tab:nested}
\small\setlength{\tabcolsep}{3pt}
\begin{tabular}{@{}lcr@{}}
\toprule
Rule & Median [min, max] & Split 1\\
\midrule
Matched silent & 57.21 [48.47, 62.84] & 57.42\\
All references & 78.32 [56.95, 81.92] & 80.20\\
Screened on development data & 39.44 [31.62, 46.01] & 38.98\\
\midrule
Silent options alone & 65.07 [48.40, 70.24] & 59.19\\
With screened reports & 40.57 [32.90, 48.87] & 39.31\\
\bottomrule
\end{tabular}
\end{table}

A ridge classifier on frozen ResNet-50 features predicts vehicle or animal. Each consultation obtains a panel decision from three votes. We allow one similarity lookup and $0.1$ percentage points of excess error per class. We split 50,000 images into 5,000 for fitting, 5,000 for development, 24,000 for calibration and 16,000 for evaluation. Five splits group images by annotation batch and five split by image. Annotators overlap even across batch partitions.

The first three rows of Table~\ref{tab:nested} use the same allocation of confidence across rank thresholds. A silent check may preselect a different reference for each prediction and rank. For the screened rule we rank the references within each label on development data. The sender nominally reports the nearest reference in the retained set, without seeing $G$. Choosing the set size on development data saved a median of $17.77$ percentage points relative to matched silence. In the last row the sender supplies four pointers (22 bits). The verifier privately chooses between inspecting one of these pointers and using a silent option. We use $\delta=0.05$ per design and setting in both tasks.

Why does the choice of report matter? Holding either screened policy fixed, we summed the increases in expected error counts under the worst deviation for each class. On every split at least $96\%$ of this increase came from withholding evidence that would have corrected a panel error. Recalibration measures a different cost. With all references and a single rank, allowing selection raised consultations by a median of $5.04$ percentage points over trusted reporting (Appendix~\ref{app:screened}).

\subsection{How many bits identify a useful passage?}\label{sec:mnli}
On MultiNLI \citep{williams2018multinli}, a precise address helped when the verifier could read one passage. With 64 reads, a four-bit block index gave similar consultation rates to a ten-bit address followed by 63 random checks.

\begin{table}[t]
\centering
\caption{MultiNLI median consultation rates (\%) over five splits. Each column gives the allowed excess error per class in percentage points. A message describes one item. The 64-read address rule averages over the private checks at evaluation.}\label{tab:mnli-main}
\small\setlength{\tabcolsep}{5pt}
\begin{tabular}{@{}rlrrr@{}}
\toprule
Reads & Report & Bits & $0.5$ & $1.0$\\
\midrule
1 & None & 0 & 98.87 & 97.75\\
1 & Address & 10 & 82.84 & 78.42\\
64 & None & 0 & 97.16 & 96.30\\
64 & Address & 10 & 82.79 & 78.33\\
64 & Block & 4 & 82.75 & 78.30\\
\bottomrule
\end{tabular}
\end{table}

A classifier predicts entailment from the hypothesis alone. Each record contains the paired premise and 1,023 distractors. A read returns a cosine similarity, a predicted label and a score for that label. The sender reports the address or block of the largest cosine. Each split partitions 6,661 distinct prompts among development, calibration and evaluation. We calibrated against one recorded vote per item, which also contributes to the consensus label. The five splits reuse prompts. At the smaller tolerance, sending a ten-bit address instead of using one fixed position saved a median of $16.03$ percentage points. For the address with 64 reads we average over the 63 random checks at evaluation, keeping the trained and calibrated rule fixed. The median paired differences (block minus address) were $-0.041$ and $-0.029$ percentage points at the two tolerances.

All rules in Table~\ref{tab:mnli-main} met both empirical limits on all splits. At 64 reads each message format required fewer consultations on some splits. For safety we also allowed the sender to withhold all evidence. This conservative bound gives no credit for finding omitted evidence on a random check. The comparison therefore measures the cost of two fixed message formats and cannot test the weak-signal limit in~\eqref{eq:joint} (Appendix~\ref{app:mnli}).

\clearpage
\section{What can a black-box AI system establish?}\label{sec:blackbox}

Suppose an AI assistant recommends renewing a contract. To justify its recommendation it quotes a clause that permits renewal. A reader can check the quotation against the contract. An amendment in a second document may override it. Finding the quoted clause and finding the amendment are different tasks, even if the first quotation is exact.

\paragraph{A test that does not require model access.}
Fix the recommendation before asking for evidence. Freeze the indexed documents and give the verifier direct access to an entry of its choice. A report might name a clause, a document, or a short list of passages. Each format leaves a different number of reads for checking elsewhere. Given a distribution of records and judgments, Section~\ref{sec:sharing} asks which records can receive the same report without increasing the need for human review. The calculation does not require a model's weights, reasoning trace or stated confidence. It does require a way to check the selected entry independently. A second answer from the same service need not provide that access.

On a finite collection one could compare two interfaces to a fixed model. The first requires a document identifier, the second a passage address. Give both verifiers the same total read budget. Record the model's decision, a human judgment obtained without seeing its evidence, and an independent reference outcome. On a subsample, reconstruct the other eligible reports from the frozen collection. One can then measure how often a change of report would remove the evidence on which the rule relies. A protocol that samples only displayed passages cannot in general identify this quantity. Evaluating whether citations support generated claims, as in \citet{gao2023citations}, supplies useful evidence about the displayed material. An omitted amendment may leave every quoted sentence supported.

\paragraph{What the selector knows.}
If the service sees the machine prediction, Section~\ref{sec:excess} gives a worst-case calculation without estimating how well the service can predict a human answer. The conclusion uses binary decisions and the restriction on reversing agreements. If the report is generated before the prediction is available, that bound may be conservative. Figure~\ref{fig:frontier} illustrates why a measurement of agreement with the prediction cannot resolve the difference. Testing particular strategies, as in studies of AI oversight \citep{control}, answers a complementary question about the behavior of a given system.

\paragraph{A prediction for black-box audits.}
For an index of six entries, one can hold fixed the number of useful entries per query, the frequency with which each entry is useful and the accuracy of both judgments. Reassign only the pairs that are useful together, as in Figure~\ref{fig:graphs}. If the interface satisfies the assumptions of Theorem~\ref{thm:patterns}, a change from the cycle to the two triangles raises the limiting rate by $p\zeta$ bits per item. A log of aggregate hit frequencies would miss the change. An audit that records co-occurrences could distinguish the two designs. Applying this prediction to a search engine would require a check that its match patterns and disagreement tables meet the assumptions.

\paragraph{Where the guarantee ends.}
A verifier with access only to returned text cannot infer that the underlying collection is complete. If two collections produce the same accessible transcript under allowed reports, any decision based on that transcript has the same distribution in both. When the correct decisions are opposite, the two conditional error probabilities sum to one. This elementary obstruction disappears if the verifier can obtain a distinguishing observation, for instance from an independently maintained register of amendments. Whether a few such observations suffice depends on which omissions they can reveal.

There is a separate issue of availability. Suppose the consultation budget also had to hold under every deviation. A sender could always use one fixed batch message. Running the verifier with that message hardwired gives a silent protocol with the same safety guarantee, so its worst-case cost cannot beat silence. To obtain a stronger service guarantee one would have to specify what help the sender must provide, or what other evidence the verifier can obtain on its own. The nominal rates in this paper cannot be used as staffing guarantees.

\paragraph{A question for future systems.}
Consider two agents with the same files and the same access rights. One can derive the relevant consequence before a deadline. The other can check a supplied derivation but cannot find it in time. Our inspection model charges for access to the files and treats computation on inspected entries as free. A theory of this second setting would need to keep the files and access rights fixed while charging for deriving and checking a claim. The question would then be which tasks can share a short, independently checkable argument. The shared-report condition provides a finite comparison for such a theory, without identifying a read with a unit of reasoning.

\section{Related work}
\paragraph{Selective disclosure.}
In the persuasion model of \citet{glazer2004}, a receiver can verify one aspect of an argument, and an LP determines the optimal randomized check. Senders can withhold features to obtain a favorable classification \citep{withheld2021} or select a truthful subset of attributes in response to a decision rule \citep{nair2022}. Merlin--Arthur classifiers use cooperative and adversarial feature selection to study interpretability \citep{waldchen}. In \citet{carroll2019minimal} a receiver can verify a single dimension of a strategic message. Our verifier can also purchase a second, fallible judgment. We minimize nominal consultations while controlling errors under every reporting strategy.

\paragraph{Deferral and oversight.}
\citet{samadi} study randomized deferral under multiple distributional constraints. \citet{robust} consider adversarial changes to inputs. Here the sender influences which entries of a fixed input the verifier inspects. Evaluating consultations and errors under different strategies links our problem to algorithms with untrusted advice \citep{advice} and to the tradeoff between usefulness and safety in AI oversight \citep{control}. \citet{griffin2026} model oversight as a game with partial observations.

\paragraph{Communication.}
Strategic communication allows the sender and receiver to have different objectives \citep{strategic,letreust2020}. We apply source coding \citep{shannon} to the nominal channel. A codeword that contributes little to average distortion can still induce a large error if the sender uses it selectively. The symmetric limit of $K$ possible inputs per output is the Shannon case of Theorem~1 of \citet{khouzani2019generalized}. Each output can be replaced by its inverse image without increasing information. Conversely a list containing the input has at most its list size as inverse-image size. We use that inner optimum when all lists of size at most $K$ are available. \citet{basu2020functional} give hypergraph entropy formulas and discontinuities as a fidelity threshold varies. Here the class error tolerance stays fixed. The change is in the information available to a sender who may select any report, which can remove otherwise optimal combinations of sets. With selective omissions, two families of the same list size may differ in how well they protect locations left off a report. The exposure constraint in Section~\ref{sec:lists} captures this difference.

\paragraph{Risk control.}
Classwise error limits also arise in Neyman--Pearson classification \citep{rigollettong2011}. Risk-controlling prediction sets give high-probability risk bounds \citep{rcpsbates}, conformal risk control bounds expected loss \citep{crc}, and learn-then-test uses multiple testing to select a rule \citep{ltt}. Here we require simultaneous upper bounds on two classwise means. Our loss measures the change in error relative to a human on the same item and accounts for the sender's choice of report.

\section{Discussion}
The cycle and the two triangles have the same number of possible records and the same number of matches at each entry. Checking two entries without a report is equally effective in the two problems. Yet when the sender has a little information about disagreements, the triangles admit better protection against omissions at the price of identifying the edge. The distinction lies in which sets of records can share a report under a common bound on omissions. In the general finite model the analogous condition is imposed by~\eqref{eq:jointrows} on all rows of a menu.

How should a verifier spend an extra read? With a uniform mark it can use that read to search outside the reported location. With concentrated evidence it may be better to inspect a particular location on every search. In the regime of Theorem~\ref{thm:sharp},~\eqref{eq:concentration} tells us when the same checks also minimize communication at zero imbalance. The entire consultation curve can change very little even as the shortest description attaining its minimum changes abruptly.

What must we measure to distinguish these cases? In the single-mark model the location frequencies govern the relative value of fixed checks. To price an omission we also need to know how the sender's information is associated with the human answer on disagreements. Figure~\ref{fig:frontier} shows why separate measurements may fail, even with unlimited data.

Our results assume a fixed prediction, a separate inspection budget on each item and a human answer unaffected by the report. Pooling reads or imposing a batch-wide limit on consultations can change the optimum (Appendix~\ref{app:history}). The general reduction allows finite labels, although the simulation in Section~\ref{sec:excess} uses a unique alternative to $G$. The retrieval studies cannot measure how showing evidence changes a human decision.\label{end:body}

\paragraph{Implications for oversight.}
Staffing for the nominal consultation rate may leave too few reviewers when reports change. Classwise limits can conceal high error rates in subgroups, so deployments should pair classwise caps with subgroup-stratified risk audits. Deployment also requires evaluating how people use the evidence and what it costs to store and retrieve it.

\paragraph{Use of AI tools.}
We formulated the research question and developed the theoretical framework guiding the analysis and experiments. Generative AI assisted with mathematical derivations, literature checks, writing and experimental work. Appendix~\ref{app:checks} describes the numerical checks and the finite arguments formalized in Lean. We take full responsibility for the proofs, references and conclusions.

\begingroup
\small
\bibliography{refs}

\begin{thebibliography}{36}
\providecommand{\natexlab}[1]{#1}
\providecommand{\url}[1]{\texttt{#1}}
\expandafter\ifx\csname urlstyle\endcsname\relax
  \providecommand{\doi}[1]{doi: #1}\else
  \providecommand{\doi}{doi: \begingroup \urlstyle{rm}\Url}\fi

\bibitem[Akyol et~al.(2017)Akyol, Langbort, and Ba\c{s}ar]{strategic}
Emrah Akyol, Cedric Langbort, and Tamer Ba\c{s}ar.
\newblock Information-theoretic approach to strategic communication as a
  hierarchical game.
\newblock \emph{Proceedings of the IEEE}, 105\penalty0 (2):\penalty0 205--218,
  2017.
\newblock \doi{10.1109/JPROC.2016.2575858}.

\bibitem[Alvim et~al.(2012)Alvim, Chatzikokolakis, Palamidessi, and
  Smith]{alvim2012gain}
M{\'a}rio~S. Alvim, Kostas Chatzikokolakis, Catuscia Palamidessi, and Geoffrey
  Smith.
\newblock Measuring information leakage using generalized gain functions.
\newblock In \emph{2012 IEEE 25th Computer Security Foundations Symposium},
  pages 265--279. IEEE, 2012.
\newblock \doi{10.1109/CSF.2012.26}.

\bibitem[Angelopoulos et~al.(2024)Angelopoulos, Bates, Fisch, Lei, and
  Schuster]{crc}
Anastasios~N. Angelopoulos, Stephen Bates, Adam Fisch, Lihua Lei, and Tal
  Schuster.
\newblock Conformal risk control.
\newblock In \emph{International Conference on Learning Representations}, 2024.

\bibitem[Angelopoulos et~al.(2025)Angelopoulos, Bates, Cand\`{e}s, Jordan, and
  Lei]{ltt}
Anastasios~N. Angelopoulos, Stephen Bates, Emmanuel~J. Cand\`{e}s, Michael~I.
  Jordan, and Lihua Lei.
\newblock Learn then test: Calibrating predictive algorithms to achieve risk
  control.
\newblock \emph{The Annals of Applied Statistics}, 19\penalty0 (2):\penalty0
  1641--1662, 2025.
\newblock \doi{10.1214/24-AOAS1998}.

\bibitem[Angelopoulos et~al.(2020)Angelopoulos, D\"{u}rr, Jin, Kamali, and
  Renault]{advice}
Spyros Angelopoulos, Christoph D\"{u}rr, Shendan Jin, Shahin Kamali, and Marc
  Renault.
\newblock Online computation with untrusted advice.
\newblock In \emph{11th Innovations in Theoretical Computer Science
  Conference}, volume 151 of \emph{Leibniz International Proceedings in
  Informatics}, pages 52:1--52:15, 2020.
\newblock \doi{10.4230/LIPIcs.ITCS.2020.52}.

\bibitem[Basu et~al.(2020)Basu, Seo, and Varshney]{basu2020functional}
Sourya Basu, Daewon Seo, and Lav~R. Varshney.
\newblock Functional epsilon entropy.
\newblock In \emph{2020 Data Compression Conference}, pages 332--341. IEEE,
  2020.
\newblock \doi{10.1109/DCC47342.2020.00041}.

\bibitem[Bates et~al.(2021)Bates, Angelopoulos, Lei, Malik, and
  Jordan]{rcpsbates}
Stephen Bates, Anastasios~N. Angelopoulos, Lihua Lei, Jitendra Malik, and
  Michael~I. Jordan.
\newblock Distribution-free, risk-controlling prediction sets.
\newblock \emph{Journal of the ACM}, 68\penalty0 (6):\penalty0 43:1--43:34,
  2021.
\newblock \doi{10.1145/3478535}.

\bibitem[Carroll and Egorov(2019)]{carroll2019minimal}
Gabriel Carroll and Georgy Egorov.
\newblock Strategic communication with minimal verification.
\newblock \emph{Econometrica}, 87\penalty0 (6):\penalty0 1867--1892, 2019.
\newblock \doi{10.3982/ECTA15712}.

\bibitem[Charusaie and Samadi(2024)]{samadi}
Mohammad-Amin Charusaie and Samira Samadi.
\newblock A unifying post-processing framework for multi-objective
  learn-to-defer problems.
\newblock In \emph{Advances in Neural Information Processing Systems},
  volume~37, pages 23705--23755, 2024.
\newblock \doi{10.52202/079017-0748}.

\bibitem[Clopper and Pearson(1934)]{clopperpearson1934}
C.~J. Clopper and E.~S. Pearson.
\newblock The use of confidence or fiducial limits illustrated in the case of
  the binomial.
\newblock \emph{Biometrika}, 26\penalty0 (4):\penalty0 404--413, 1934.
\newblock \doi{10.1093/biomet/26.4.404}.

\bibitem[Gao et~al.(2023)Gao, Yen, Yu, and Chen]{gao2023citations}
Tianyu Gao, Howard Yen, Jiatong Yu, and Danqi Chen.
\newblock Enabling large language models to generate text with citations.
\newblock In \emph{Proceedings of the 2023 Conference on Empirical Methods in
  Natural Language Processing}, pages 6465--6488. Association for Computational
  Linguistics, 2023.
\newblock \doi{10.18653/v1/2023.emnlp-main.398}.
\newblock URL \url{https://aclanthology.org/2023.emnlp-main.398/}.

\bibitem[Glazer and Rubinstein(2004)]{glazer2004}
Jacob Glazer and Ariel Rubinstein.
\newblock On optimal rules of persuasion.
\newblock \emph{Econometrica}, 72\penalty0 (6):\penalty0 1715--1736, 2004.
\newblock \doi{10.1111/j.1468-0262.2004.00551.x}.

\bibitem[Greenblatt et~al.(2024)Greenblatt, Shlegeris, Sachan, and
  Roger]{control}
Ryan Greenblatt, Buck Shlegeris, Kshitij Sachan, and Fabien Roger.
\newblock {AI} control: Improving safety despite intentional subversion.
\newblock In \emph{Proceedings of the 41st International Conference on Machine
  Learning}, volume 235 of \emph{Proceedings of Machine Learning Research},
  pages 16295--16336. PMLR, 2024.

\bibitem[Griffin et~al.(2026)Griffin, Thomson, Shlegeris, and
  Abate]{griffin2026}
Charlie Griffin, Louis Thomson, Buck Shlegeris, and Alessandro Abate.
\newblock Games for {AI} control: Models of safety evaluations of {AI}
  deployment protocols, 2026.
\newblock URL \url{https://arxiv.org/abs/2409.07985v2}.
\newblock arXiv:2409.07985v2, May 7.

\bibitem[He et~al.(2016)He, Zhang, Ren, and Sun]{heresnet2016}
Kaiming He, Xiangyu Zhang, Shaoqing Ren, and Jian Sun.
\newblock Deep residual learning for image recognition.
\newblock In \emph{Proceedings of the IEEE Conference on Computer Vision and
  Pattern Recognition}, pages 770--778, 2016.
\newblock \doi{10.1109/CVPR.2016.90}.

\bibitem[He et~al.(2023)He, Gao, and Chen]{he2023debertav3}
Pengcheng He, Jianfeng Gao, and Weizhu Chen.
\newblock {DeBERTaV3}: Improving {DeBERTa} using {ELECTRA}-style pre-training
  with gradient-disentangled embedding sharing.
\newblock In \emph{International Conference on Learning Representations}, 2023.

\bibitem[Hoeffding(1963)]{hoeffding1963}
Wassily Hoeffding.
\newblock Probability inequalities for sums of bounded random variables.
\newblock \emph{Journal of the American Statistical Association}, 58\penalty0
  (301):\penalty0 13--30, 1963.
\newblock \doi{10.1080/01621459.1963.10500830}.

\bibitem[Kaufmann et~al.(2016)Kaufmann, Capp\'{e}, and Garivier]{kaufmann}
Emilie Kaufmann, Olivier Capp\'{e}, and Aur\'{e}lien Garivier.
\newblock On the complexity of best-arm identification in multi-armed bandit
  models.
\newblock \emph{Journal of Machine Learning Research}, 17\penalty0
  (1):\penalty0 1--42, 2016.

\bibitem[Kerrigan et~al.(2021)Kerrigan, Smyth, and Steyvers]{kerrigan}
Gavin Kerrigan, Padhraic Smyth, and Mark Steyvers.
\newblock Combining human predictions with model probabilities via confusion
  matrices and calibration.
\newblock In \emph{Advances in Neural Information Processing Systems},
  volume~34, pages 4421--4434, 2021.

\bibitem[Khouzani and Malacaria(2019)]{khouzani2019generalized}
M.~H.~R. Khouzani and Pasquale Malacaria.
\newblock Generalized entropies and metric-invariant optimal countermeasures
  for information leakage under symmetric constraints.
\newblock \emph{IEEE Transactions on Information Theory}, 65\penalty0
  (2):\penalty0 888--901, 2019.
\newblock \doi{10.1109/TIT.2018.2883705}.

\bibitem[Krishnaswamy et~al.(2021)Krishnaswamy, Li, Rein, Zhang, and
  Conitzer]{withheld2021}
Anilesh~K. Krishnaswamy, Haoming Li, David Rein, Hanrui Zhang, and Vincent
  Conitzer.
\newblock Classification with strategically withheld data.
\newblock In \emph{Proceedings of the AAAI Conference on Artificial
  Intelligence}, volume~35, pages 5514--5522, 2021.
\newblock \doi{10.1609/aaai.v35i6.16694}.

\bibitem[Krizhevsky(2009)]{krizhevsky}
Alex Krizhevsky.
\newblock Learning multiple layers of features from tiny images.
\newblock Technical report, University of Toronto, 2009.

\bibitem[Le~Treust and Tomala(2021)]{letreust2020}
Ma{\"e}l Le~Treust and Tristan Tomala.
\newblock Point-to-point strategic communication.
\newblock In \emph{2020 IEEE Information Theory Workshop (ITW)}, pages 1--5,
  2021.
\newblock \doi{10.1109/ITW46852.2021.9457639}.

\bibitem[Montreuil et~al.(2025)Montreuil, Carlier, Ng, and Ooi]{robust}
Yannis Montreuil, Axel Carlier, Lai~Xing Ng, and Wei~Tsang Ooi.
\newblock Adversarial robustness in two-stage learning-to-defer: Algorithms and
  guarantees.
\newblock In \emph{Proceedings of the 42nd International Conference on Machine
  Learning}, volume 267 of \emph{Proceedings of Machine Learning Research},
  pages 44699--44725. PMLR, 2025.

\bibitem[Mozannar and Sontag(2020)]{mozannar2020}
Hussein Mozannar and David Sontag.
\newblock Consistent estimators for learning to defer to an expert.
\newblock In \emph{Proceedings of the 37th International Conference on Machine
  Learning}, volume 119 of \emph{Proceedings of Machine Learning Research},
  pages 7076--7087. PMLR, 2020.

\bibitem[Nair et~al.(2022)Nair, Ghalme, Talgam-Cohen, and Rosenfeld]{nair2022}
Vineet Nair, Ganesh Ghalme, Inbal Talgam-Cohen, and Nir Rosenfeld.
\newblock Strategic representation.
\newblock In \emph{Proceedings of the 39th International Conference on Machine
  Learning}, volume 162 of \emph{Proceedings of Machine Learning Research},
  pages 16331--16352. PMLR, 2022.

\bibitem[Newman and Wigderson(1995)]{newman1995hypergraph}
Ilan Newman and Avi Wigderson.
\newblock Lower bounds on formula size of {Boolean} functions using hypergraph
  entropy.
\newblock \emph{SIAM Journal on Discrete Mathematics}, 8\penalty0 (4):\penalty0
  536--542, 1995.
\newblock \doi{10.1137/S0895480190283595}.

\bibitem[Peterson et~al.(2019)Peterson, Battleday, Griffiths, and
  Russakovsky]{cifar}
Joshua~C. Peterson, Ruairidh~M. Battleday, Thomas~L. Griffiths, and Olga
  Russakovsky.
\newblock Human uncertainty makes classification more robust.
\newblock In \emph{Proceedings of the IEEE/CVF International Conference on
  Computer Vision}, pages 9616--9625, 2019.
\newblock \doi{10.1109/ICCV.2019.00971}.

\bibitem[Rigollet and Tong(2011)]{rigollettong2011}
Philippe Rigollet and Xin Tong.
\newblock {Neyman--Pearson} classification, convexity and stochastic
  constraints.
\newblock \emph{Journal of Machine Learning Research}, 12:\penalty0 2831--2855,
  2011.

\bibitem[Shannon(1959)]{shannon}
Claude~E. Shannon.
\newblock Coding theorems for a discrete source with a fidelity criterion.
\newblock In \emph{IRE International Convention Record}, volume~7, pages
  142--163, 1959.
\newblock Part 4.

\bibitem[Tong et~al.(2018)Tong, Feng, and Li]{tongnp2018}
Xin Tong, Yang Feng, and Jingyi~Jessica Li.
\newblock {Neyman--Pearson} classification algorithms and {NP} receiver
  operating characteristics.
\newblock \emph{Science Advances}, 4\penalty0 (2):\penalty0 eaao1659, 2018.
\newblock \doi{10.1126/sciadv.aao1659}.

\bibitem[Tsybakov(2009)]{tsybakov2009}
Alexandre~B. Tsybakov.
\newblock \emph{Introduction to Nonparametric Estimation}.
\newblock Springer, 2009.
\newblock \doi{10.1007/b13794}.

\bibitem[W\"{a}ldchen et~al.(2024)W\"{a}ldchen, Sharma, Turan, Zimmer, and
  Pokutta]{waldchen}
Stephan W\"{a}ldchen, Kartikey Sharma, Berkant Turan, Max Zimmer, and Sebastian
  Pokutta.
\newblock Interpretability guarantees with {Merlin--Arthur} classifiers.
\newblock In \emph{Proceedings of the 27th International Conference on
  Artificial Intelligence and Statistics}, volume 238 of \emph{Proceedings of
  Machine Learning Research}, pages 1963--1971. PMLR, 2024.

\bibitem[Waudby-Smith and Ramdas(2024)]{bettingmean}
Ian Waudby-Smith and Aaditya Ramdas.
\newblock Estimating means of bounded random variables by betting.
\newblock \emph{Journal of the Royal Statistical Society: Series B},
  86\penalty0 (1):\penalty0 1--27, 2024.
\newblock \doi{10.1093/jrsssb/qkad009}.

\bibitem[Wei et~al.(2022)Wei, Zhu, Cheng, Liu, Niu, and Liu]{cifarn}
Jiaheng Wei, Zhaowei Zhu, Hao Cheng, Tongliang Liu, Gang Niu, and Yang Liu.
\newblock Learning with noisy labels revisited: A study using real-world human
  annotations.
\newblock In \emph{International Conference on Learning Representations}, 2022.

\bibitem[Williams et~al.(2018)Williams, Nangia, and
  Bowman]{williams2018multinli}
Adina Williams, Nikita Nangia, and Samuel~R. Bowman.
\newblock A broad-coverage challenge corpus for sentence understanding through
  inference.
\newblock In \emph{Proceedings of the 2018 Conference of the North American
  Chapter of the Association for Computational Linguistics: Human Language
  Technologies}, pages 1112--1122. Association for Computational Linguistics,
  2018.
\newblock \doi{10.18653/v1/N18-1101}.

\end{thebibliography}
\bibliographystyle{plainnat}
\endgroup
\clearpage
\appendix
\small
\section{The direct program and the role of history}\label{app:history}

\begin{center}
\small
\begin{tabular}{ll}
\toprule
Symbol & Meaning\\
\midrule
$X,S,G,H,Z$ & Record, class, machine prediction, potential human answer, sender signal\\
$N,K,M$ & Batch length, reads per item, maximum number of batch messages\\
$e,\sigma,V$ & Nominal encoder, deviating sender, verifier\\
$b_s,\eps,\beta_s$ & Human error, excess allowance, class limit $b_s+\eps$\\
$p_r,d_r(x,g)$ & Distribution over trees and skip probability in report row $r$\\
$\silent,\full,V_\eps(R)$ & Minimum consultation rates with no, unrestricted and rate-limited messages\\
$\mu,p,q,\rho$ & Blank mass, marked mass, number of locations, inspection fraction $K/q$\\
$\Delta_0,\Delta,\lambda$ & Error gaps on blanks and marks, negative disagreement mass on marks\\
$w,u,W_\pi$ & Blank maximum, weighted mean of marked maxima and weighted mean range\\
$\pi_i,P_{>j},a_j$ & Location mass, tail mass and omission probability after $j$ fixed checks\\
$s,a_*,\zeta_\lambda$ & Chosen number of fixed checks, minimum exposure and active menu weight\\
$\mathcal I_\pi,a_\pi,F_\pi$ & List information, exposure and minimum information at a given exposure\\
$R_\lambda(\eta)$ & Least asymptotic rate within $\eta$ of optimal cost at imbalance $\lambda$\\
$m,n,r,\delta$ & Mark bound, sample size, consultation regret allowance, failure probability\\
\bottomrule
\end{tabular}
\end{center}

\paragraph{Finite computation.}
For fixed $N$ and $M$, an exact but generally exponential procedure complements~\eqref{eq:lp}. Once the verifier is fixed, the objective is linear in the nominal encoder and the constraints do not depend on it. An optimal encoder can therefore assign one deterministic message to each vector of records. For each such map, an LP optimizes a distribution over deterministic causal batch verifiers, with one constraint per position, class and deterministic deviation $(X^N,Z^N)\to\cM$. Conditioning on private randomness shows that the smallest LP value is exact, without any minimax exchange.

For unrestricted communication a dual certificate for~\eqref{eq:lp} uses nonnegative weights $\lambda_s,d_{sxzr}$ with $\sum_r d_{sxzr}=\lambda_s$ for all $(s,x,z)$. The value equals
\[
 \max_{\lambda,d}
 \left\{\sum_{r\in\cX}\min_{f\in\cF}
 \left(\mu_r c_r(f)+\sum_{s,x,z}d_{sxzr}\ell_{sxz}(f)\right)
 -\sum_s\lambda_s\beta_s\right\}.
\]
To obtain this expression, introduce a free variable $b_{sxz}$ for each maximum and assign multipliers $\lambda_s$ to $\sum_{x,z}b_{sxz}\le\beta_s$ and $d_{sxzr}$ to $\ell_{sxz}(p_r)\le b_{sxz}$. Each free variable must have zero coefficient. Minimizing the remaining linear objective over each row simplex selects a deterministic tree. Feasibility and boundedness give strong duality even at zero tolerance.

\paragraph{A failure of constant-message tests.}
Consider the table in Section~\ref{sec:mark} with one possible mark location and a sender that observes both machine predictions. On the first item the verifier follows $H_1$ and retains $G_1$. On the second it inspects the location only if the message bit equals $G_1$, using $G_2$ on a hit and following $H_2$ otherwise. Either constant message gives error $0.15$ in both classes because $G_1$ is an independent fair bit. A sender can instead transmit $G_1$ if $G_2=1$ and $1-G_1$ otherwise. Conditional on a mark, the change in error is $0.10$ for class 0 and $-0.10$ for class 1. Weighting by the mark probability gives errors of $0.20$ and $0.10$. Complementing the message exchanges the two errors. The deviation exploits correlation with the stored prediction.

\paragraph{An exhaustive short check.}
With two locations, two items, one read per item, constant $Z$ and $\eps=0$, the verifier inspects location 1 on the first item. Given hit indicator $b$, it inspects $1+(m\mathbin{\mathrm{xor}}b)$ on the second, using $G$ on a hit and following $H$ otherwise on both items. Since hits depend only on the records, all $2^{3^2}=512$ deterministic senders give error $0.15$ for every position and class. Sending $m=b\mathbin{\mathrm{xor}}\mathbf 1\{X_2=2\}$ gives consultation probabilities $3/4$ and $1/2$, averaging $5/8$. Exact enumeration confirms this minimum for the fixed verifier, above the unrestricted lower bound of $1/2$.

\paragraph{Shared inspection budgets.}
Pooling two reads across two items changes even the silent optimum. In the same two-location model without messages, the verifier first inspects coordinate 1 on item 1. After a miss it inspects the other coordinate on item 1, and after a hit it inspects the first coordinate on item 2. Using $G$ on a hit and following $H$ otherwise gives hit probabilities $1/2$ and $(1/4)^2$. The consultation rate falls from $3/4$ with one read per item to $23/32$. All class errors at each position are unchanged because conditional on the record, selection of a mark is independent of the judgments.

\paragraph{Dependence on presentation.}
Suppose a direct policy consults last and displaying a record can change the answer from $H$ to $H'$. Coupling the answers on the same item while retaining the original human benchmark bounds the increase in error under each deviation by the class probability of $\{Q=1,\ H'\ne H\}$. Given a uniform upper bound $\eta_s$ on this conditional probability, designing for tolerance $\eps-\eta_s$ in class $s$ suffices when the difference is nonnegative. This calculation assumes that presentation leaves the consultation decision unchanged and provides no estimate of $\eta_s$. Allowing the sender to alter the initial prediction would also change the model.

\subsection{A worst-case consultation budget}\label{app:cap}
Consider the additional constraint $\sup_\sigma N^{-1}\sum_i\E_{\sigma,V}Q_i\le7/8$. One deviation must now maximize the sum, whereas~\eqref{eq:cap} tests each position separately.

\begin{proposition}\label{prop:cap}
In Example 1 with $q=2$, $K=1$, constant signal and $\eps=0$, the one-item minimum under this extra constraint is $5/8$. With two items a feasible protocol costs $9/16$.
\end{proposition}
\begin{proof}
For one item Section~\ref{sec:excess} can only decrease consultations under any report. Every constant report must consult on blanks, since on marks its average excess is zero and on blanks it is positive for any positive skip probability. Thus each row has $T_r(1)+T_r(2)\le1$. With column extrema $U_j,L_j$, we have $U_1+L_2\le1$, $U_2+L_1\le1$ and $(L_1+L_2)/4\ge1/8$ by the new constraint. Nominal skips have probability at most $(U_1+U_2)/4\le3/8$. Mixing a pointer check and a uniform check equally, skipping exactly on hits, attains this value.

For two items let the sender name a location for each, nominally the true location on a mark. Inspect the first pointer. On a hit inspect the second pointer, and on a miss choose the second location uniformly and privately. Skip exactly on hits. Since the sender observes only the records and the two judgments are equally accurate on marks, the class constraints hold for every deviation. Nominal hit probabilities are $1/2$ and $3/8$, giving cost $9/16$. A first hit already gives one skip. A first miss gives an expected half skip if the second item is marked and zero otherwise. Always forcing a first miss minimizes the expected total at $1/4$, so the worst average consultation rate is $7/8$.
\end{proof}
This is an upper bound on the two-item optimum. For separate worst-case caps at each position, the prefix argument applies to consultation probabilities as well as errors.

\subsection{Why matching the signed masses alone can fail}\label{app:counter}
Here the class can affect how a signal splits the two types of disagreement even though the differences agree. Take three equiprobable single marks $A,B,C$, two reads, $\mu=1/2$, $\Delta_0=1$, $\eps=1/3$. On $A$ the two judgments always agree. On $B,C$ put masses $(1/2,1/4)$ on the two types of disagreement (only $G$ wrong, only $H$ wrong), with the remainder on both correct. On $B$ put $(0,t)$ in the negative signal group in class 0 and $(1/4-t,1/4)$ in class 1. On $C$ interchange the classes. Put the remaining masses in the other group. For $0<t<1/4$ the signed masses are $(1/4+t,-t)$ in both classes. We have $(h_A,h_B,h_C)=(0,1,1)$, and a row guaranteeing $A$ must leave at least one of $B,C$ unchecked. Checking $B,C$ together for the other reports therefore gives $a_*=1/3$.

Use this latter check for both $B$ and $C$. On report $A$, check $A$ and then $B$ with probability $1/2-t$ at $G=0$ or $1/2+t$ at $G=1$, checking $C$ otherwise. Skip on a hit and consult on a miss. For small positive $t$ the positive signal group on $B$ prefers the certain hit in both classes. The negative group gains $t(1/2+t)$ over that hit in class 0 and $t^2$ in class 1 by reporting $A$. The gains reverse on $C$. Thus the excess per class in the checking menu is $p\bar\Delta+p(t/2+2t^2)/3$, strictly less than $p\bar\Delta+pt/3$. Mixing with unconditional use of $G$ up to the cap strictly improves on the cost one would obtain by applying~\eqref{eq:patternresult} under the weaker assumption.

\section{What can separate data tables identify?}\label{app:partial}
Take the correctness table of Example 1, $D=0.05$, and the function $F$ in~\eqref{eq:F}. Suppose we can link records to judgments but never observe the true class, human answer and sender's signal together. Even three exact marginal distributions can leave the minimum consultation rate unidentified.

\begin{proposition}\label{prop:partial}
For $q=1024$, $K=1$ and $0<\eps<D$, there exist fixed tables for $(X,S,G,H)$, $(X,S,G,Z)$ and $(X,G,H,Z)$ such that the set of $\full$ over all compatible i.i.d.\ laws is exactly
\[
 \left[\tfrac12(1-\eps/D),\quad
 \tfrac{2047}{2048}(1-\eps/D)\right].
\]
The right endpoint is also the minimum consultation rate of a single protocol feasible for every compatible law.
\end{proposition}
\begin{proof}
For $\theta\in[0,0.06]$, the joint masses of $Z=1$ and the four outcomes, conditional on a mark and class $s$ and listed in the column order of Section~\ref{sec:mark}, are
\[
 \left(0.35+\theta/2,\ 0.05+\theta/2,\ 0.05-\theta/2,\ 0.06-0.02s-\theta/2\right).
\]
The masses for $Z=0$ are the complements within those cells, with the blank law as in~\eqref{eq:xi}. Only the agreement masses depend on $s$, and only the disagreement masses enter~\eqref{eq:excess}. The proof of Proposition~\ref{thm:curve} therefore applies with $\gamma=(\theta,-\theta)$ and $\kappa=\theta$. The first table is fixed by construction. For $Z=1$ the changes in marked mass have signs $(+,+,-,-)$ and magnitude $\theta/2$. They cancel within each $G$ at fixed truth, and within each $(G,H)$ after averaging over the two equally likely classes. The opposite changes at $Z=0$ cancel in the same way, fixing all three tables.

A silent mixture of a fixed check and unconditional use of $G$ attains the right endpoint for every compatible law. Conversely, ignoring $Z$ gives the sender the constant-signal value $F(0)$ as a lower bound. For fixed $\eps>0$, the asymmetric family realizes every intermediate value because $F(\theta)$ is continuous and reaches the silent rate by $\theta=0.06$. This proves sharpness as well as the uniform claim.
\end{proof}

At $\eps=0.001$, the interval runs from $49.00\%$ to $97.95\%$. This example differs from Figure~\ref{fig:frontier} in that the ambiguity survives even with the third table and unlimited data.

\section{Constructing the sparse-record programs}\label{app:multi}

\begin{proposition}[Sparse records]\label{thm:sparse}
Consider binary records of length $q$ with $0\le K\le q$.
\begin{enumerate}
\item Suppose there is at most one mark. For any joint law and a fixed prediction, a row with skip probabilities $d_0,d_1,\ldots,d_q\in[0,1]$ is implementable if and only if
\begin{equation}\label{eq:compact}
\begin{aligned}
 \sum_j\pos{d_j-d_0}&\le K(1-d_0),\\
 \sum_j\pos{d_0-d_j}&\le Kd_0 .
\end{aligned}
\end{equation}
This gives an LP of size $O(q^2|\mathcal Z|)$.
\item With at most $m$ marks, suppose that given their count the locations are uniform and independent of $(S,G,H,Z)$. An exact LP uses $O((m+1)^5)$ policy variables and $O((m+1)^3|\mathcal Z|)$ risk inequalities.
\end{enumerate}
\end{proposition}
\begin{proof}[Construction]
For part~1, only coordinates inspected on the blank path can alter the decision, yielding~\eqref{eq:compact}. Conversely, sample the blank decision, then inspect at most $K$ coordinates and switch on a hit with inclusion probabilities $\pos{d_j-d_0}/(1-d_0)$ (for consultation) or $\pos{d_0-d_j}/d_0$ (for skipping), realized by placing consecutive intervals in $[0,K)$ and selecting those containing $U+i$ ($U\sim\mathrm{Unif}[0,1)$, $i=0,\ldots,K-1$). For part~2, averaging over coordinate permutations makes locations interchangeable inside and outside the reported set of size $r$; padding to $K$ reads forces at least $(K-r)_+$ outside reads, which the verifier draws first in random order, leaving at most $r\le m$ adaptive reads tracked by hit counts alone (Appendix~\ref{app:multi}).
\end{proof}
The sizes exclude coefficient bit lengths and execution costs. For dense records with $K=1$, a fixed row and prediction admit exactly $d(x)=\sum_j v_{j,x_j}$ ($0\le v_{j\ell}\le\pi_j$, $\sum_j\pi_j=1$), though the report alphabet can still grow exponentially.

\paragraph{Single, possibly nonuniform mark.}
Both sums in Proposition~\ref{thm:sparse}(1) range over $j=1,\ldots,q$. For each location, report and prediction, two nonnegative variables bound the signed differences from above. Their respective sums obey the bounds in~\eqref{eq:compact}. Each half-open interval has length at most one, so it contains at most one point of the shifted grid and its inclusion probability equals its length. The resulting skip probability on record $j$ is $d_0+\pos{d_j-d_0}-\pos{d_0-d_j}=d_j$, with an empty selection for $K=0$. The two predictions and at most $q+1$ rows require $O(q^2)$ variables. An additional free variable for each $(s,x,z)$ bounds the terms of~\eqref{eq:excess} for every report, giving the stated LP size. A zero-mass record can be omitted from nominal reports or assigned a copy of a positive-mass row.

\paragraph{Permutation reduction.}
For part 2, let $\mathcal T$ and $\mathcal R$ denote the true and reported sets of marks, respectively, with $m\le q$. The verifier can uniformly permute the record and report together, undoing the permutation on each query. This preserves nominal cost and cannot increase a convex maximum of linear risks. For a report of size $r$ and prediction $b$, the verifier shuffles the locations inside and outside the report independently. Conditional on the overlap pair
\[
 \theta=(k,a)=(|\mathcal T|,|\mathcal T\cap\mathcal R|),
 \quad 0\le k,r\le m,\quad 0\le a\le\min(r,k),\quad 0\le k-a\le q-r,
\]
all strings with the specified counts in each list are equiprobable. The verifier assigns the next unused location in a list to each new virtual name queried by the original tree, without observing $\theta$.

\paragraph{Prefetch and histories.}
After Section~\ref{sec:excess}, padding each path with ignored reads gives $K$ distinct inspections, at least $L=\max(0,K-r)$ of them outside the reported set. The verifier can inspect these $L$ locations in advance and supply their values in order as the simulated tree queries them. Even if the tree inspects inside entries before exhausting this buffer, it requires at most $K-L\le m$ additional reads. Conditional on the number of hits, the buffer order is uniform for every $\theta$. The padded tree thus defines a history-dependent policy after prefetching. Conversely, immediate use of the prefetched values is legal because the budget remains $K$ reads.

Let $i,j$ be the numbers of inside and additional outside reads after prefetch and $x,y$ the total inside and outside hits. For a particular ordered observation history ending at $v=(i,j,x,y)$ the observation factor in its probability under $\theta$ is
\[
 l_\theta(v)=
 \frac{\binom{r-i}{a-x}\binom{q-r-L-j}{k-a-y}}
      {\binom{r}{a}\binom{q-r}{k-a}} .
\]
We interpret impossible binomial coefficients in the numerator as zero. Counting completions of both observed strings, including the initial $L$ reads, gives this expression. The remaining factor depends on the action probabilities along the history and is independent of $\theta$. Hence all histories reaching the same $v$ have identical observation likelihood ratios.

\paragraph{Reference flow.}
Let $\bar l$ average $l_\theta$ uniformly over structurally possible pairs at this $r$, including pairs absent from the fitted law. After excluding states with $\bar l=0$, the initial flow at $(0,0,0,y)$ has mass $\binom Ly\bar l(0,0,0,y)$. Each internal state splits its incoming flow among the nonempty lists. Given a list choice, the two successor states $v'$ have probabilities $\bar l(v')/\bar l(v)$, which sum to one by the binomial identity. At $i+j=K-L$ the flow splits between consultation and skipping. If $f_{r,b}(v)$ denotes the terminal skip flow, the conditional skip probability for each overlap pair is
\[
 d_{r,b}(k,a)=\sum_{v\ {\rm terminal}} f_{r,b}(v)\frac{l_{(k,a)}(v)}{\bar l(v)} .
\]
By the observation factorization, the conditional distribution of histories reaching a state is independent of the pair. Replacing history-dependent actions by their conditional average under the reference law thus preserves flow under every pair. Conversely, normalizing the outgoing action flows by the incoming flow gives action probabilities, with any legal default at zero flow. Induction shows that the policy realizes the prescribed reference flows. The likelihood ratio then recovers the desired conditional probabilities using only shuffled coordinates, observed counts and private randomness.

\paragraph{Objective and constraints.}
With $B_{skz},C_{skz}$ defined as in~\eqref{eq:excess} for the count $k$ in place of the record, every true set of size $k$ admits a report for each feasible pair $(r,a)$. The consultation rate and class excess are
\[
 1-\E d_{k,G}(k,k),\qquad
 \sum_{k,z}\max_{r,a}\{B_{skz}d_{r,1-s}(k,a)-C_{skz}d_{r,s}(k,a)\}.
\]
As in~\eqref{eq:lp}, the maximum comes after averaging over hidden judgments and can be linearized. Each of the four state coordinates takes at most $m+1$ values. With at most $m+1$ report sizes, two predictions and two actions per state, the LP uses $O((m+1)^5)$ flow variables and equations, $O((m+1)|\mathcal Z|)$ envelope variables and $O((m+1)^3|\mathcal Z|)$ risk inequalities. These bounds require the stated symmetry for multiple marks.

\paragraph{Finite checks.}
We compared these constructions with a separate LP retaining labeled coordinates, both replies and reads after consultation. Under arbitrary single-mark laws 111 small instances gave a maximum objective discrepancy below $7.3\cdot10^{-14}$. Under the multiple-mark symmetry assumption 40 instances, half with zero cells, gave discrepancies below $7.6\cdot10^{-14}$. We projected optimal trees to the compressed representation and reconstructed conditional actions and worst risks from compressed solutions. At $q=1024,m=3,K=512,|\mathcal Z|=3$ the implemented count program had 500 variables, 238 equalities and 182 inequalities. This size check used a synthetic joint law. The separate one-mark construction in Appendix~\ref{app:sym} was compared against the labeled solver in 86 cases across both action families.

\section{Proofs for communication and the single-mark model}\label{sec:rate}
\subsection{The complete consultation frontier for uniform locations}\label{app:hull}
Assume uniform locations in this subsection. Write $\rho=K/q$, $h=1-p\rho$, $t=(q-K)/(q-1)$ and $D=\mu\Delta_0$. The excess errors of using the machine on a random inspection hit, unconditionally, and on a pointer hit are $A=p\rho\Delta$, $\mathcal E=D+p\Delta$ and $P=p(\Delta+t\lambda)$, respectively. The pointer check inspects the reported index and $K-1$ uniformly sampled alternatives, so a false pointer misses with probability $t$. On a marked item, a correct report contributes $\gamma_z$ in signal cell $z$ while an incorrect one contributes $(1-t)\gamma_z$; taking the larger in each cell yields $\Delta+t\lambda$.

\begin{proposition}[Value of a pointer]\label{thm:curve}
For every $N$, minimize the second coordinate over the convex hull of the following points with first coordinate at most $\eps$,
\[
 (0,1),\ (A,h),\ (\mathcal E-A,p\rho),\ (\mathcal E,0).
\]
This gives $\silent$. Adding $(P,\mu)$ gives $\full$, attainable with $q^N$ messages. For $0<\eps<\mathcal E$, a pointer strictly improves on silence if and only if
\begin{equation}\label{eq:gain}
 A<\eps,\qquad
 \lambda<\frac{\mu(\Delta_0-\Delta)(q-1)}{qh}.
\end{equation}
\end{proposition}

\paragraph{Reduction to two coordinates.}
The conditional distribution of $G$ given $X$ is uniform by class symmetry. Apply Section~\ref{sec:excess} in each row and write $T_r(x)=(d_r(x,0)+d_r(x,1))/2$. For a menu let $w=\max_r T_r(0)$, $U_j=\max_r T_r(j)$, $L_j=\min_r T_r(j)$, $u=q^{-1}\sum_j U_j$ and $W=q^{-1}\sum_j(U_j-L_j)$. Its nominal cost is at least $1-\mu w-pu$. A deviation that ignores the blank signal and attains $w$ contributes $Dw$ to the excess averaged over classes. For a fixed mark, use the row attaining $U_j$ when $\gamma_z>0$, and the one attaining $L_j$ otherwise. Each class has its own maximizing deviation in~\eqref{eq:cap}, so the relabeling of signals can depend on that class. Averaging the resulting terms in~\eqref{eq:excess} gives
\[
 \sum_z \pos{\gamma_z}U_j-\sum_z\pos{-\gamma_z}L_j
 =\Delta U_j+\lambda(U_j-L_j).
\]
In particular the average of the two worst excesses is at least $Dw+p\Delta u+p\lambda W$. This applies to each menu separately even if only the mixture is feasible.

Couple a row's behavior on each mark to its blank path using the same prediction and random tape. A decision to consult on the blank can change at no more than $K$ locations and the same holds for a decision to skip, giving
\begin{equation}\label{eq:row}
 \sum_j T_r(j)\le K+(q-K)T_r(0)
\end{equation}
and $u\ge(1-\rho)w$ from a maximizing blank row. In the uniform case we abbreviate $W_\pi$ by $W$. For each $j$,~\eqref{eq:row} yields
\[
 U_j-L_j\le K+(q-K)w-\sum_i L_i .
\]
Averaging over $j$ gives $u\le\rho+(1-\rho)w+(q-1)W/q$. Hence $W\ge tv$ with $v=(u-\rho-(1-\rho)w)_+/(1-\rho)$.

If $u\le\rho+(1-\rho)w$, inspect a uniform $K$-subset. Skip with probability $w$ on a miss and $(u-(1-\rho)w)/\rho$ on a hit. This silent rule has constant blank and marked skip probabilities $w,u$ and zero range. Otherwise, use $G$ with probability $w$, check the pointer with probability $v$, and inspect a uniform $K$-subset with probability $1-w-v\ge0$. Either check uses $G$ on a hit and follows $H$ on a miss. Report the true location on marks and any index on blanks. On every marked column the maximum is $u$ and the range is $tv$. All rows have the same skip probability on blanks. Thus in both constructions every class has worst excess $Dw+p\Delta u+p\lambda tv$ and the cost equals $1-\mu w-pu$. The silent region is the affine image of the square of hit and miss probabilities. The other region is the triangle spanned by unconditional machine use, skipping on a random hit and the pointer rule. Any convex combination of the five points can also be implemented by private randomization with risk at most the combined abscissa. These facts prove the two optimization formulas.

\paragraph{When the extra vertex helps.}
If $\Delta\ge\Delta_0$, skipping independently with probability $p$ has cost $\mu$ and excess $p\mathcal E\le P$. Otherwise a silent hit costs $\Delta$ per saved consultation, less than the miss price $(\mathcal E-A)/h$. The efficient silent path first skips on hits, then on misses, with any negative-price portion available at zero tolerance. At overall skip probability $p$ its excess is $A+p(1-\rho)(\mathcal E-A)/h$. The pointer lies strictly below this price exactly under the second inequality in~\eqref{eq:gain}. Moreover
\[
 P-A=p(1-\rho)\left(\Delta+\frac{q}{q-1}\lambda\right)\ge0
\]
since $\lambda\ge\max\{0,-\Delta\}$. When the pointer improves the price, the efficient path beyond the hit vertex goes through the pointer to unconditional skipping. For $0<\eps<\mathcal E$ this changes the optimum exactly when $\eps>A$. When $P=A$, the common abscissa $A=P=0$ lies outside the open range $(0,\mathcal E)$, so every $\eps\in(0,\mathcal E)$ satisfies $\eps>A$ automatically and the pointer strictly improves on silence since $\mu<h$. The hull itself covers all endpoints.

\paragraph{Exact rates throughout the strict gain region for $\lambda>0$.}
Suppose~\eqref{eq:gain} holds with $0<\eps<\mathcal E$ and $\lambda>0$. Then $A<P<\mathcal E$. The optimal pointer weight and threshold are
\begin{equation}\label{eq:rate-general}
 v_*=\min\left\{\frac{\eps-A}{P-A},\frac{\mathcal E-\eps}{\mathcal E-P}\right\},
 \qquad R_\lambda(0)=p v_*\log_2 q.
\end{equation}
Indeed the hull has a strict corner at the pointer, so the active edge fixes these weights uniquely. Replace each menu by the cost and risk bounds just proved. For a mixture attaining the optimum, every positive-weight menu must attain its nominal skip bound and satisfy $W=tv$. Otherwise the mixture would cost strictly less than the optimum or have strict slack on a decreasing edge. Its average $v$ is therefore $v_*$. In a menu with $v>0$ we have equality in the averaged row inequality. Thus every $U_j-L_j$ equals $K+(q-K)w-\sum_i L_i=W>0$. A row attaining $U_j$ has exhausted the row bound and must equal the minimum on every other column. Nominal rows on a mark must attain its maximum, so they reveal its location. Such a menu uses at least $p\log_2 q$ bits per item. Their total weight is at least $v_*$. Conversely, mix the two active vertices as menus, using a uniform pointer on blanks and the true pointer on marks. Only the pointer menu uses information and its rate is exactly $p\log_2 q$. When the pointer gives no strict gain, zero rate suffices.

\subsection{Unequal location probabilities}\label{app:weighted}
We prove Corollary~\ref{thm:sharp}, including ties in the choice of a fixed set. Throughout, a mark has location law $\pi_1\ge\cdots\ge\pi_q>0$, independent of the class. The conditional correctness and signal law on marks is as in Section~\ref{sec:mark}. The assumptions $0\le\Delta<\Delta_0$ and $p\Delta<\eps<\mathcal E$ give $0<\zeta<1$. All logarithms in information expressions are base two.

\paragraph{Equalizing the response on blanks.}
The signal on blanks need not be symmetric or independent of the judgments. We use the same transformation for all signal laws. In each menu use the probabilities $T_r$ averaged over the prediction, implemented independently of $G$. Replace the blank probability in every row by $w$, and the marked probabilities by
\[
 T'_r(j)=\max\{T_r(j),\min(w,U_j)\}.
\]
Both inequalities in~\eqref{eq:compact} hold. For the positive deviations, when $w<1$,
\[
 \frac{\pos{T'_r(j)-w}}{1-w}
 =\frac{\pos{T_r(j)-w}}{1-w}
 \le \frac{\pos{T_r(j)-T_r(0)}}{1-T_r(0)} .
\]
At $w=1$ the positive deviations vanish. For the negative deviations choose a row $r_0$ attaining $w$ on blanks. Then $\pos{w-T'_r(j)}=\pos{w-U_j}\le\pos{w-T_{r_0}(j)}$, whose sum is at most $Kw$. The averaged rows satisfy~\eqref{eq:compact} by convexity. Proposition~\ref{thm:sparse}(1) therefore implements the new rows without using the prediction to decide whether to consult.

No nominal skip probability averaged over the prediction decreases. So far the channel is unchanged. Marked column maxima stay fixed and minima can only rise. As all rows agree on blanks, each class now has worst excess exactly $Dw+p\Delta u+p\lambda W'$, where $W'\le W_\pi$ is the new $\pi$-weighted mean range. This is at most the original average of the two worst excesses. Averaging over the menus preserves feasibility even if some original menus exceeded a class limit. Finally, retain the nominal channel on marks and use its output marginal on blanks. This does not change nominal cost or risk. In the chain rule for $I(X;U)$ it sets the information about the mark indicator to zero without changing the conditional information on marks. Conversely, any menu in~\eqref{eq:common} meeting the two row inequalities in~\eqref{eq:compact} is implementable, and the maximizing reports achieve the stated excess in each class. This proves the representation for every rate, even outside the parameter range used below.

\paragraph{The cost of leaving a location unchecked.}
Write $d=q-K$, $n=q-s$, $P=P_{>s}$, $r=P/(n-1)$ and $a_*=dr$. We first prove
\begin{equation}\label{eq:weighted-dual}
 \min_{0\le b_i\le 1}\left\{\sum_i\pi_i b_i:\ \sum_{i\ne j} b_i\ge d\quad (j=1,\ldots,q)\right\}=a_* .
\end{equation}
Checking locations $1,\ldots,s$ on every report leaves $K-s$ reads. We check one reported tail location and draw the remaining $K-s-1$ uniformly without replacement from the other $n-1$. Thus $b_i=0$ on the first $s$ locations and $d/(n-1)$ on the others is feasible and gives $a_*$. In particular $a_*\le1$.

For the converse put $c=\max\{r,\pi_{s+1}\}$. Comparing $r$ with the ratio at $s-1$ gives $\pi_s\ge r$ if $s>0$. If $s<K-1$, comparison with the next ratio gives $\pi_{s+1}<r$ since $s$ is the last minimizer. Hence $\pi_i\ge c$ on the first $s$ coordinates and $\pi_i\le c$ on the rest. Define
\[
 L=\sum_i(c-\pi_i)_+=nc-P\ge c,\qquad
 y_i=\frac{c(c-\pi_i)_+}{L},\qquad h_i=(c-y_i-\pi_i)_+ .
\]
Then $\sum_i y_i=c$ and $\sum_i h_i=L-c$. If $c=r$, $L=c$. Otherwise $s=K-1$ and $d=n-1$. In either case $dc-\sum_i h_i=dr$. Multiplying the constraints by $y_j$ proves the following slightly stronger statement for $z\ge0$ and $e_j\ge0$:
\begin{equation}\label{eq:slack-dual}
 0\le b_i\le z,\quad \sum_{i\ne j}b_i\ge dz-e_j
 \quad\Longrightarrow\quad
 \pi\cdot b\ge \sum_i(c-y_i)b_i-z\sum_i h_i
 \ge a_*z-\sum_j y_j e_j .
\end{equation}
Taking $z=1$ and $e=0$ proves~\eqref{eq:weighted-dual}.

\paragraph{Why an optimal policy accepts every mark.}
Theorem~\ref{thm:rate} lets us work with mixtures of menus, including menus that may individually exceed a class limit. As in Appendix~\ref{app:hull}, average skip probabilities over the two predictions. For each menu write
\[
 z=1-w,\quad e_j=1-U_j,\quad e=\sum_j\pi_j e_j,\quad
 b_j=\min\{z,1-L_j\},\qquad W_\pi=\sum_j\pi_j(U_j-L_j).
\]
Here $z$ is a scalar, unrelated to the signal $Z$. The first inequality in~\eqref{eq:compact} implies
$\sum_i(T_r(i)-w)_+\le K(1-w)$ for every row $r$. Indeed the normalized positive part $(T_r(i)-v)_+/(1-v)$ decreases with $v$ for $v<1$, and the claim is immediate at $w=1$. Hence $\sum_i[1-\max\{w,T_r(i)\}]\ge dz$. Taking a row attaining $U_j$ gives $\sum_{i\ne j} b_i\ge dz-e_j$. By~\eqref{eq:slack-dual},
\[
 W_\pi\ge\pi\cdot b-e\ge a_* z-B e,\qquad B=1+\max_j y_j/\pi_j .
\]
The nominal cost is at least $\mu z+pe$. As in Appendix~\ref{app:hull}, the mean of the two worst class excesses is at least $D(1-z)+p\Delta(1-e)+p\lambda W_\pi$. Denote menu averages by brackets. For $D>p\lambda a_*$, feasibility implies
\begin{equation}\label{eq:weighted-cost}
 (D-p\lambda a_*)\langle z\rangle+p(\Delta+\lambda B)\langle e\rangle\ge D\zeta,\qquad
 C\ge\mu\zeta_\lambda+p\left(1-\frac{\mu(\Delta+\lambda B)}{D-p\lambda a_*}\right)\langle e\rangle.
\end{equation}
An explicit sufficient range for all the weak-signal assertions is
\begin{equation}\label{eq:weak-range}
 p\lambda a_*<D(1-\zeta),\qquad
 \mu(\Delta+\lambda B)<D-p\lambda a_* .
\end{equation}
Both inequalities are strict at zero. Thus at cost $\mu\zeta_\lambda$, each positive-weight menu must have $U_j=1$ at every location, the nominal skip bound must be tight, and $\langle z\rangle=\zeta_\lambda$. For $\lambda>0$ we must also have $W_\pi=\pi\cdot b=a_*z$ in every such menu.

\paragraph{Information forced by equality.}
Fix an optimal menu with $z>0$ and $\lambda>0$. For row $r$ let $S_r=\{i:T_r(i)=1\}$. Discard empty lists. The remaining lists cover all locations and each has size at most $K$. A nominal report on mark $j$ must satisfy $j\in S_r$. Also $\sum_{i\notin S_r}b_i\ge dz$ by the same row argument. Write $M_b=\max_i b_i$. For $\pi_j<c$, $y_j>0$, so equality in~\eqref{eq:slack-dual} forces $\sum_{i\ne j}b_i=dz$. All such coordinates have $b_j=M_b=\sum_i b_i-dz>0$. For $\pi_j>c$ equality requires $b_j=0$. Consequently $\sum_{i\in S_r} b_i\le M_b$ for every report.

If $\pi_{s+1}<c$, take $v_i=\ind\{i>s\}$. Otherwise $s=K-1$ and
$\sum_i b_i/M_b=1+dz/M_b\ge 1+d=n$. Keep $v_i=1$ on $\pi_i<c$, $v_i=0$ on $\pi_i>c$, and choose $0\le v_i\le b_i/M_b$ on $\pi_i=c$ to make $\sum_i v_i=n$. This is possible since at most $n$ coordinates are strictly below $c$. In either case $\sum_{i\in S_r}v_i\le1$ and $\sum_i v_i\pi_i=P$. Fractional weights avoid assuming that a tied location is always inspected or always reported.

Let $f_i$ be the probability, under the marginal report law on marks, that $S_r$ contains $i$. Conditioning the marginal law on this event shows that the relative entropy of the report law given $J=i$ from its marginal is at least $-\log_2 f_i$. Since $\sum_i v_i f_i\le 1$, the log-sum inequality gives
\begin{align*}
 I(J;\text{report}\mid\text{mark})
 &\ge \sum_i \pi_i\log_2(1/f_i)
 \ge \sum_i v_i\pi_i\log_2(1/f_i)\\
 &\ge \sum_i v_i\pi_i\log_2(P/\pi_i)
 =P H(\pi_{>s}/P).
\end{align*}
The last equality follows since all fractionally weighted coordinates have the same probability. Conditioning on whether there is a mark gives a factor $p$. The menus with $z>0$ have total weight at least $\langle z\rangle=\zeta_\lambda$.

To attain the bound use the fixed set and random additional checks from~\eqref{eq:weighted-dual}. Report the location on a tail mark. On a blank or a mark in the fixed set draw a tail location with law $\pi_{>s}/P$. The message then reveals neither whether there is a mark nor whether it belongs to the fixed set. Within this menu, use $G$ on a hit and follow $H$ otherwise. The two class excesses are both $p(\Delta+\lambda a_*)$ and the information is $pP H(\pi_{>s}/P)$. Use this menu with weight $\zeta_\lambda$ and use $G$ unconditionally otherwise. The cost is $\mu\zeta_\lambda$ and the excess in each class is $\eps$. Private randomization between the two rules also attains this unrestricted cost for one item. Theorem~\ref{thm:rate} gives the claimed asymptotic rate with per-position limits.

\paragraph{What an optimal report identifies.}
Equality in both the cost and rate bounds forces each active menu to have $z=1$, since the tail entropy is positive. A fractional $v_i$ would require both $f_i=1$ from the dropped weight and $f_i=\pi_i/P<1$ from the log-sum equality. Thus the $v_i$ are binary at equality. The positions with $v_i=0$ occur in every nominally used list on marks. Each such list contains exactly one position with $v_i=1$, since it contains at most one and the expected number is one. These conclusions concern nominal lists and leave the joint distribution of the extra checks unspecified.

\paragraph{Zero signal and the criterion for continuity.}
At $\lambda=0$, lists for $z>0$ still cover all locations but need only have size at most $K$. Their coverage probabilities satisfy $0<f_i\le1$ and $\sum_i f_i\le K$. The minimum of $-\sum_i\pi_i\log_2 f_i$ is attained at $f_i=\min\{1,\pi_i/\tau\}$, where $\tau$ makes the sum $K$, by the multiplier condition for this strictly convex objective. Realize these marginals by a random $K$-set using the interval construction of Proposition~\ref{thm:sparse}. On blanks use that set law. On a mark at $i$ condition the law on containing $i$. This preserves the marginal on marks since every set of positive probability contains all saturated coordinates and the remaining $\pi_i/f_i$ equal $\tau$. Thus $\sum_{i\in S}\pi_i/f_i=1$ for each such set. The rate lower bound is attained by inspecting that set in a fraction $\zeta$ of the menus and otherwise using $G$.

The positive-signal information per mark equals the objective at $f_i=1$ for $i\le s$ and $f_i=\pi_i/P$ otherwise. If $s<K-1$, its sum $s+1$ is strictly below $K$ and the objective can be reduced. If $s=K-1$, it is optimal precisely when $K=1$ or $\pi_{K-1}\ge P_{>K-1}$. Conversely the latter inequality forces $s=K-1$ since each earlier tail contains $P_{>K-1}$ and $K-1-j$ terms each at least $P_{>K-1}$, and $P_{>K-1}/(q-K)$ is no larger than any earlier ratio. This proves the stated criterion, including equality.

\paragraph{Allowing a small increase in consultations.}
For any cover $\mathcal S$ define $a_\pi$ and $\mathcal I_\pi$ as in Section~\ref{sec:lists}. The identity
$\mathcal I_\pi(\mathcal S)=\min_{\nu\in\Delta(\mathcal S)}\sum_i\pi_i\log_2(1/\sum_{S\ni i}\nu_S)$
follows by minimizing mean relative entropy over a reference law $\nu$ and conditioning it on sets containing each $i$. The envelope $F_\pi$ is continuous on $[a_*,1]$ since the set of covers is finite and mixing is allowed. Its left endpoint follows from the equality argument above applied to an optimal exposure vector with $z=1$. Its right endpoint follows from the zero-signal calculation.

The weighted cost and risk bounds before~\eqref{eq:weighted-cost} give
\begin{equation}\label{eq:joint-bound}
 C-\mu\zeta\ge p(1-\Delta/\Delta_0)\langle e\rangle+
    (p\lambda/\Delta_0)\langle W_\pi\rangle,\qquad
 C_\lambda-\mu\zeta=(p\lambda/\Delta_0)a_*\zeta_\lambda .
\end{equation}
Take a convergent subsequence of optimal mixtures along the lower limit of $R_\lambda(\eta)$, using the cardinality bound in Section~\ref{app:rate}. Full support implies $U_j\to1$ for all locations in each surviving menu. Tightness of the nominal bound in the limit follows from $\langle z\rangle\to\zeta$, which follows in turn from the cost and risk bounds. After empty lists are discarded the limiting lists cover all locations, and the nominal list contains the mark almost surely. For $z>0$, $b/z$ is feasible for their exposure constraints, so $W_\pi\ge z a_\pi(\mathcal S)$. If $\eta/\lambda\to c_0<\infty$, this implies
$\langle z a_\pi\rangle\le\zeta a_*+\Delta_0 c_0/p$.
Weighting each surviving cover by its menu weight times $z/\zeta$ gives a probability mixture. Its information times $p\zeta$ lower bounds the limiting rate since $z\le1$. For infinite $c_0$ use the budget $1$.

Conversely use a cover mixture of mean exposure at most $\alpha$ and mean information $F_\pi(\alpha)$. Inspect the reported set and include each outside location $j$ with probability $1-b_j$ for the minimizing vector of that cover. The sum constraint implements these marginals with at most $K$ reads on every realization by Proposition~\ref{thm:sparse}. Use the marginal report law on blanks. As in the exact construction, mixing these menus with unconditional use of $G$ gives cost $\mu D\zeta/(D-p\lambda\alpha)$ and information $pD\zeta F_\pi(\alpha)/(D-p\lambda\alpha)$ for all sufficiently small $\lambda$. Its first-order cost difference is the expansion in Section~\ref{sec:boundary}. For $0<c_0<\infty$ approach the target exposure from below when it exceeds $a_*$. For $c_0=0$ use the exact optimum and for $c_0=\infty$ take $\alpha=1$. When $a_*=1$, the exact scheme alone suffices. This proves~\eqref{eq:joint}.

\subsection{Uniform locations and the cover envelope}\label{app:joint}
With uniform locations suppress the location subscript on $a_\pi,\mathcal I_\pi$, write $F_{q,K}=F_\pi$ and $t=(q-K)/(q-1)$. For this subsection let
\[
 \lambda_{\max}=\min\left\{\frac{\eps-p\Delta}{pt},\frac{\mu(\Delta_0-\Delta)(q-1)}{qh}\right\},
 \qquad h=1-pK/q .
\]
The formulas in Corollary~\ref{thm:sharp} for positive $\lambda$ hold throughout $0<\lambda<\lambda_{\max}$ for realizable signals. The exact cost and information are $\mu\zeta_\lambda$ and $p\zeta_\lambda\log_2 q$, respectively. At zero the rate is $p\zeta\log_2(q/K)$. Here $s=0$, $a_*=t$ and $B=q/(q-1)$ in~\eqref{eq:weighted-cost}, so~\eqref{eq:weak-range} gives exactly the interval above.
Unless stated otherwise, throughout this subsection $0\le\Delta<\Delta_0$, $p\Delta<\eps<\mathcal E$, so $0<\zeta<1$. For $\lambda\in[0,\lambda_{\max})$ the pointer is strictly beneficial and $P<\eps$. The active edge joins the pointer to unconditional skipping. Its weight is $\zeta_\lambda$ and its cost $\mu \zeta_\lambda$, proving the positive-imbalance formula by~\eqref{eq:rate-general}.

\paragraph{Uniform approximation.}
The equalization in Appendix~\ref{app:weighted} works for every positive location law. Weighting the marked terms by $\pi_j$ merely replaces the two uniform means by $u$ and $W_\pi$ from Section~\ref{sec:mark}. In this paragraph $W'$ denotes the corresponding weighted mean range after equalization.
For $\Delta\ge0$ a zero-imbalance law exists, for instance with a constant signal. Use the preceding normalized menus at either imbalance. Decreasing $\lambda$ to zero weakly reduces every class risk. Going from zero to $\lambda$ adds at most $p\lambda$ to excess since $W'\le1$. Mixing with the human-only rule with weight $p\lambda/(\eps+p\lambda)$ restores feasibility without increasing information. Thus $0\le V_\lambda(R)-V_0(R)\le p\lambda/(\eps+p\lambda)$, also as in~\eqref{eq:uniform}. The minimum cost is attained at finite rate. Convexity by time sharing and compactness at zero imply continuity of the cost curve, and it is strictly decreasing wherever it is above the minimum. Uniform convergence therefore gives $R_\lambda(\eta)\to R_0(\eta)$ for every fixed $\eta>0$, including the case where the silent rule suffices. Indeed any rate strictly above a positive threshold gives strict slack, and any strictly smaller rate has a positive cost gap. The same upper comparison works at threshold zero, including a flat curve.

\paragraph{Properties of the cover envelope.}
There are finitely many covers. Each channel minimum exists by compactness. Equivalently,
\[
 \mathcal I(\mathcal S)=\min_{\pi\in\Delta(\mathcal S)}
 \frac1q\sum_j-\log_2\left(\sum_{S'\ni j}\pi_{S'}\right).
\]
Indeed mutual information minimizes mean relative entropy to a common reference distribution $\pi$ over that reference distribution. For fixed $\pi$ each conditional distribution minimizes the divergence by conditioning $\pi$ on lists containing $j$, with value infinite if this event has zero mass. Thus $F_{q,K}$ is the lower boundary with a budget inequality of a finite convex hull.

For each $j$ choose a list containing it. The constraints imply $\sum_{i\ne j}b_i\ge q-K$, so averaging yields $a\ge t$. Equality forces every $b_i=t>0$ and every list to be a singleton. Singleton reports attain $(t,\log_2 q)$. Since every posterior is supported on at most $K$ locations, $\mathcal I\ge\log_2(q/K)$, attained by uniform $K$-sets containing the location. Equality requires a uniform posterior on each used $K$-set. Every coordinate then has inclusion probability $K/q<1$, and a used list omitting it forces its $b_j=1$. Thus the smallest budget attaining this information is $1$. These endpoint properties and convexity give a continuous strictly decreasing envelope for $K>1$. For $K=1$ its domain is a single point.

\begin{proposition}[A lower bound for the uniform envelope]\label{prop:envelope}
For every $q>K\ge2$ with $\rho=K/q$, define the strictly convex decreasing function
\[
 \phi_{q,K}(x)=x\log_2\!\left(\frac{x}{x-(1-\rho)}\right),\qquad x\in(1-\rho,1].
\]
Then $F_{q,K}(x)\ge\phi_{q,K}(x)$ on $[t,1]$, with exact equality at all $K$ points $x_s=1-s/q$ ($s=0,\ldots,K-1$), attained by the $s$-core cover that fixes $s$ shared locations and reports a uniform containing $(K-s)$-subset of the rest. Moreover, $F'_{q,K}(t^+)<-(q-1)\log_2 q$, and as $q\to\infty$ with $K/q\to\rho\in(0,1)$, $F_{q,K}(x)\to x\log_2\!\bigl(x/[x-(1-\rho)]\bigr)$ for every fixed $x\in(1-\rho,1]$.
\end{proposition}
\paragraph{Proof.}
Write $\bar\rho=1-\rho=1-K/q$. For any cover $\mathcal S$ with optimal exposure vector $b\in[0,1]^q$ and mean $a=q^{-1}\sum_j b_j\ge t$, every list $S'\in\mathcal S$ satisfies $\sum_{j\notin S'}b_j\ge q-K$ and therefore
\[
 \sum_{j\in S'}b_j
 =qa-\sum_{j\notin S'}b_j
 \le K-q(1-a)
 =q(a-\bar\rho).
\]
Note that $a-\bar\rho\ge t-\bar\rho=t/q>0$. Let $\pi\in\Delta(\mathcal S)$ attain $\mathcal I(\mathcal S)$ and set $p_j=\sum_{S'\ni j}\pi_{S'}\in(0,1]$. Then
\[
 \sum_{j=1}^q b_j p_j
 =\sum_{S'\in\mathcal S}\pi_{S'}\sum_{j\in S'}b_j
 \le q(a-\bar\rho).
\]
Since $-\log_2 p_j\ge0$ and $b_j\in[0,1]$, weighting by $b_j$ and applying Jensen's inequality to the convex function $-\log_2$ with normalized weights $b_j/(qa)$ gives
\[
 \mathcal I(\mathcal S)
 =\frac1q\sum_{j=1}^q(-\log_2 p_j)
 \ge a\sum_{j=1}^q\frac{b_j}{qa}(-\log_2 p_j)
 \ge a\left(-\log_2\!\left(\frac{\sum_j b_j p_j}{qa}\right)\right)
 \ge a\log_2\!\left(\frac{a}{a-\bar\rho}\right)
 =\phi_{q,K}(a).
\]
On $(\bar\rho,1]$, direct differentiation gives $\phi'_{q,K}(x)=(\ln 2)^{-1}\bigl(\ln\frac{x}{x-\bar\rho}-\frac{\bar\rho}{x-\bar\rho}\bigr)<0$ and $\phi''_{q,K}(x)=\frac{\bar\rho^2}{(\ln 2)\,x(x-\bar\rho)^2}>0$, so $\phi_{q,K}$ is strictly decreasing and strictly convex. For any cover mixture with weights $\theta_i$ and $\sum_i\theta_i a(\mathcal S_i)\le x$, Jensen's inequality yields $\sum_i\theta_i\mathcal I(\mathcal S_i)\ge\phi_{q,K}(\sum_i\theta_i a(\mathcal S_i))\ge\phi_{q,K}(x)$, proving $F_{q,K}(x)\ge\phi_{q,K}(x)$.

For any integer $s\in\{0,1,\ldots,K-1\}$, fix a core $C\subset[q]$ of size $s$ and define the $s$-core cover $\mathcal S_s=\{C\cup T:T\subset[q]\setminus C,\ |T|=K-s\}$. Setting $b_j=0$ for $j\in C$ and $b_j=1$ for $j\notin C$ satisfies $\sum_{j\notin S'}b_j=q-K$ for every $S'\in\mathcal S_s$, giving $a(\mathcal S_s)\le(q-s)/q=1-s/q$. Taking $\pi$ uniform on $\mathcal S_s$ gives $p_j=1$ for $j\in C$ and $p_j=(K-s)/(q-s)$ for $j\notin C$, so
\[
 \mathcal I(\mathcal S_s)\le\frac{q-s}{q}\log_2\!\left(\frac{q-s}{K-s}\right)=\phi_{q,K}(1-s/q).
\]
Combined with the lower bound $F_{q,K}(1-s/q)\ge\phi_{q,K}(1-s/q)$, both inequalities must be equalities: $a(\mathcal S_s)=1-s/q$ and $F_{q,K}(1-s/q)=\phi_{q,K}(1-s/q)$. For equality in the full lower bound, every location with $b_j<1$ must have $p_j=1$. Jensen equality also forces all $p_j$ with $b_j>0$ to have the same value, which is strictly below one since $\sum_j b_jp_j<qa$. Thus no fractional $b_j$ can occur. At $a=1-s/q$ the resulting pairs $(b_j,p_j)$ are $(0,1)$ on $s$ locations and $(1,(K-s)/(q-s))$ on the others. Conversely these pairs attain the bound.

At $s=K-1$, the generalized star has exposure $a_{\rm star}=(q-K+1)/q=t+(K-1)/[q(q-1)]$ and information $\frac{q-K+1}{q}\log_2(q-K+1)$. By convexity of $F_{q,K}$, its right derivative at $t$ is at most the secant slope to the generalized star:
\begin{align*}
 F'_{q,K}(t^+)
 &\le\frac{\frac{q-K+1}{q}\log_2(q-K+1)-\log_2 q}{(K-1)/[q(q-1)]}\\
 &=-(q-1)\log_2 q-\frac{(q-1)(q-K+1)}{K-1}\log_2\!\left(\frac{q}{q-K+1}\right)
 <-(q-1)\log_2 q .
\end{align*}
Finally, as $q\to\infty$ with $K/q\to\rho\in(0,1)$, write $\bar\rho_q=1-K/q\to\bar\rho=1-\rho$. For any fixed $x\in(\bar\rho,1]$ and all sufficiently large $q$, we have $K\ge2$ and $x>1-(K-1)/q>t$, so there is $s\in\{0,\ldots,K-2\}$ (taking $s=0$ at $x=1$) with $x_q:=1-(s+1)/q\le x\le 1-s/q$. Since $s+1\in\{1,\ldots,K-1\}$ is a valid core size, monotonicity of $F_{q,K}$ and exactness at $x_q$ give
\[
 \phi_{q,K}(x)\le F_{q,K}(x)\le F_{q,K}(x_q)=\phi_{q,K}(x_q)\longrightarrow x\log_2\!\left(\frac{x}{x-\bar\rho}\right),
\]
because $x_q\to x$, $\bar\rho_q\to\bar\rho$, and $x-\bar\rho>0$.

\paragraph{Four locations and two reads.}
For $q=4$ and $K=2$, Proposition~\ref{prop:envelope} immediately fixes $F_{4,2}(3/4)=\tfrac34\log_2 3$ (the $1$-core star) and $F_{4,2}(1)=1$. To confirm that no vertex lies strictly between $2/3$ and $3/4$, note that if a cover contains a pair, the two complementary coordinates have $b_j=1$, so any list covering one of them forces $\sum_j b_j\ge 3$ and hence $a\ge 3/4$. To exclude vertices strictly between $3/4$ and $1$: if all pairs in the cover share a common element $c$, setting $b_c=0$ and $b_j=1$ for $j\ne c$ is feasible for every pair and singleton, giving $a\le 3/4$ (hence $a=3/4$); otherwise every coordinate is omitted by some pair, forcing $b_j=1$ everywhere and $a=1$. Thus $(2/3,2)$, $(3/4,\tfrac34\log_2 3)$ and $(1,1)$ span the entire envelope.

\subsection{The regime in which only some marks can be accepted}\label{app:partial-rate}
We continue to assume uniform locations and now take a positive marked error gap. Here the error limit prevents the verifier from skipping on every mark when the imbalance is positive. We give a finite characterization for the whole interval, including its endpoint.

\begin{corollary}[Partial acceptance]\label{cor:partial}
Suppose $C_{\rm m}>0$, $0<\Delta<\Delta_0$ and $A<\eps\le p\Delta$. Write $f=\eps/(p\Delta)$, $v_0=(f-\rho)/(1-\rho)$, and $v_\lambda=(\eps-A)/(P-A)$. For all sufficiently small $\lambda\ge0$, $C_\lambda=h-p(1-\rho)v_\lambda$. For small $\lambda>0$, $R_\lambda(0)=p v_\lambda\log_2 q$, whereas $R_0(0)\le p v_0\log_2(q/K)$. Thus the exact threshold has a strict right discontinuity for $K>1$. More precisely, with the envelope below,
\[
 R_0(0)=p\,G_{q,K}(f,1),\qquad
 \lim_{\substack{\lambda\downarrow0,\ \eta\to0\\ \eta/\lambda\to c}} R_\lambda(\eta)
 =p\,G_{q,K}\!\left(f,\min\{1,t v_0+\Delta c/p\}\right).
\]
\end{corollary}

\paragraph{A finite optimization.}
For any cover $\mathcal S$ of $[q]$ by nonempty subsets, now allowing arbitrary list sizes, take vectors $0\le L_j\le U_j\le1$ with
\[
 \sum_{j\in S'} U_j+\sum_{j\notin S'} L_j\le K\qquad(S'\in\mathcal S).
\]
Form triples $(u,W,\mathcal I(\mathcal S))$ with $u=q^{-1}\sum U_j$ and $W=q^{-1}\sum(U_j-L_j)$. Let $G_{q,K}(f,x)$ minimize the third component in their convex hull at mean $u=f$ and mean $W\le x$. The hull is polyhedral since each of finitely many covers contributes a linear image of a bounded polytope. At $f=1$ the definition reduces to $F_{q,K}(x)$.

\begin{proof}
The cost formula follows from the edge joining silent hits to pointers, and the exact positive-imbalance rate follows from~\eqref{eq:rate-general}. At zero imbalance, mixing uniform silent hits with weight $1-v_0$ and uniform containing $K$-sets with weight $v_0$ proves the stated upper bound. For the converse use $C_0=1-pf$ and
\[
 C-C_0\ge\mu(\Delta_0/\Delta-1)\langle w\rangle
          +(p\lambda/\Delta)\langle W\rangle,\qquad
 C_\lambda-C_0=(p\lambda/\Delta)t v_\lambda .
\]
For any convergent subsequence of optimal mixtures in the joint limit, these inequalities force $w=0$ in every positive-weight limiting menu. Risk and nominal cost then imply $\langle u\rangle=f$ with equality in the nominal skip bound. For finite $c$ we also obtain $\langle W\rangle\le t v_0+\Delta c/p$. Within each menu take the list of all columns on which a row attains $U_j$. Discard empty lists. Nominal marked rows identify a containing list, and~\eqref{eq:row} gives the displayed cover constraints. Information is at least $p\mathcal I(\mathcal S)$ per menu. This proves the lower bound, also for exact optimality at $\lambda=0$ without the range constraint.

To implement a triple use a minimizing list channel and its marginal on blanks. Inspect with inclusion probabilities $U_j$ inside the list and $L_j$ elsewhere, skipping on hits only. The blank skip probability is zero, the marked maximum has mean $u$ and the mean range is at most $W$. This proves equality at zero imbalance. For a mixture at mean $u=f$ and budget $x$, mix in the silent hit rule with probability
\[
 \frac{\lambda x}{\Delta(f-\rho)+\lambda x}.
\]
The excess drops to at most $\eps$ and the additional cost relative to $C_\lambda$ is $(p\lambda/\Delta)(x-t v_0)+O(\lambda^2)$. For $c>0$ approach the allowed budget from below, using continuity of the polyhedral envelope. At the minimum budget $x=t v_0$, equality must hold throughout $W\ge t\pos{u-\rho}/(1-\rho)$ on average. Each menu with $u>\rho$ then has strictly positive equal column ranges and each maximizing row can serve only one location, by the row argument in~\eqref{eq:rate-general}. Such menus have total weight at least $v_0$. Hence $G_{q,K}(f,t v_0)=v_0\log_2 q$, attained by mixing silent hits with singleton pointers. The exact optimum therefore achieves the limit also for $c=0$.

\paragraph{Closed-form lower bound for partial acceptance.}
The same weighting argument yields $G_{q,K}(f,x)\ge x\log_2\bigl(x/[x-(f-\rho)]\bigr)$ for every $f\in(\rho,1]$ and $x>f-\rho$. Define $\psi(u,W)=W\log_2\bigl(W/(W-\pos{u-\rho})\bigr)$ on $\{(u,W):W>\pos{u-\rho}\}\cup\{(u,0):u\le\rho\}$ (taking $\psi(u,W)=0$ whenever $u\le\rho$). For any feasible triple $(u,W,\mathcal I(\mathcal S))$, if $u\le\rho$ then $\mathcal I(\mathcal S)\ge0=\psi(u,W)$. If $u>\rho$, setting $w_j=U_j-L_j\in[0,1]$ gives $\sum_{j\in S'}w_j=\sum_{j\in S'}U_j+\sum_{j\notin S'}L_j-\sum_j L_j\le K-q(u-W)=q(W-(u-\rho))$ for every $S'\in\mathcal S$. Since $\mathcal S$ covers $[q]$, we must have $W>u-\rho$ (otherwise every $w_j=0$, giving $qu=\sum_j L_j\le K$, contradicting $u>\rho$). Thus $\sum_j w_j p_j\le q(W-(u-\rho))$ for any $\pi\in\Delta(\mathcal S)$, and weighting $-\log_2 p_j$ by $w_j/(qW)$ with Jensen's inequality yields $\mathcal I(\mathcal S)\ge\psi(u,W)$. Now $g(r)=-\log_2(1-\pos{r})$ is convex and nondecreasing on $(-\infty,1)$, so its perspective $\psi(u,W)=W g((u-\rho)/W)$ is jointly convex on $\{W>0,\;u-\rho<W\}$ and nonincreasing in $W$; since $\psi(u,\delta)=0=\psi(u,0)$ for every $u\le\rho$ and $\delta>0$, joint convexity extends to the boundary $W=0$ by letting $\delta\downarrow0$. For any convex combination of triples with $\sum_i\theta_i u_i=f$ and $\sum_i\theta_i W_i\le x$, joint Jensen's inequality therefore gives
\[
 \sum_i\theta_i\mathcal I(\mathcal S_i)
 \ge\sum_i\theta_i\psi(u_i,W_i)
 \ge\psi\!\left(f,\sum_i\theta_i W_i\right)
 \ge\psi(f,x)
 =x\log_2\!\left(\frac{x}{x-(f-\rho)}\right).\qedhere
\]
\end{proof}

\subsection{Robust communication budget under interval uncertainty}\label{app:robust-budget}
\begin{corollary}[Robust rate under interval uncertainty]\label{cor:robust}
Fix the location probabilities of Corollary~\ref{thm:sharp} and a valid single-mark $(X,S,G,H)$ table (fixing $\mu,q,K,\Delta,\Delta_0$ and $C_{\rm m}\le(1-\Delta)/2$) with $0\le\Delta<\Delta_0$, $p\Delta<\eps<\mathcal E$, and let $0\le l\le u\le C_{\rm m}$ with $u$ satisfying~\eqref{eq:weak-range}. Varying only $Z\mid(X,S,G,H)$ across $\lambda\in[l,u]$, over all $X^N$-only nominal protocols $(e,V)$ meeting~\eqref{eq:cap} simultaneously on $[l,u]$ at asymptotic rate $R$, the minimum worst-case regret $\sup_{\lambda\in[l,u]}(C(e,V)-C_\lambda)$ is
\begin{equation}\label{eq:robust}
 V_u(R)-C_l=(C_u-C_l)+(V_u(R)-C_u).
\end{equation}
For any $\alpha\in[a_*,1]$ with $p\alpha u<D(1-\zeta)$, choosing a cover mixture attaining $F_\pi(\alpha)$ achieves cost $\mu \zeta'$ and rate $p\zeta'F_\pi(\alpha)$ on $[l,u]$, where $\zeta'=D\zeta/(D-p\alpha u)$ (any other feasible mixture of exposure $\alpha$ achieves its own average information).
\end{corollary}
\begin{proof}
Fix a valid single-mark $(X,S,G,H)$ correctness table (fixing $\mu,q,K,\Delta,\Delta_0$ and mark human-only error mass $C_{\rm m}\le(1-\Delta)/2$) with $0\le\Delta<\Delta_0$ and $p\Delta<\eps<\mathcal E$, and consider all single-mark laws in Section~\ref{sec:mark} sharing this $(X,S,G,H)$ table whose conditional hidden-signal law $Z\mid(X,S,G,H)$ yields disagreement imbalance $\lambda\in[l,u]$, where $0\le l\le u\le C_{\rm m}$ and $u$ satisfying~\eqref{eq:weak-range}. By the binary signal construction in Section~\ref{sec:mark} (setting $(B_1,C_1)=(0,\lambda)$ and $(B_0,C_0)=(B_{\rm m},C_{\rm m}-\lambda)$ with agreements on $Z=0$), every $\lambda\in[l,u]$—including both endpoints $l$ and $u$—is realized by a valid law in this family. Because $(X^N,S^N,G^N,H^N)$ has the same joint law across the family, the nominal encoder $e(m\mid X^N)$ never observes $Z^N$, and private randomness is independent of the data, the entire observable process $(X^N,G^N,H^N,M_e,R_V)$ (where $M_e$ is the nominal message and $R_V$ is the verifier's random tape) has the exact same joint law for every $\lambda\in[l,u]$. Since the verifier's consultation indicators $Q^N$ are determined by $(X^N,G^N,H^N,M_e,R_V)$, any fixed protocol $(e,V)$—even with arbitrary verifier history memory over $(G^{i-1},H^{i-1})$—attains the exact same nominal consultation rate $C(e,V)$ across all $\lambda\in[l,u]$.

By Corollary~\ref{thm:sharp}, $C_\lambda=\mu \zeta_\lambda=\mu D\zeta/(D-pa_*\lambda)$ is nondecreasing in $\lambda$. Any protocol $(e,V)$ with $|\cM|\le 2^{NR}$ that is safe across the family is in particular safe at the realized upper-endpoint law $P_u$ ($\lambda=u$), so Theorem~\ref{thm:rate} gives $C(e,V)\ge V_u(R)$. Since the lower-endpoint law $P_l$ ($\lambda=l$) is also realized in the family with the same nominal cost $C(e,V)$, taking the supremum over $\lambda\in[l,u]$ gives
\[
 \sup_{\lambda\in[l,u]}\bigl(C(e,V)-C_\lambda\bigr)
 =C(e,V)-C_l
 \ge V_u(R)-C_l
 =(C_u-C_l)+(V_u(R)-C_u).
\]
For achievability at asymptotic rate $R$, take a finite mixture of menus attaining $V_u(R)$ at $\lambda=u$. Apply the blank-equalization transformation of Appendix~\ref{app:weighted} to each menu, averaging skip probabilities over predictions so that every menu implements its skip probabilities independently of $(G,H)$ and has worst excess in either class equal to $Dw+p\Delta u_{\rm m}+p\lambda W'$, where $W'\ge0$ is the normalized weighted mean column range and the nominal cost and mutual information do not increase. Because $pW'\ge0$, the mixture excess is nondecreasing in $\lambda$, so feasibility at $\lambda=u$ implies feasibility at every $\lambda\in[l,u]$ simultaneously. Implementing this fixed menu mixture via Theorem~\ref{thm:rate} uses a prefix bit extraction, cyclic shift, nominal channel and human fallback that depend only on $X^N$ and private randomness, never on $(G^N,H^N,Z^N)$ or $\lambda$. Hence the resulting sequence of protocols satisfies the per-position class constraints for all $\lambda\in[l,u]$ and attains asymptotic worst-case regret $V_u(R)-C_l$.

For an explicit budget rule at exposure $\alpha\in[a_*,1]$ with $p\alpha u<D(1-\zeta)$, choosing a cover mixture attaining $I_\alpha=F_\pi(\alpha)$ and mixing its cover-achieving menus of Appendix~\ref{app:weighted} with total weight $\zeta'=D\zeta/(D-p\alpha u)$ against unconditional machine use with weight $1-\zeta'$ gives, for its actual mean exposure $\bar a\le\alpha$, per-class excess $(1-\zeta')\mathcal E+\zeta'p(\Delta+\bar a\lambda)\le(1-\zeta')\mathcal E+\zeta'p(\Delta+\alpha\lambda)\le(1-\zeta')\mathcal E+\zeta'p(\Delta+\alpha u)=\eps$ for every $\lambda\le u$, nominal cost $\mu \zeta'$, and rate $p\zeta'I_\alpha$. Any other feasible cover mixture of exposure $\alpha$ attains the same cost $\mu\zeta'$ and rate $p\zeta'\bar{\mathcal I}$ at its own average information $\bar{\mathcal I}\ge F_\pi(\alpha)$ (strict inequality occurs at uniform locations for $q=5,K=2$ where the six bipartite pairs between $\{1,2\}$ and $\{3,4,5\}$ have exposure $\alpha=1$ yet minimum information $\log_2 5-h_2(2/5)\approx 1.35098>\log_2(5/2)\approx 1.32193=F_{5,2}(1)$, verified in \texttt{robust\_budget.py}). For uniform locations, taking $\alpha=1$ (all $K$-sets) yields rate $p\zeta'\log_2(q/K)$ and worst-case regret $\mu(\zeta'-\zeta_l)$.

In Example~1 with $q=1024$, $K=512$, $\eps=0.001$ and $[l,u]=[0,10^{-5}]$, we have $C_l=0.49$ and $C_u=0.49002453$. Exact optimality at $u$ requires $R_u(0)=p\zeta_u\log_2 q\approx4.90025$ bits per item and still incurs the irreducible regret $C_u-C_l\approx0.00245$ percentage points. The $(K-1)$-star ($s=511$) reduces the rate to $2.21011$ bits per item at $2\cdot10^{-6}$ percentage points extra cost, and the all-$K$-list scheme ($\alpha=1$, $\zeta'=0.98/(1-10u)$) requires only $0.49005$ bits per item with worst-case regret $0.00490$ percentage points (only $0.00245$ percentage points above the irreducible floor; \texttt{robust\_budget.py} also sweeps $\lambda\in\{10^{-6},10^{-5},10^{-4}\}$ across $s\in\{511,504,480,256,0\}$).

The exposure budget need not bind. For $\pi=(0.6,0.2,0.2)$ and $K=2$, the lists $\{1,2\}$ and $\{1,3\}$ attain $0.4$ bits by using the two lists equally often in the marginal. This is optimal even at budget 1 by the zero-imbalance formula. Yet their exposure is only $0.4$, since position 1 is always inspected. Substituting the budget for the actual exposure would overstate the excess by $0.6\zeta'p\lambda$.

If $[l,u]$ is instead an interval estimator computed from an independent training sample with coverage probability at least $1-\delta$ (holding the remaining parameters fixed), then on the coverage event $\lambda\in[l,u]$ the fixed protocol designed for $u$ satisfies both safety constraints and the stated regret bound; this transfers the guarantee conditionally on the coverage event and does not solve the general finite-sample coding problem for an unknown joint law.
\end{proof}

\paragraph{Remark (wider class fixing only $(\mu,q,K,\Delta,\Delta_0)$).}
For uniform locations, over the wider class of all valid symmetric single-mark laws fixing only $(\mu,q,K,\Delta,\Delta_0)$ with $0\le l\le u\le(1-\Delta)/2$ and $u<\lambda_{\max}$, a history-dependent verifier that branches on past $(G,H)$ disagreements can have nominal consultation rate $C(e,V;P)$ depending on $B_{\rm m}+C_{\rm m}$, yet the minimax worst-case regret is still $V_u(R)-C_l$. Indeed, the lower bound follows by restricting the supremum to a coupled pair $(P_l,P_u)$ sharing one common valid $(X,S,G,H)$ table with $C_{\rm m}=u$, $B_{\rm m}=u+\Delta$, both-correct mass $1-2u-\Delta\ge0$, and both-wrong mass $0$ (giving $C(e,V;P_l)=C(e,V;P_u)\ge V_u(R)$), while the blank-equalized achievability scheme above has skip probabilities independent of $(G,H)$ and therefore constant nominal cost across the wider class.

\subsection{The equal-accuracy example}\label{app:bits}
Throughout the remaining subsections we use the table of Example 1 with $\mu=p=1/2$, $D=0.05$, $\Delta=0$, $\lambda=\kappa$ and $0\le\eps\le D$. The signal may be any signal with the stated symmetry.
A verifier that checks $K$ fixed entries and consults only on a miss has consultation rate $h=1-K/(2q)$. For $1\le K<q$, define
\[
 g=h-\tfrac12,\qquad t=\frac{q-K}{q-1},\qquad a_k=\tfrac12 t k .
\]
A correct pointer saves $g$ consultations per item. For an incorrect pointer, checking it and $K-1$ uniformly sampled alternatives misses the mark with probability $t$. The resulting tradeoff is
\begin{equation}\label{eq:F}
\begin{aligned}
 F(k)=h-\max_{w,v\ge0}\ &hw+gv\\
 \text{subject to } &w+v\le1,\quad Dw+a_k v\le\eps .
\end{aligned}
\end{equation}

Here $w$ is the probability of using $G$ unconditionally and $v$ that of checking the pointer. Otherwise the verifier inspects $K$ entries independently of the report.

\paragraph{Cost in Example 1.}
For every $N$, $\silent=h(1-\eps/D)$. For $1\le K<q$, $\full=F(\kappa)$ and $q^N$ messages suffice. If $a_\kappa h\ge Dg$, then $\full=\silent$. Otherwise, for $k=\kappa$,
\begin{equation}\label{eq:piece}
 F(k)=
 \begin{cases}
 h-g\eps/a_k & 0\le\eps<a_k,\\[2pt]
 \frac12(D-\eps)/(D-a_k)&a_k\le\eps\le D .
 \end{cases}
\end{equation}
The first segment is empty for $a_k=0$. At $K=0$ or $K=q$, both costs equal $h(1-\eps/D)$.

For $0<\eps<D$ and $1\le K<q$, a pointer improves on the silent optimum exactly when $\kappa<D(q-1)/(qh)$. At equality both actions in~\eqref{eq:F} save the same number of consultations per unit of excess error. Revealing $G$ gives $\kappa=0.10$, eliminating the gain.

For $1\le K<q$ these identities follow from the lower envelope in Proposition~\ref{thm:curve}. At $K=0$ all columns coincide within a row and the blank skip bound $w\le\eps/D$ controls all skips. At $K=q$ the verifier can skip on every mark while using that same blank bound. In both cases silence attains the resulting cost. Throughout the remainder of this appendix $W=q^{-1}\sum_j(U_j-L_j)$ keeps the mean convention of Section~\ref{sec:mark}. The following specialization also records the complete rate curve at $\kappa=0$.

\begin{corollary}[Rate for exact optimality]\label{thm:bits}
In Example 1, let $1\le K<q$, $0\le\eps<D$ and $\zeta=1-\eps/D$. The smallest rate $R_*$ satisfying $V_\eps(R_*)=\full$ is as follows.
\begin{itemize}
\item If $\kappa=0$, let $p_r$ be the largest $p\in[K/q,1]$ with binary relative entropy $d_2(p\Vert K/q)\le 2r$ in bits. Then
\[
 V_\eps(R)=\zeta(1-p_{R/\zeta}/2),\qquad
 R_*=\tfrac \zeta2\log_2(q/K).
\]
\item If $\kappa>0$ and $a_\kappa h<Dg$, then
\[
\begin{aligned}
 R_*&=\tfrac12 v_*\log_2 q,\\
 v_*&=\min\{\eps/a_\kappa,(D-\eps)/(D-a_\kappa)\}.
\end{aligned}
\]
\end{itemize}
If the pointer offers no gain, $R_*=0$.
\end{corollary}

\paragraph{Proof of Corollary~\ref{thm:bits}.}
Let $E=\ind\{X\ne0\}$, and let $J$ be the uniform mark location conditional on $E=1$. Applying Section~\ref{sec:excess} within each menu gives $T_u(j)$, $w$, $U_j,L_j,W$ as in Section~\ref{sec:mark} (using the mean convention $W=q^{-1}\sum_j(U_j-L_j)$), using every available row $u$ regardless of nominal probability. Since the channel to $U$ depends only on $X$, the prediction averaged in $T_u$ remains uniform given the nominal pair $(X,U)$. Denoting menu averages by $\langle\cdot\rangle$, the two class constraints imply
\[
 D\langle w\rangle+\tfrac12\kappa\langle W\rangle\le\eps.
\]
The inequality follows by averaging the two worst-case class risks in each menu before mixing, even when a particular menu exceeds one class limit.

\paragraph{No informative disagreement signal.}
Let $\kappa=0$ and $p_0=K/q$. For a menu with $w<1$ define
\[
 u_{bj}=\frac{\pos{T_b(j)-w}}{1-w},\qquad
 p=\E[u_{U,J}\mid E=1].
\]
Each row $b$ satisfies $\sum_j u_{bj}\le K$ because~\eqref{eq:compact} holds for $T_b$ by averaging over predictions and $\pos{x-y}/(1-y)$ is nonincreasing in $y<1$ for $x\le1$. The menu cost is at least $(1-w)(1-p/2)$. Under the product of the conditional marginals of $J$ and $U$ given $E=1$, the same randomized test with acceptance probability $u_{U,J}$ has mean $p'\le p_0$. Data processing yields
\[
 I(X;U)\ \ge\ \tfrac12 I(J;U\mid E=1)
 \ \ge\ \tfrac12 d_2(p\Vert p')
 \ \ge\ \tfrac12\phi(p),\qquad
 \phi(p)=d_2(\max\{p,p_0\}\Vert p_0).
\]
For $w=1$, take $p=p_0$. Since $\phi$ is convex and nondecreasing, Jensen's inequality with $\zeta'=\langle1-w\rangle\ge \zeta$ and $\bar p=\langle(1-w)p\rangle/\zeta'$ gives $R\ge \zeta'\phi(\bar p)/2$. The cost is therefore at least $\zeta'(1-\bar p/2)\ge \zeta(1-p_{R/\zeta}/2)$.

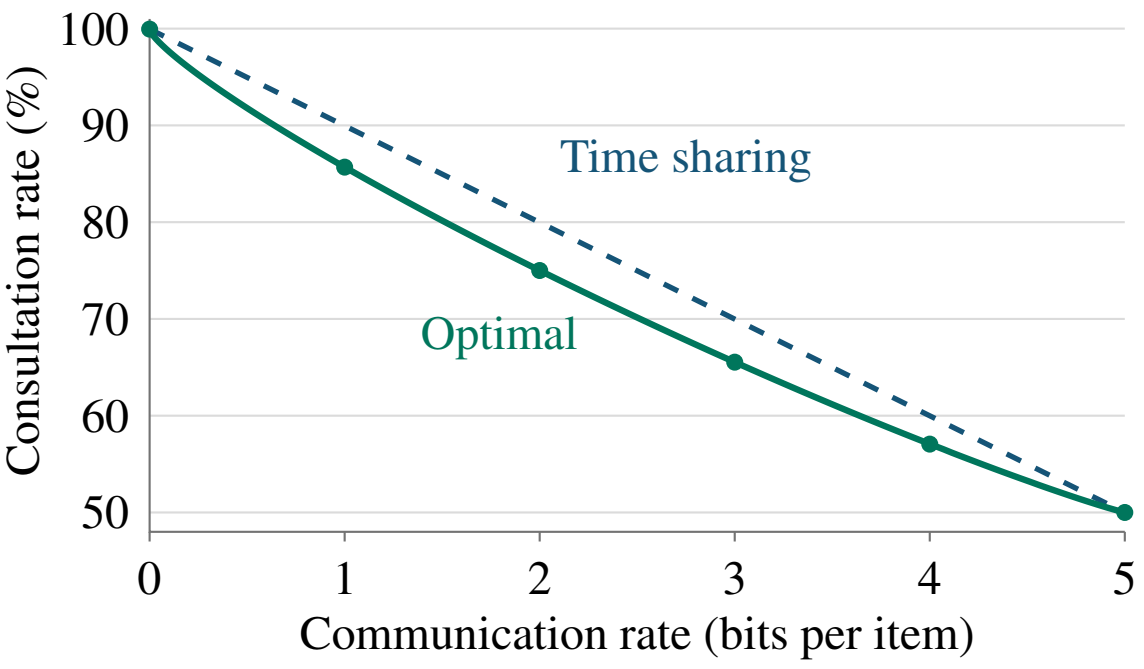
\begin{figure}[t]
\centering
\begin{tikzpicture}[x=1.29cm,y=0.064cm,font=\footnotesize]
\foreach \y in {50,60,70,80,90,100}{
 \draw[black!14] (0,\y)--(5,\y);
 \node[left] at (0,\y) {\y};
}
\foreach \x in {0,1,2,3,4,5}{
 \draw[black!55] (\x,48)--(\x,47);
 \node[below] at (\x,47) {\x};
}
\draw[black!55] (0,101)--(0,48)--(5,48);
\node[rotate=90] at (-0.63,75) {Consultation rate (\%)};
\node at (2.5,37) {Communication rate (bits per item)};
\draw[deep,dashed,line width=1pt] (0,99.95117)--(5,50);
\draw[teal,line width=1.2pt] plot[domain=0.001:0.999,samples=150,variable=\p]
 ({0.5*(\p*ln(1024*\p)+(1-\p)*ln((1-\p)*1024/1023))/ln(2)},{100-50*\p});
\foreach \x/\y in {0/99.95117,1/85.68565,2/75.00352,3/65.53257,4/57.06328,5/50}{
 \fill[teal] (\x,\y) circle(1.6pt);
}
\node[deep,above right] at (2,82) {Time sharing};
\node[teal,left] at (2.3,68) {Optimal};
\end{tikzpicture}
\caption{Asymptotic consultation rate for $q=1024,K=1,\xi=\eps=0$. Time sharing mixes the zero- and five-bit endpoints. At two bits, an optimal code consults on $75.00\%$ of items, compared with $79.97\%$ for time sharing.}
\label{fig:bits}
\end{figure}

By time sharing in Theorem~\ref{thm:rate}, the verifier uses $G$ on a fraction $1-\zeta$ of items. In the remaining menu, the encoder chooses a uniform $K$-subset on blanks. On marked records it selects uniformly among subsets containing $J$ with probability $p_{R/\zeta}$ and among subsets excluding $J$ otherwise. The marginal subset is uniform for either value of $E$, so counting subsets gives information $\tfrac12 d_2(p_{R/\zeta}\Vert p_0)$ in this menu. The verifier inspects the subset, uses $G$ on a hit and follows $H$ on a miss. Since every signal on a marked item has zero disagreement imbalance, the total excess is $D(1-\zeta)$. This proves the first assertion, illustrated at zero tolerance in Figure~\ref{fig:bits}.

\paragraph{An informative signal.}
For $\kappa>0$ and $a_\kappa h<Dg$, define $v=\min\{1-w,W/t\}$ in each menu. Averaging the proof of Proposition~\ref{thm:curve} gives the feasible pair $(\langle w\rangle,\langle v\rangle)$ for~\eqref{eq:F}, with average cost at least $h-h\langle w\rangle-g\langle v\rangle$. The strict slope inequality makes the maximizing pair unique, with $\langle v\rangle=v_*$ and tight risk constraint. For any mixture attaining $\full$, equality must therefore hold in every positive-weight menu's skip bound, and $W=tv$ since $\kappa>0$. Existence of an attaining mixture at fixed $R$ follows from the finite reduction above.

For $A=K+(q-K)w-\sum_jL_j$, equation~\eqref{eq:row} gives $\sum_j(T_u(j)-L_j)\le A$ for every row and $U_j-L_j\le A$ for each $j$. Equality in the skip bound gives
\[
 \sum_j U_j= K+(q-K)w+(q-1)W .
\]
Substituting $W=tv$ recovers the upper bound on the skip probability even when $v=1-w$. Consequently $A=W$ and $U_j-L_j=A$ for every $j$. Every nominal row used on mark $j$ must attain $U_j$. For $v>0$, this exhausts the entire excess of the row sum above the minima, so no row can serve two marked positions. Such a menu has $H(J\mid U,E=1)=0$ and $I(X;U)\ge\tfrac12\log_2 q$. Since these menus have total weight at least $\langle v\rangle=v_*$, the claimed lower bound on $R_*$ follows.

Time sharing among the three pure actions in~\eqref{eq:F} attains this bound. Only the pointer menu requires information, at $\tfrac12\log_2 q$ bits per item for a uniform index on blanks and the true index on marks. If $a_\kappa h\ge Dg$, the silent optimum already suffices.

\subsection{Approximating the minimum consultation rate}\label{app:near}
For fixed $1\le K<q$ and $0<\eps<D$, consider any family of signal laws as in Proposition~\ref{thm:curve}, indexed by $\kappa$. In this subsection $V_\kappa$ denotes the corresponding $V_\eps$. The threshold for attaining $F(\kappa)$ can jump at zero even though the consultation curves converge uniformly. For $\zeta=1-\eps/D$ and $\zeta\kappa/2\le\eps$, we have
\begin{equation}\label{eq:uniformrate}
 0\le V_\kappa(R)-V_0(R)\le \Delta_\kappa,
 \qquad \Delta_\kappa=\frac{h\zeta\kappa}{2D}
 \quad\text{for every }R\ge0 .
\end{equation}

\begin{proof}
The lower bound follows because a deviating sender can ignore its signal and Corollary~\ref{thm:bits} gives the same curve for a constant signal as for any signal with $\kappa=0$.

For the upper bound, the encoder uses the subset channel of Appendix~\ref{app:bits} with inclusion probability $p_{R/\zeta}$ on a fraction $\zeta$ of items, at average rate at most $R$. The verifier inspects the entire reported $K$-set and skips consultation on a hit. On a marked item the sender can include or exclude the mark. Averaging over blank and marked records thus gives worst excess $\kappa/2$ in each class on this branch, regardless of nominal inclusion probability. The remaining actions are a fixed $K$-set with unconditional weight $u=\zeta\kappa/(2D)$ and unchecked use of $G$ with weight $1-\zeta-u$. Both weights are nonnegative, yielding class excess and cost
\[
 \zeta\kappa/2+D(1-\zeta-u)=\eps,\qquad
 \zeta(1-p_{R/\zeta}/2)+hu=V_0(R)+\Delta_\kappa .
\]
The time sharing in Theorem~\ref{thm:rate} enforces these risk constraints at every position.
\end{proof}

Let $R_\kappa(\eta)=\inf\{R:V_\kappa(R)\le F(\kappa)+\eta\}$ for a permitted consultation increase $\eta\ge0$. Since $0\le F(\kappa)-F(0)\le\Delta_\kappa$, for $\eta>\Delta_\kappa$ we have
\[
 R_0(\eta+\Delta_\kappa)\le R_\kappa(\eta)\le R_0(\eta-\Delta_\kappa),
 \qquad R_0(\eta)=\tfrac \zeta2\,d_2\big(\max\{K/q,1-2\eta/\zeta\}\,\Vert\,K/q\big).
\]
Thus $R_\kappa(\eta)\to R_0(\eta)$ for every fixed $\eta>0$. For fixed $\kappa$, compactness of the finite menu representation in Section~\ref{app:rate} implies $R_\kappa(\eta)\to R_*(\kappa)$ as $\eta\downarrow0$. The order of limits matters for $K>1$, since taking $\eta$ to zero first increases the limiting rate by $(\zeta/2)\log_2 K$.

In the example of Section~\ref{sec:boundary} with $q=1024$, $K=512$, $\eps=0.001$ and $\kappa=10^{-5}$, the three weights are $0.98$, $0.000098$ and $0.019902$. At $R=0.49$, the nominal set always contains the mark when present. The consultation rate of $0.4900735$ exceeds $F(\kappa)$ by less than $0.000049$. At $K=1$ the jump vanishes. In Figure~\ref{fig:frontier}, the examples with $\xi=0$ and $\xi=0.10$ require $4.9$ and $1$ bits per item, respectively. The latter protocol uses a pointer only one fifth of the time and has a higher minimum consultation rate.

\subsection{Finite batches at the critical rate}\label{app:finite}
At finite $N$, exact optimality can require more than $NR_*$ bits. To quantify the difference, let $(c,\omega)=(K,\zeta)$ for $\kappa=0$ and $(c,\omega)=(1,v_*)$ for $\kappa>0$ with $a_\kappa h<Dg$. In either case $R_*=(\omega/2)\log_2(q/c)$.

\begin{proposition}\label{prop:finite}
If $\omega>0$, every finite protocol attaining $\full$ satisfies
\[
 \log_2 M\ \ge\ NR_*+
 \omega\left[h_2((1-c/q)/2)-\tfrac12h_2(1-c/q)\right]>NR_* ,
\]
where $h_2$ is binary entropy in bits. When $\omega=1$ the exact minimum alphabet size is $B_N$, where $B_0=1$ and $B_n=\lceil qB_{n-1}/c\rceil$.
\end{proposition}
\begin{proof}
For the fixed verifier, a deterministic cost-minimizing nominal encoder leaves the constraints unchanged. Separately for each position, its prefix menus with weights $\pi_i(a)$ obey~\eqref{eq:prefix} and have cost at least $\full$ by the direct construction. Optimality forces equality at every position and rules out any strict decrease in cost from applying Section~\ref{sec:excess}.

For $\kappa>0$ the preceding equality conditions imply that a set of prefixes of mass at least $\omega$ has each nominal message compatible with at most one current marked position. For $\kappa=0$, equality forces $w$ to average $\eps/D$ and every nominal mark to skip with certainty in the reduced rows. At prefixes with $w<1$, of total mass at least $\zeta$, at most $K$ entries of a row can have $T_u(j)=1$ by~\eqref{eq:compact}. Thus in either case at each such prefix a message is compatible with at most $c$ marked positions. This contributes at least $\tfrac12\log_2(q/c)$ conditional information per such prefix from identifying the mark given $E=1$.

At the final position, for a fixed prefix there is a single message $m_0$ used for a blank. On the indicated prefixes $Y=\ind\{M_e\ne m_0\}$ has probability zero on a blank and probability $p\ge 1-c/q$ on a mark. Thus the additional information about $E$ is at least $h_2(p/2)-h_2(p)/2$, increasing in $p$ and positive at $1-c/q$. Summing the chain rule over positions proves the first claim.

When $\omega=1$, the compatibility restriction holds at every prefix. With $n$ positions remaining, each of the $q$ marked children needs at least $B_{n-1}$ possible messages by induction. Each message can belong to at most $c$ children, so counting incidences gives $B_n$.

To attain the count, the encoder maintains an ordered pool of $B_n$ messages. A cyclic repetition of $1,\ldots,q$ split into $B_n$ consecutive groups of length $c$ assigns a $c$-subset to each message, with every position represented at least $B_{n-1}$ times. On a mark at $j$, the encoder retains the first $B_{n-1}$ messages whose sets contain $j$, and on a blank it retains the first $B_{n-1}$ messages. It transmits the sole remaining message after processing the entire batch.

The verifier tracks the same pools, inspecting the assigned set for $c=K$ and filling the remaining $K-1$ reads uniformly without replacement for $c=1$ in the informative case. It uses $G$ on a hit and follows $H$ otherwise. A hit location or a miss suffices to update the pool on the nominal path. If the message leaves the pool, including after a hit outside the designated subset, the verifier subsequently uses independent uniform $K$-subsets. Under any deviation in the informative case, conditional on the past, record and message, the probability of hitting a fixed mark lies in $[1-t,1]$ before the fresh random reads. Maximizing over reports as in Proposition~\ref{thm:curve} bounds excess by $a_\kappa$. In the uninformative case every hit has zero excess. Under nominal reporting the verifier finds every mark, giving the required consultation rate of $1/2$ for $\omega=1$.
\end{proof}

\paragraph{A finite queue at positive tolerance.}
Using the alphabet of Proposition~\ref{prop:finite} for the first $\ell$ marks among $k$ active positions attains $R_*$ asymptotically while satisfying the exact class constraints at each finite $N$. For $\omega>0$ and prefix length $B<N$, let $a=a_\kappa$, $n=N-B$, $k=\lfloor n\omega\rfloor$ and $r=k/n$. The optimal silent rule on the prefix inspects a fixed $K$-set even when the decision will be $G$ unconditionally. The hit indicator is common to both parties with probability of a hit $\alpha=K/(2q)$. The verifier uses $G$ on a hit. On a miss it uses $G$ with probability $\eps/D$ and otherwise follows $H$.

Conditional on $j$ prefix hits, the hit locations are uniform over $\binom Bj$ subsets. If their zero-based lexicographic rank $b$ satisfies $b<n\lfloor\binom Bj/n\rfloor$, the parties use offset $b\bmod n$. Otherwise the silent rule applies to the entire suffix. Conditional on success the offset is uniform and independent of the suffix, with success probability $\rho$ satisfying
\[
 1-\rho=\sum_{j=0}^B\left(\binom Bj\bmod n\right)\alpha^j(1-\alpha)^{B-j}
 \le n(B+1)(1-\alpha)^B
\]
(since $\alpha=K/(2q)<1/2$ implies $\alpha^j(1-\alpha)^{B-j}\le(1-\alpha)^B$ for every $j$).
When $k=0$ or $k=n$ no rotation is needed and we take $\rho=1$.

On success, the offset rotates $k$ designated suffix slots. The encoder records the first $\ell$ marked locations in those slots using the nested pools of Proposition~\ref{prop:finite}, with $B_\ell$ possible messages and arbitrary padding if needed. Only a hit in the designated $c$-set consumes a queue entry. In the informative case an extra hit among the other $K-1$ locations can justify using $G$ but does not consume the entry. Once the queue is empty the verifier samples a fresh uniform $K$-subset in every remaining active slot. Thus even a deviation that controls when the queue empties can only induce hit probabilities in $[1-t,1]$ on a mark when $\kappa>0$. When $\kappa=0$, every marked signal has zero disagreement imbalance. As before, no current judgment is used to choose which locations to check. Inactive suffix slots use $G$ unconditionally with probability $w_r/(1-r)$, where $w_r=(\eps-ra)/D$, and otherwise use the fixed check. The definition of $\omega$ gives $0\le w_r\le1-r$, so this branch is absent for $r=1$. Even if the sender knows the offset, averaging the per-slot bounds yields excess at most $ra+Dw_r=\eps$ for each suffix position on success.

On nominal reports the number of active marks is $J_k\sim{\rm Bin}(k,1/2)$ conditional on success. Each excess mark after exhaustion is missed with probability $1-K/q$. Accounting also for the prefix and failures gives the exact nominal cost
\[
 C_{\rm queue}=\silent-\rho(g-ha/D)\frac{k}{N}
    +\frac{\rho(1-K/q)}{N}\E\pos{J_k-\ell}.
\]
For the largest integer $\ell\le k$ with $B_\ell\le\lfloor2^{NR_*}\rfloor$, the recurrence gives $B_d\le(q/c)^d q/(q-c)$ and hence $\ell\ge k/2-O(1)$ for fixed $q,K$. For sufficiently large $N$, choosing $B=\lceil3\ln N/[-\ln(1-\alpha)]\rceil$ gives $1-\rho=O(\log N/N^2)$. The binomial standard deviation bound now yields $C_{\rm queue}-\full=O(N^{-1/2})$ without requiring $K$ to divide $q$.

\paragraph{A queue at zero tolerance.}
For $q=1024,K=1,\xi=\eps=0$, following $H$ after exhaustion is safe because every signal on a marked item has zero imbalance. The encoder transmits the first $\lfloor N/2\rfloor$ mark locations in order with arbitrary padding. The verifier checks the first queued index, removing it on a hit. At most five bits per item give consultation rate $1/2+\E\pos{J_N-\lfloor N/2\rfloor}/N$, equal to $0.6250,0.5248,0.5062$ at $N=2,64,1024$, respectively. Exact attainment at these lengths requires ten bits per item by Proposition~\ref{prop:finite}. With an informative signal, unconditional consultation after exhaustion can violate a limit. The accompanying enumeration for a queue of length one with $q=3,K=2,N=2,\kappa=0.01,\eps=0.0025$ gives risk $23/150$ at the second position, exceeding the limit by $1/1200$. Uniform inspection after exhaustion avoids this violation.

\section{Statistical guarantees}\label{app:learn}
Throughout this appendix, $\mathrm{kl}$ and $\KL$ use natural logarithms. We fix the alphabets and allowed observation trees before training. Population risk and cost integrate the policy's private randomness, while the success probability averages over the training sample and any randomness in the learner.

\subsection{Learning with unrestricted communication}
Each of the $n$ i.i.d.\ training items records $(X,S,G,H,Z)$, including $H$ even when the verifier would skip consultation. With probability at least $1-\delta$, a learner must satisfy~\eqref{eq:cap} and achieve cost at most $\full+r$ under unrestricted communication, with both class probabilities at least $p_{\min}\in(0,1/2]$.

\begin{proposition}[Sample complexity]\label{thm:learn}
For any $\eps,r,\delta\in(0,1)$, a sufficient sample size on finite alphabets is
$O\!\bigl((|\cX||\mathcal Z|+\ln(1/\delta))/(p_{\min}\eps^2r^2)\bigr)$ (replacing $|\cX|$ by $m+1$ under Proposition~\ref{thm:sparse}(2)). Conversely, over \emph{all} single-mark laws with arbitrary dependence on location and $0<\delta\le1/8$:
\begin{enumerate}
\item For every $q\ge2$, $1\le K\le q$, $0<\eps\le1/32$ and $0<r\le1/128$ (fixed $|\mathcal Z|$), the minimax sample size is tight in all five parameters:
$\Theta\!\bigl((q+\ln(1/\delta))/(p_{\min}\eps^2r^2)\bigr)$.
\item When reads are restricted ($q\ge64$, $1\le K\le q/64$), $|\mathcal Z|\ge3$, $0<\eps\le1/64$ and $0<r\le1/256$, the minimax sample size satisfies
\[
 \Omega\!\left(\frac{q\sqrt{|\mathcal Z|}+\ln(1/\delta)}{p_{\min}\eps^2r^2}\right).
\]
\end{enumerate}
\end{proposition}

\paragraph{Upper bound.}
For $l>0$, define $R(d,l,\alpha)=\min\{1,\sqrt{(d\ln 2+\ln(1/\alpha))/(2l)}\}$, with $R(d,0,\alpha)=1$. For $l$ i.i.d.\ observations from a law on at most $d$ points, the one-sided Hoeffding inequality \citep{hoeffding1963} applied to every subset, including complements, bounds the total variation distance $\sup_A|P(A)-\widehat P(A)|$ by $R(d,l,\alpha)$ with failure probability at most $\alpha$.

Conditional on the class labels, observations in each class are independent with the corresponding conditional law. In a given class, $(X,Z,G)$ specifies every disagreement and all agreements share one zero-loss cell. We therefore apply the bound within each class with $d=2|\cX||\mathcal Z|+1$ and unconditionally to $(X,G)$ with $d_0=2|\cX|$. For class counts $n_s$, the radii $\tau=\max_s R(d,n_s,\delta/6)$ and $\rho=R(d_0,n,\delta/6)$ cover the three distances jointly with probability at least $1-\delta/2$.

For any fixed menu and deviation, the signed loss lies in $[-1,1]$, so its class mean differs by at most $2\tau$ between the empirical and population laws. Maximizing over the same deviations preserves this uniform bound. The probability of consultation lies in $[0,1]$ and under nominal reporting depends only on $(X,G)$, giving uniform error $\rho$. A common report alphabet must include unobserved records. Duplicating a row for such a report preserves the maximum, whereas adding a row that follows $H$ can raise a negative maximum to zero.

Let $C^\star=\full$ under the population law. When $\eps>2\tau$, consider a policy that uses the population optimum with private probability $\lambda=(\eps-2\tau)/(\eps+2\tau)$ in every row and follows $H$ otherwise. This scales each paired loss by $\lambda$, bounding empirical excess by $\lambda(\eps+2\tau)=\eps-2\tau$. The policy is thus feasible in the tightened empirical program. Empirical optimality and the two cost comparisons give
\[
 C_P(\widehat d)\le \widehat C(\widehat d)+\rho
 \le\lambda(C^\star+\rho)+(1-\lambda)+\rho,\qquad
 C_P(\widehat d)-C^\star\le 2\rho+4\tau/\eps .
\]
The tightened constraints ensure population feasibility. If $\eps\le2\tau$ or a class is absent, following $H$ is safe and the cost bound is vacuous.

The chance that either count falls below $np_{\min}/2$ is at most $2\exp(-np_{\min}/8)$ by the binomial lower-tail bound. With $\alpha=\delta/6$, a sufficient sample size is
\[
 n\ge\max\left\{
 \frac8{p_{\min}}\ln\frac4\delta,\quad
 \frac{64[d\ln 2+\ln(6/\delta)]}{p_{\min}\eps^2r^2},\quad
 \frac{8[d_0\ln 2+\ln(6/\delta)]}{r^2}
 \right\}.
\]
On the joint event, $\tau\le\eps r/8$ and $\rho\le r/4$ imply regret at most $r$, proving the upper bound for fixed alphabets.

\paragraph{Exchangeability and sample size.}
Given the count of marks and $(S,Z,G,H)$, the location kernel is known and uniform under Proposition~\ref{thm:sparse}(2). Estimate the joint law of the count and these variables, then extend by this kernel. For the signed losses it suffices to estimate the count, $Z,G$ on disagreements conditional on class, pooling all agreements into one zero cell. For cost use the count and $G$ unconditionally. A common conditional kernel cannot increase total variation, so $d=2(m+1)|\mathcal Z|+1$ and $d_0=2(m+1)$ suffice, even when deviations use exact locations. The resulting empirical law has the required symmetry and the tightened LP uses the count formulation. For arbitrary single-mark laws simply use $|\cX|\le q+1$ and Proposition~\ref{thm:sparse}(1).

\paragraph{A tight five-parameter lower bound for arbitrary single-mark laws.}
Take $q=2m\ge2$ for now. Give blanks probability $1/2$ and each location mass $1/(2q)$. Let $S\in\{0,1\}$ be independent of $X$ with $\PP(S=1)=p_{\min}\in(0,1/2]$, $\PP(S=0)=1-p_{\min}$, and set $c=p_{\min}/(1-p_{\min})\in(0,1]$, $\beta_0=(1-c)4\eps$ and $Z$ constant. Following the hypercube testing argument of \citet{tsybakov2009}, index the law by $\omega\in\{0,1\}^m$, with one bit choosing the low-risk member of each pair of locations; all other records, including blanks, are high risk. Set $\theta_L=4\eps$ and $\theta_H=4\eps(1+128r)$. Conditional on $X=x$ and $S=s$, assign the four cells $(G,H)$ as follows: for $S=1$, in the order $(1,1),(0,1),(1,0),(0,0)$ (both correct, only $G$ errs, only $H$ errs, both err),
\[
 \left(\tfrac14,\ \tfrac14+\theta_x/2,\ \tfrac14-\theta_x/2,\ \tfrac14\right);
\]
and for $S=0$, in the order $(0,0),(1,0),(0,1),(1,1)$ (again both correct, only $G$ errs, only $H$ errs, both err),
\[
 \left(\tfrac14+\beta_0/2,\ \tfrac14+(\beta_0+c\theta_x)/2,\ \tfrac14-(\beta_0+c\theta_x)/2,\ \tfrac14-\beta_0/2\right).
\]
For $0<\eps\le1/32$ and $0<r\le1/128$, we have $\theta_x\le8\eps\le1/4$ and $\beta_0+c\theta_x\le(1+c)4\eps\le1/4$, so every cell has mass at least $1/8$. Using $(1-p_{\min})c=p_{\min}$, the visible marginal law of $(G,H)$ given $X=x$ is identical for every $\omega$, with $\PP(G=0\mid X=x)=\PP(G=1\mid X=x)=1/2$ and positive probability on both disagreements. Deployment observations therefore reveal no bits beyond what the training sample supplies.

Fix any returned protocol, including its nominal encoder and possibly history-dependent verifier. For a batch of size $N$ and $g\in\{0,1\}$, define
\begin{align*}
 u_{x,g}&=\frac1N\sum_{i=1}^N\PP_{e,V}(A_i=G_i\mid X_i=x,G_i=g,H_i=1-g),\\
 \bar u_x&=\frac{u_{x,0}+u_{x,1}}2,\qquad
 U=\E\bar u_X,\qquad
 W_H=\E[\bar u_X\ind\{X\text{ is high risk}\}].
\end{align*}
Because the protocol never observes $S_i$, given $(X_i=x,G_i=g,H_i=1-g)$ the event $\{A_i=G_i\}$ is conditionally independent of $S_i$ and depends only on the common visible law, not on $\omega$. Moreover, the pre-consultation decision $\{Q_i=0\}$ is conditionally independent of $H_i$ given $(X_i=x,G_i=g)$ and implies $A_i=G_i$ by no reversal, so $\PP(Q_i=0\mid X_i=x,G_i=g)\le u_{i,x,g}$. Averaging over the fair marginal of $G_i$ given $X_i=x$ yields $1-C\le U$. Under nominal reporting (an allowed deviation), averaging~\eqref{eq:cap} over positions gives
\[
 \diff_1^{\rm nom}=\tfrac14\E[u_{X,0}-u_{X,1}]+\E[\theta_X\bar u_X]\le\eps,\qquad
 \diff_0^{\rm nom}=\tfrac14\E[u_{X,1}-u_{X,0}]+\E[(\beta_0+c\theta_X)\bar u_X]\le\eps .
\]
Summing the two bounds cancels $\tfrac14\E[u_{X,0}-u_{X,1}]$ and gives $\E[(\beta_0+(1+c)\theta_X)\bar u_X]\le2\eps$. Since $\beta_0+(1+c)\theta_L=8\eps$ and $\beta_0+(1+c)\theta_H=8\eps(1+64(1+c)r)\ge8\eps(1+64r)$, we obtain
\[
 C\ge1-U,\qquad U+64rW_H\le1/4 .
\]
Thus $\full\ge3/4$. An informed verifier that skips iff it inspects a reported low-risk location and finds a mark attains $C=3/4$ with class excess $\tfrac14\theta_L=\eps$ for $S=1$ and $\tfrac14(\beta_0+c\theta_L)=\eps$ for $S=0$; any deviation can only reduce skips at low-risk marks, so $\full=3/4$.

On success, $U\ge1/4-r$ and $W_H\le1/64$. Decoding the member with larger $\bar u_x$ as low risk (breaking ties deterministically) gives
\[
 \frac{d_{\rm Ham}(\widehat\omega,\omega)}m
 \le4(1/4-U+2W_H)\le4r+1/8\le3/16 ,
\]
so the expected error fraction is at most $3/16+\delta\le5/16$. For neighbors differing in one bit, the two changed positions have total mass $1/q$, and $\theta_x$ changes by $512\eps r$. Since every cell has mass at least $1/8$, bounding relative entropy by the chi-squared divergence gives single-item divergence at most $2\cdot(256\eps r)^2/(1/8)=2^{20}\eps^2r^2$ given $S=1$ and at most $2^{20}c^2\eps^2r^2$ given $S=0$. Weighting by $(p_{\min},1-p_{\min})/q$ and using $(1-p_{\min})c^2=p_{\min}c\le p_{\min}$ yields
\[
 \KL(P_\omega\Vert P_{\omega'})\le 2^{21}p_{\min}\eps^2r^2/q .
\]
If $n\le q/(2^{24}p_{\min}\eps^2r^2)$, Pinsker's inequality bounds the $n$-sample total variation by $1/4$, forcing coordinatewise mean error at least $(1-1/4)/2=3/8$, a contradiction. For two complementary vectors (total changed mass $1/2$), the single-item divergence is at most $2^{20}p_{\min}\eps^2r^2$, so data processing gives $n2^{20}p_{\min}\eps^2r^2\ge\mathrm{kl}(1-\delta,\delta)\ge\tfrac12\ln(1/\delta)$. Combining both bounds proves the five-parameter lower bound. For odd $q$, assign zero probability mass to the $q$-th location. The argument holds for all $1\le K\le q$, including $K=q$, because extra reads reveal no labels.

\paragraph{A product lower bound for the hidden signal alphabet.}
Now suppose $q=2m\ge64$, $1\le K\le q/64$, $|\mathcal Z|\ge3$, $p_{\min}\in(0,1/2]$, $0<\eps\le1/64$, $0<r\le1/256$ and $0<\delta\le1/8$. Write $M=2\lfloor(|\mathcal Z|-1)/2\rfloor\ge2$ and label $M+1$ symbols in $\mathcal Z$ as $\{0,1,\ldots,M\}$ (assigning zero mass to any unused symbol). Set $\eta=8192\eps r\le1/2$. Give blanks mass $1/2$ and each location mass $1/(2q)$, with independent $S$ satisfying $\PP(S=1)=p_{\min}$. On blanks, let $Z=0$ deterministically and set the four $(G,H)$ probabilities (in the class-aligned order: both correct, only $G$ errs, only $H$ errs, both err) to $(3/8,3/8,1/8,1/8)$ in both classes; hence $\PP(G=0\mid X=0,S=s)=1/2$ and $\Delta_0=1/4$.

On every marked location $j\in[q]$, set the marginal $(G,H)$ probabilities (in the same class-aligned order) to $(\tfrac14+2\eps,\tfrac14+2\eps,\tfrac14-2\eps,\tfrac14-2\eps)$ in both classes, so $\PP(G=0\mid X=j,S=s)=1/2$ and $\Delta=4\eps$. Put $Z=0$ on all agreements and allocate $B_{j,0}=\tfrac18+2\eps$, $C_{j,0}=\tfrac18-2\eps$ in both classes. Split the remaining disagreement mass ($\tfrac18$ each for $B$ and $C$) across $\{1,\ldots,M\}$:
\begin{itemize}
\item On $S=0$ at every location, and on $S=1$ at every low-risk location, set $B_{j,z}=C_{j,z}=1/(8M)$ for $z\in\{1,\ldots,M\}$.
\item On $S=1$ at each high-risk location $j$, draw an independent uniform sign vector $\tau^{(j)}\in\{\pm1\}^{M/2}$ and for $k=1,\ldots,M/2$ set
\[
 B^{(1)}_{j,2k-1}=C^{(1)}_{j,2k}=\frac{1+\tau^{(j)}_k\eta}{8M},\qquad
 C^{(1)}_{j,2k-1}=B^{(1)}_{j,2k}=\frac{1-\tau^{(j)}_k\eta}{8M}.
\]
\end{itemize}
Because every pair sums to $1/(4M)$, the visible deployment law of $(X,G,H)$ is identical for all $(\omega,\tau)$, with $\PP(G=0\mid X=x)=1/2$ everywhere.

Given any returned batch protocol $(e,V)$, apply Theorem~\ref{thm:direct} using this common visible law to construct direct rows $(p_r)_{r\in\cX}$ and then Section~\ref{sec:excess} to obtain skip probabilities $d_r(x,g)$—a purely public reduction that depends neither on $\omega$ nor on $\tau$. Write $T_r(x)=\tfrac12(d_r(x,0)+d_r(x,1))$, $w=\max_r T_r(0)$, $U_j=\max_r T_r(j)$, $L_j=\min_r T_r(j)$, $U=\tfrac1{2q}\sum_j U_j$, $U_H=\tfrac1{2q}\sum_{j\in\mathcal H}U_j$, $L_H=\tfrac1{2q}\sum_{j\in\mathcal H}L_j$, and $W_H=U_H-L_H$. Then nominal cost satisfies $C\ge1-\tfrac12 w-U$. Let $r_0^+$ attain $w$ and $r_j^+,r_j^-$ attain $U_j,L_j$. Consider the allowed deviation that chooses $r_0^+$ on blanks, $r_j^+$ on $(j,z=0)$, and on high-risk marks chooses $r_j^+$ on whichever member of $\{2k-1,2k\}$ has $\gamma^{(1)}_{j,z}>0$ and $r_j^-$ on the other, using the \emph{same} rows in class $S=0$. Summing $\diff_1\le\eps$ and $\diff_0\le\eps$ cancels every $d_r(x,0)-d_r(x,1)$ term across blanks, $z=0$ and each signal pair, yielding
\[
 \tfrac18 w+4\eps U+\frac{\eta}{16}W_H\le\eps .
\]
Substituting $U\ge1-C-\tfrac12 w$ and $\eta=8192\eps r$ gives $(1-C)+(\tfrac1{32\eps}-\tfrac12)w+128rW_H\le\tfrac14$. Hence $\full\ge3/4$, attained with equality by skipping iff a reported low-risk mark is found (excess $\tfrac14\cdot 4\eps=\eps$ in both classes). Whenever the protocol is safe with $C\le3/4+r$, we obtain $w\le r$ (as $\eps\le1/64$) and $W_H\le1/128$. By~\eqref{eq:compact}, every row satisfies $\sum_j L_j\le\sum_j T_r(j)\le K+(q-K)w$, so $L_H\le\tfrac{K}{2q}+\tfrac12 w\le\tfrac1{128}+\tfrac12 r$ (since $K\le q/64$) and hence $U_H=W_H+L_H\le\tfrac1{64}+\tfrac12 r$. Decoding the pair member with larger $U_j$ as low risk gives Hamming error fraction at most
\[
 4\left(\tfrac14-U+2U_H\right)\le 10r+\tfrac18\le\tfrac{42}{256}<\tfrac3{16}.
\]
Including failure probability $\delta\le1/8$, the expected Hamming error fraction under a uniform prior on $(\omega,\tau)$ is at most $74/256$.

Fix $n\le q\sqrt M/(2^{27}p_{\min}\eps^2 r^2)$ and assume without loss of generality that $n\ge128$ (since an algorithm for fewer samples can ignore extra ones, and the right-hand side exceeds $360$ for all stated parameter ranges). Draw a Poissonized sample of size $N\sim{\rm Poi}(2n)$; feed the first $n$ samples to the learner if $N\ge n$ and output $\widehat\omega=0$ otherwise. Because $\PP({\rm Poi}(2n)<n)\le e^{-n/6}<1/256$, the Poissonized decoder's expected Hamming error fraction is at most $75/256$. Fix coordinate $i\in\{1,\ldots,m\}$ and condition on $\omega_{-i}$ and all $\tau$ outside pair $i$. Let $Q_0,Q_1$ be the Poissonized sample laws when $\omega_i=0$ (mixing uniformly over $\tau^{(2i)}$) and $\omega_i=1$ (mixing over $\tau^{(2i-1)}$), respectively, and let $Q_{\rm flat}$ make both members of pair $i$ low risk. Under $N\sim{\rm Poi}(2n)$, cell counts are mutually independent Poisson variables, and $Q_0$ differs from $Q_{\rm flat}$ only at location $2i$, class $S=1$, signals $z\in\{1,\ldots,M\}$, where each disagreement cell has mean $\mu_z=2n\cdot\tfrac1{2q}\cdot p_{\min}\cdot\tfrac1{8M}=\frac{np_{\min}}{8qM}$. Pairing $A_k=K_{2k-1}+L_{2k}$ and $B_k=L_{2k-1}+K_{2k}$ (each i.i.d.\ ${\rm Poi}(2\mu_z)$) gives likelihood ratio $\Lambda=\prod_{k=1}^{M/2}\Lambda_k$ with $\E_{Q_{\rm flat}}[\Lambda_k^2]=\cosh(4\mu_z\eta^2)\le\exp(8\mu_z^2\eta^4)$. Hence
\[
 \E_{Q_{\rm flat}}[\Lambda^2]\le\exp(4M\mu_z^2\eta^4)=\exp\!\left(\frac{n^2p_{\min}^2\eta^4}{16q^2M}\right)\le\exp\!\left(\frac1{64}\right)<1+\frac1{16},
\]
so $\mathrm{TV}(Q_0,Q_{\rm flat})\le\tfrac12\sqrt{1/16}=\tfrac18$ and $\mathrm{TV}(Q_0,Q_1)\le\tfrac14$ by the triangle inequality. Averaging over coordinates forces expected Hamming error fraction at least $(1-1/4)/2=3/8=96/256>75/256$, a contradiction. For odd $q$, assign zero mass to location $q$. Combining with the $\ln(1/\delta)/(p_{\min}\eps^2r^2)$ confidence bound from part~1 completes the proof.

\subsection{A fixed-alphabet comparison within Example 1}
For $1\le K<q$, let $g=p(1-K/q)$, $t=(q-K)/(q-1)$, $0<\eps\le0.0025t$, $0<\delta\le1/4$ and $0<r<g/2$. Even in family~\eqref{eq:xi}, learning requires order $\ln(1/\delta)/(\eps^2r^2)$ observations for fixed $q,K$. The following proof also explains why the zero-tolerance case differs.

\paragraph{Lower bound.}
For the given $q,K$ and $t=(q-K)/(q-1)$, the pointer contributes $a_{\xi/10}=t\xi/20$ per unit weight. Both $\xi_0=20\eps/t$ and $\xi_1=\xi_0(1+2r/g)$ lie in $[0,0.1]$. Substituting their respective contributions $\eps$ and $\eps(1+2r/g)$ in~\eqref{eq:piece} separates the optima by $2r/(1+2r/g)>r$. Yet the joint law of $(X,S,G,H)$ is unchanged. For any fixed returned protocol, including a batch encoder with a verifier that retains its history, we can couple the nominal message and observation processes identically. The protocol thus has a common nominal cost, allowing us to use that cost as a test.

Under the first law, the returned cost is at most the smaller optimum plus $r$ with probability at least $1-\delta$. Under the second law, this event implies a violation and hence has probability at most $\delta$. Data processing for the event gives the testing inequality \citep{kaufmann}
\[
 n\KL(P_0\Vert P_1)\ge\mathrm{kl}(1-\delta,\delta).
\]
Only two marked cells change, both with $G$ incorrect and each of unconditional mass $0.05$. The bound $\ln x\le x-1$ implies $\mathrm{kl}(a,b)\le (a-b)^2/[b(1-b)]$. Since both values of $b$ lie in $[0.5,0.6]$, we have
\[
 \KL(P_0\Vert P_1)\le\frac{0.1}{0.24}(\xi_1-\xi_0)^2
 =\frac{2000\eps^2 r^2}{3g^2t^2},\qquad
 n\ge\frac{3g^2t^2\ln(1/\delta)}{8000\eps^2r^2}.
\]
The last inequality uses $\delta\le1/4$. At $\eps=0$, comparing $\xi=0$ with arbitrarily small $\xi>0$ gives a fixed gap $g$ while the divergence per item vanishes. No finite sample size can then guarantee both criteria uniformly for $r<g$ and $\delta<1/2$.

\paragraph{Learning only the dependence parameter.}
When the law belongs to~\eqref{eq:xi}, let $m$ count marked training items with $G\ne S$, and let $Y$ count those among them with $H=S,Z=G$ or $H\ne S,Z\ne G$. Then $m\sim{\rm Bin}(n,0.1)$ and $Y\mid m\sim{\rm Bin}(m,0.45+\xi)$. An explicit learner solves~\eqref{eq:F} at $\kappa=U/10$. For $m=0$ it uses $U=0.1$, and for $m>0$ it uses
\[
 U=\operatorname{clip}_{[0,0.1]}\left(\frac Ym-0.45+\sqrt{\frac{\ln(4/\delta)}{2m}}\right).
\]
For fixed weights in~\eqref{eq:F}, the excess $Dw+t\xi v/20$ is nondecreasing in $\xi$. Thus the policy is safe whenever $U\ge\xi$. In the stated parameter range the slope of the optimum as a function of $\xi$ is bounded by $gt/(20\eps)$ on either segment of~\eqref{eq:piece}. Indeed on the lower-$\xi$ segment the bound $t/[40(D-\eps)]$ suffices, and $\eps\le 0.0025t$ with $g\ge t/4$ implies the comparison. A count lower-tail bound and two-sided Hoeffding give $m\ge n/20$ and $0\le U-\xi\le 2\sqrt{\ln(4/\delta)/(2m)}$ jointly with probability at least $1-\delta$ when $n\ge80\ln(2/\delta)$. Requiring also $n\ge g^2t^2\ln(4/\delta)/(10\eps^2 r^2)$ suffices for regret at most $r$. This learner avoids estimating the whole record distribution.

\subsection{An exact two-law benchmark}\label{app:two}
\begin{proposition}[Two known alternatives]\label{prop:integer}
For $q=1024$, $K=1$ and $\eps=0.001$, let $P,Q$ denote the laws in~\eqref{eq:xi} at $\xi=0.02,0.04$, respectively. The minimum fixed sample size for a randomized learner observing complete independent records is $n=66{,}843$ under the requirements
\[
 P^n\{C<3071/4096\}\ge 0.95,\qquad
 Q^n\{\text{both class constraints hold}\}\ge 0.95.
\]
The same threshold applies to joint safety and regret at most $r$ with probability $0.95$ at each law, for any $0\le r<3071/4096-1/2$. Probabilities include the learner's coins.
\end{proposition}
\begin{proof}
The two optima are $1/2$ and $3071/4096$. By the common-cost argument, deciding $P$ on the first event gives a test with both errors at most $0.05$. Conversely, a test gives a policy that uses the pointer on deciding $P$ and mixes it equally with an independent check on deciding $Q$. A correct decision attains the safe optimum, so the same reduction applies to the joint criterion. The relative entropy bound gives
\[
 n\ge\left\lceil
 \frac{0.9\ln 19}{0.05[\mathrm{kl}(0.52,0.54)+\mathrm{kl}(0.58,0.56)]}
 \right\rceil =32{,}753.
\]
For an exact calculation, group the unchanged observations into one cell of mass $0.9$ and split each of the two marked cells where $G$ errs according to whether $Z=G$. Likelihood ratios are constant within cells. Listing the common cell first, then errors by the machine alone (match, mismatch), then joint errors (match, mismatch), gives
\[
 p=(900,26,24,29,21)/1000,\qquad q'=(900,27,23,28,22)/1000 .
\]
Let $B_n(\lambda)=\sum_\omega\min\{\lambda P^n(\omega),(1-\lambda)Q^n(\omega)\}$ over the five-cell sequences. The smallest achievable maximum error is $R_n=\max_{\lambda\in[0,1]}B_n(\lambda)$. Indeed $B_n$ is the lower envelope of the weighted errors of finitely many deterministic tests. At its interior maximum, active lines have slopes bracketing zero. Mixing at most two such tests equalizes the errors at that value. Each is a likelihood-ratio test with a possible tie rule.

Denote the values of $B_n$ at $0.4985,0.5,0.5015$ by $B_-,B_0,B_+$, respectively. If $B_0$ exceeds both neighbors, concavity places the maximizer between them. Extending the two secants past the center gives $B_0\le R_n\le2B_0-\min(B_-,B_+)$. The absolute errors below are less than $5.1\cdot10^{-8}$, including display rounding.
\begin{center}
\begin{tabular}{rrrr}
\toprule
$n$ & $0.4985$ & $0.5$ & $0.5015$\\
\midrule
$66{,}842$ & & $0.050000567080$ &\\
$66{,}843$ & $0.049999068769$ & $0.049999298093$ & $0.049998963101$\\
\bottomrule
\end{tabular}
\end{center}
Thus $R_{66842}>0.05000051$ and $R_{66843}<0.04999979$. Since a test can ignore an extra observation, the threshold follows once we certify these approximations.

\paragraph{Finite sum.}
Let $z_i=\sqrt{p_iq'_i}$, $A=\sum_i z_i$, $M_i=z_i/A$, $L_i=\ln(p_i/q'_i)$, $\psi(t)=\sum_i z_i e^{\mathrm i tL_i}$ and let $S_n$ be the sum of $n$ independent $L_i$ under $M$. The minimum of two positive numbers is their geometric mean times the exponential of minus half the absolute log ratio. For $u=\ln(\lambda/(1-\lambda))$ and $c=\sqrt{\lambda(1-\lambda)}$, this yields
\[
 B_n(\lambda)=cA^n\,\E e^{-|S_n+u|/2}.
\]
We periodize $f(x)=e^{-|x|/2}$ by summing the translates $f(x+20\pi k)$ over all integers $k$. Since $\E e^{\pm S_n/2}=A^{-n}$ and $c(e^{u/2}+e^{-u/2})=1$, the total weighted contribution of nonzero translates is at most $\sum_{k\ge1}e^{-10\pi k}<10^{-12}$. Integrating $f(x)e^{-\mathrm i jx/10}$ on the real line gives the Fourier coefficients $[20\pi(1/4+(j/10)^2)]^{-1}$ after dividing by the period. Pairing opposite frequencies in this absolutely summable series and truncating with $h=1/10$ gives the approximation
\[
 \frac{ch}{\pi}\left(2A^n+
 \sum_{j=1}^{70}\frac{\Re[e^{\mathrm i jhu}\psi(jh)^n]}{1/4+(jh)^2}\right).
\]

\paragraph{Remainder.}
If any $\Delta_i(t)=\operatorname{dist}(t L_i,2\pi\mathbb Z)$ is at least $0.3$, we obtain an upper bound by retaining only the pair $(0,i)$ with $L_0=0$ in
\[
 |\psi(t)/A|^2=1-2\sum_{i<j}M_i M_j[1-\cos(t(L_i-L_j))].
\]
Using $1-\cos d\ge 2d^2/\pi^2$ on $[0,\pi]$ gives
$|\psi(t)/A|^n\le\exp(-2n\cdot 0.9\cdot 0.021\cdot 0.3^2/\pi^2)<10^{-9}$.
The remaining weights satisfy $h\sum_{j>70}(jh)^{-2}\le 1/7$.

For the other frequencies $t=jh>7$, set $a=|L_4|=\ln(22/21)$ and $r_i=|L_i|/a$ for $i=1,2,3$. Then $t$ is within $0.3/a<7$ of $2\pi k/a>135k$ for a positive integer $k$, and $\operatorname{dist}(kr_i,\mathbb Z)<0.6/(2\pi)<0.1$ for every $i$. The enclosures $10^5 r_i\in[81127,81128],[91486,91487],[75432,75433]$ respectively give
$\min_{1\le k\le36}\max_i\operatorname{dist}(kr_i,\mathbb Z)\ge 0.20572$ by 36 integer comparisons. Thus the first possible center index is at least 37 and any two are separated by at least 37. Each center covers at most 141 grid points with $t>134k$. Combining this count with $\sum_{m\ge1}m^{-2}\le2$, $A^n<0.26$ and $c\le1/2$ bounds the error before display rounding by
\[
 10^{-12}+\frac{0.26}6\left(\frac{10^{-9}}7+
 \frac{2\cdot141}{10\cdot134^2\cdot37^2}\right)<5\cdot10^{-8}.
\]
The accompanying \texttt{overlap.py} evaluates the finite sums by outward-rounded integer intervals with 26 decimal places. It uses integer square roots, the series for $2\operatorname{arctanh}((p-q)/(p+q))$ through degree 19 with a geometric tail, and Taylor series for the complex exponential through degree 20 with remainder at most $0.35^{21}/21!$. Each computed finite interval has width below $10^{-15}$. The code also checks the ratio enclosures and the 36 comparisons.
\end{proof}

This fixed-sample threshold is exact for the two known alternatives. It provides a necessary condition for the same guarantees over any family containing both laws. Sufficiency for a larger family would require a separate argument.

\subsection{Simultaneous one-sided bounds}\label{app:cal}
For a fixed pool of candidate policies, we can calibrate worst-case excess risks without estimating the record distribution, though the best candidate may be far from $\full$. Only disagreements contribute to excess error; when both judgments err, their errors cancel in a paired comparison. For a fixed policy $j$ as in Section~\ref{sec:excess} on class $s$, define $\Delta_Y=\ind\{G\ne s\}-\ind\{H\ne s\}$ and
\begin{equation}\label{eq:paired}
 Y_j=\Delta_Y\begin{cases}
 \max_r d_{jr}(X,G) & G\ne s,\\
 \min_r d_{jr}(X,G) & G=s .
 \end{cases}
\end{equation}
Then $\E_s Y_j$ equals the worst excess~\eqref{eq:excess} when $Z$ reveals $G$ and upper bounds it otherwise, with $\operatorname{Var}_s(Y_j)\le P_s(G\ne H)$. Inverting a mixture of fixed bets \citep{bettingmean} gives an upper confidence bound $U_{sj}$ on $\E_s Y_j$ (Appendix~\ref{app:cal} also tightens the bound for weaker signals).

When a sender names a coordinate $i$ with public label $y_i$ (or abstains) and a rule skips iff $G=y_i=b$ and $X_i>\tau$, the largest score capable of causing a new error in class $s=1-b$ is $T_s=\max_{i:y_i=b}X_i$ on $\{G=b,H=s\}$ and $-1$ otherwise (replacing the maximum by a preselected coordinate's score for a silent rule). For $0\le k<n_s$ chosen from class count $n_s$ alone, let $\tau$ be the $(k+1)$st largest calibration value of $T_s$; with failure probability at most $\alpha$, the strict tail $P_s(T_s>\tau)$ is bounded by
\begin{equation}\label{eq:rank}
 U_{sk}^{\rm rank}=\mathrm{Beta}^{-1}_{1-\alpha}(k+1,n_s-k),
\end{equation}
valid even with score ties \citep{clopperpearson1934,tongnp2018}.

\begin{proposition}[Simultaneous calibration]\label{prop:cal}
Fix policies and score functions on development data, and let failure probabilities across classes, fixed policies and ranks sum to at most $\delta$. Minimize the nominal consultation rate on an independent i.i.d.\ calibration sample over weights $w_j,\omega_{bk}\ge0$ satisfying
\begin{align}
 \sum_j w_j+\sum_k\omega_{bk}&\le1\quad(b=0,1),\nonumber\\
 \sum_j w_jU_{sj}+\sum_k\omega_{1-s,k}U_{sk}^{\rm rank}
 &\le\eps\quad(s=0,1).\label{eq:safe}
\end{align}
Here rank rules for prediction $b=1-s$ can add errors only in the opposite class $s=1-b$. Randomizing privately after the report (following $H$ with remaining probability) ensures that with probability at least $1-\delta$, \emph{every} feasible mixture meets both population limits.
\end{proposition}

\paragraph{Signed comparison with following the human.}
Conditional on development, let $Y_1,\ldots,Y_m$ denote the paired losses~\eqref{eq:paired} of one fixed policy in one class, with mean $\mu$. For $-1\le u<1$, the average wealth over ten bets is
\[
 W(u)=\frac1{10}\sum_{c\in\mathcal B}
 \prod_{i=1}^m\left(1-c+c\,\frac{1-Y_i}{1-u}\right),\qquad
 \mathcal B=\{0.025,0.05,0.10,0.20,0.40,0.65,0.85,0.95,0.995,1\}.
\]
Let $U=\inf\{u:W(u)\ge 1/\alpha\}$, with $U=1$ for the empty set. The factors are nonnegative and nondecreasing in $u$, and at $u=\mu<1$ each product has expectation one by independence. Thus $\PP(U<\mu)\le\PP(W(\mu)\ge1/\alpha)\le\alpha$. If $\mu=1$, all observations equal one almost surely and the endpoint is one. We use one observation per image, integrating known within-image randomization where applicable. The extremum can be computed per record because the loss difference on a disagreement has a fixed sign once $G$ and $s$ are fixed. Revealing $G$ is a conservative enlargement when the actual signal is weaker.

\paragraph{A bound that uses the sender's actual information.}
For a fixed policy in class $s$, let $W_i=(X_i,Z_i)$ and $Y_i(r)=\Delta_i d_r(X_i,G_i)$. If several observations have the same $W_i$, a sender cannot choose a different action based on their hidden judgments. Define $b_c(y,u)=1-c+c(1-y)/(1-u)$ and replace the wealth above by
\[
 \widetilde W(u)=\frac1{|\mathcal B|}\sum_{c\in\mathcal B}
 \prod_{w\ \mathrm{observed}}\min_r\prod_{i:W_i=w} b_c(Y_i(r),u).
\]
This expression only requires enumerating reports within observed cells. Its inversion at $1/\alpha$ upper bounds the worst excess $\diff_s$ at the same confidence level. To see this, fix a population maximizer $f^\star(w)$ of the conditional mean loss change in each cell, before sampling. The observations $Y_i(f^\star(W_i))$ are i.i.d.\ with mean $\diff_s$. For every sample, $\widetilde W(u)$ is at most the wealth of this fixed strategy, since each minimum allows $r=f^\star(w)$. The preceding argument at $u=\diff_s$ therefore applies, including the endpoint convention. There is no union bound over strategies.

In the other direction, $b_c$ is nonincreasing in the loss. Moving the minimum inside the product over observations can only decrease wealth and gives exactly the computation using~\eqref{eq:paired}. The endpoint from $\widetilde W$ is therefore no larger. The two bounds coincide if all observed cells are singletons or $Z$ reveals $G$. The simple pointer in Appendix~\ref{app:old} admits a direct formula that also exploits the symmetry of the mark locations.

\paragraph{Ranks and ties.}
For $m=n_s$, the value $U$ in~\eqref{eq:rank} solves $\PP\{\mathrm{Bin}(m,U)\le k\}=\alpha$. The lowest score $v$ satisfying $P_s(T_s\le v)\ge1-U$ has $P_s(T_s>v)\le U$ and $P_s(T_s\ge v)\ge U$. If the strict tail at the selected threshold exceeds $U$, that threshold must be below $v$. At most $k$ calibration scores can then be at least $v$, an event of probability at most $\alpha$. This argument allows atoms. We fix the rank indices given counts before observing scores and use simultaneous bounds for multiple indices. If no rank qualifies for a given budget, the corresponding rule remains inactive.

\paragraph{Mixtures.}
A rule triggered only when $G=s$ has nonpositive loss change in class $s$. For the remaining rules and fixed policies, we apply the classwise union bound conditional on calibration class counts and independent development data. Weighting the resulting upper bounds gives~\eqref{eq:safe} for every feasible choice. Each rank rule contributes only to the skip probability for its own prediction. The two capacity inequalities ensure that the total selection probability after seeing either prediction is at most one. A common message supports the implementations in Section~\ref{sec:data}. For arbitrary frozen policies with different nominal report rules one can transmit a tuple of reports, using the appropriate component after drawing the private branch. For a single frozen proposal, its allowable weight is one if $\max_s U_{sj}\le\eps$ and otherwise $\eps/\max_s U_{sj}$. The verifier follows $H$ with the remaining probability, drawing the branch privately after reporting.

\paragraph{More than two classes.}
For a finite label set the prefix argument in Theorem~\ref{thm:direct} is unchanged. For the restricted policies in this subsection, $\Delta=\ind\{G\ne s\}-\ind\{H\ne s\}$ still has a fixed weak sign given $G$ and $s$. It may now vanish even on a disagreement, but~\eqref{eq:paired} remains valid. For each prediction $b$ and class $s\ne b$, we form $T_{sb}$ as in Section~\ref{sec:cal} using the event $G=b,H=s$. The deployed cutoff for $b$ is the maximum of the individual class cutoffs at ranks determined by class counts. Increasing the cutoff can only decrease the harmful tail in each class. With simultaneous bounds $U_{sbk}$ for these tails, replace the rank sum in~\eqref{eq:safe} by $\sum_{b\ne s,k}\omega_{bk}U_{sbk}$ and impose one capacity constraint per prediction. This proves the extension for policies that decide whether to consult before observing the answer and follow it on consultation. A policy allowed to consult and retain $G$ on some disagreements need not have this form.

\subsection{Independent batches with dependent judgments}\label{app:group}
Suppose calibration batches are i.i.d.\ and have a common size $B$. The target is a uniformly chosen item from a fresh batch, with class probabilities strictly positive. Within-batch dependence is unrestricted. For fixed policies trained on independent data, replace each single-item factor in the paired bound by a batch factor. For a bet $a\in(0,1)$ and candidate class mean $v<1$, use
\[
 L_g(v)=1-\frac{a}{B(1-v)}\sum_{i=1}^B\ind\{S_{gi}=s\}(Y_{gi}-v)
\]
in batch $g$, taking terms outside the class to be zero. This is the average of the ordinary factors on class members and ones elsewhere. Thus it is nonnegative and nondecreasing in $v$. Its expectation at the target conditional mean is one, because the expected sum equals $B\PP(S=s)(\E_sY-v)$. Products over independent batches and mixtures over fixed bets therefore invert exactly as in Appendix~\ref{app:cal}. At mean one every observed class member has loss one almost surely. No independence conditional on batch class counts is needed.

For rank rules draw one uniform index independently in each batch before observing its scores or labels. The selected items are i.i.d.\ from the target law. Apply~\eqref{eq:rank} conditional on their class counts, using fixed error allocations. A union bound with the unconditional paired bounds gives Proposition~\ref{prop:cal} for this sampling scheme. All items may enter the empirical cost objective. This extension requires independent batches, an assumption that repeated workers can compromise. The equal-size comparisons below use the ordinary calibration procedure on subsamples and do not assume this extension for the observed data.

\section{Reference images on CIFAR-10N}\label{app:data}
\subsection{Separate candidate families}\label{app:separate}
We first examine the original image split (Image~1). We allow one inspection per image and an excess error of $0.1$ percentage points in each class. CIFAR-10N supplies three votes per image for the 50,000 CIFAR-10 training images \citep{krizhevsky,cifarn}. The annotations predate the choice of references. A ridge classifier on frozen ResNet-50 features \citep{heresnet2016} predicts $G$. The deviating sender can use $G$, binned entropy and an auxiliary prediction. By~\eqref{eq:excess}, the latter two signals cannot increase the worst-case error once $G$ is known.

\begin{table}[ht]
\centering
\caption{CIFAR-10N results on 16,000 evaluation images (\%). We measure consultation rates under nominal reporting and class errors under worst-case reporting. Bold entries exceed empirical limits. Asterisks mark retrospective comparisons. The last row assumes the verifier can trust the first maximizing index.}\label{tab:eval}
\small\setlength{\tabcolsep}{3.1pt}
\begin{tabular}{lrrr}
\toprule
 & Nominal & \multicolumn{2}{c}{Worst-case error}\\
\cmidrule(lr){3-4}
Policy & Consultations & Vehicle & Animal\\
\midrule
Panel &100.00&1.062&0.805\\
Class limit & &1.162&0.905\\
Machine &0.00&\textbf{2.615}&\textbf{2.931}\\
Fixed coordinate &99.93&1.062&0.805\\
Simple pointer &38.53&1.157&\textbf{1.042}\\
Silent LP &7.04&\textbf{1.464}&\textbf{1.187}\\
Score LP &41.17&1.095&\textbf{1.071}\\
\midrule
Silent, two proposals &90.03&1.105&0.846\\
Calibrated simple &87.54&1.081&0.853\\
Calibrated score LP &87.95&1.069&0.859\\
Pointer mixture &80.20&1.078&0.868\\
Silent with ranks$^*$ &57.42&0.856&0.692\\
Silent, fixed per prediction$^*$ &57.45&0.856&0.692\\
\midrule
Trusted maximum &38.53&0.697&0.856\\
\bottomrule
\end{tabular}
\end{table}

\begin{figure}[t]
\centering
\begin{tikzpicture}[x=0.053cm,y=0.49cm,font=\footnotesize]
\foreach \x in {0,20,40,60,80,100}{
 \draw[black!14] (\x,-0.7)--(\x,2.32);
 \node[below] at (\x,-0.77) {\x};
}
\foreach \y/\b/\l/\e/\m/\a/\bmid in {1.57/44/69/73/73.309/Vehicle/22,0/83/97/101/87.691/Animal/41.5}{
 \node[left] at (0,\y) {\a};
 \fill[deep] (0,\y-0.30) rectangle (\b,\y+0.30);
 \fill[rust!84] (\b,\y-0.30) rectangle (\l,\y+0.30);
 \fill[black!17,draw=black!55,line width=0.25pt] (\l,\y-0.30) rectangle (\e,\y+0.30);
 \node[white] at (\bmid,\y) {\b};
 \draw[black,line width=0.55pt] (\m,\y-0.52)--(\m,\y+0.51);
 \draw[black,line width=0.6pt] (\m-1,\y+0.51)--(\m+1,\y+0.51);
}
\node[white] at (56.5,1.57) {25};
\node[white] at (92.1,0) {14};
\node[right] at (73.6,1.57) {$+4$};
\node[right] at (101,0) {$+4$};
\node at (51,-2.15) {Worst-case errors (6,164 nominal consultations)};
\foreach \x/\col/\name in {-20/deep/Trusted maximum,36/rust!84/Omissions,77/black!17/Harmful hits}{
 \fill[\col] (\x,3) rectangle (\x+4,3.38);
 \node[right] at (\x+4,3.19) {\name};
}
\end{tikzpicture}
\caption{Withholding a match accounts for 39 of 47 additional errors. Both rules consult on the same images under nominal reporting. Black ticks mark the class limits.}
\label{fig:selection}
\end{figure}
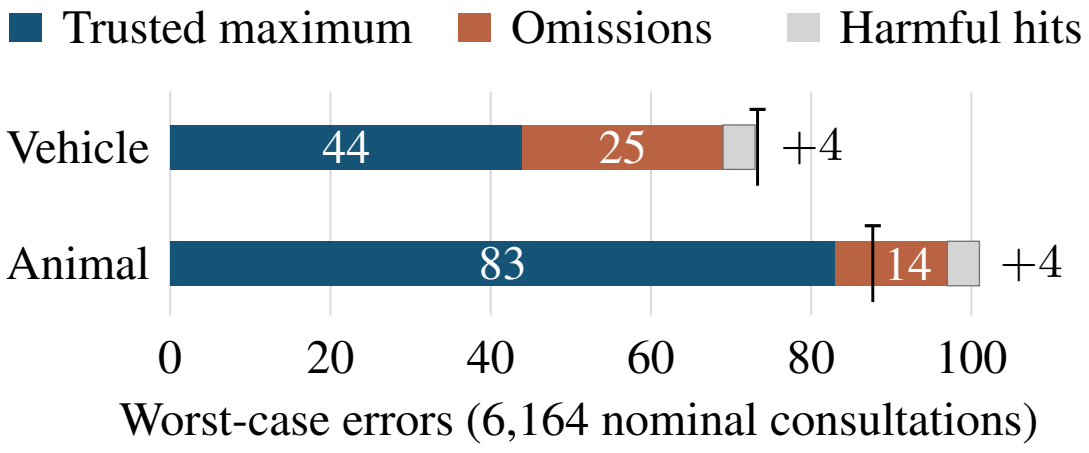

\paragraph{How omissions increase error.}
The simple pointer consults the panel unless the reported reference has label $G$ and scores at least 25 out of 50. The fixed rule applies the same test to the first reference. On 49.01\% of images, at least two scores reach 25 regardless of label.

At this cutoff the simple pointer and the trusted maximum consult on the same 6,164 images under nominal reporting. When the sender can choose a different reference or abstain, the error count rises from 44 to 73 for vehicles and from 83 to 101 for animals (Figure~\ref{fig:selection}). Four new errors in each class arise from harmful substitutions. The other 25 and 14 arise because the sender can withhold a match that would have corrected a panel error. Appendix~\ref{app:screened} repeats this comparison for the two screened policies with their fitted weights.

\paragraph{Why the comparison changed.}
Both fitted LPs meet the development constraints, yet each exceeds at least one empirical limit in Table~\ref{tab:eval}. The original calibrated silent rule uses $G$, the silent LP and the panel, and consults on $90.03\%$ of images. The pointer mixture has access to three rank cutoffs per prediction. It consults on $80.20\%$, compared with $80.54\%$ for the middle rank alone and $86.95\%$ if all ranks are removed. When the silent family also receives rank rules at the same allocations, its rate falls to $57.42\%$. The paired difference of 22.77 percentage points has an image bootstrap interval of $[21.95,23.58]$. Using one preselected coordinate per prediction across all ranks gives $57.45\%$. These comparisons motivated the nested analysis in Table~\ref{tab:nested}.

The separate pointer mixture's animal error minus the empirical limit has a paired 95\% interval of $[-0.079,0.017]$ percentage points. This resampling analysis keeps the fitted rule fixed. A uniformly chosen vote has error rates of $5.00\%$ and $4.68\%$. Against this benchmark the machine alone meets both empirical limits.

\subsection{Original design and estimates}\label{app:design}
\paragraph{Images, annotations and partitions.}
We matched the CIFAR-10 training labels in order to the clean labels in CIFAR-10N \citep{krizhevsky,cifarn}. For each image, we mapped each of three recorded ten-way responses to an animal (classes 2 through 7, zero based) or a vehicle before taking the binary majority. Computing the majority requires no knowledge of the true class. No training image was byte-identical to an earlier test or training image. A NumPy permutation with seed 2026121301 assigned consecutive blocks of images to fitting (5,000), development (5,000), calibration (24,000) and evaluation (16,000), keeping each image's votes together. We specified the panel before feature extraction and chose the score resolution on development data. We fixed the original candidates, ranks, allocations and comparisons before scoring the calibration or evaluation images. All analyses use existing judgments.

\paragraph{Prediction and evidence.}
We extracted 2,048 pooled activations from the frozen TorchVision ImageNet-1K V2 ResNet-50 without its classification layer. Starting from the same $32\times32$ pixels, we used bilinear resizing and ImageNet normalization for two views. The first is a $64\times64$ image and the second a central $224\times224$ crop after resizing to $232\times232$. We centered each representation at its own fitting-set mean and normalized each vector to unit length. With design matrix $F$ and ten-way one-hot targets $Y$, the ridge weights are $(F^\top F+I)^{-1}F^\top Y$. The class group of the largest first-view score defines $G$. The deviating sender also observes the second view's predicted group and a bin for softmax entropy computed after multiplying the first-view ridge scores by ten, with boundaries at $0.5,1,1.5$ nats. All 16 combinations occur. Only the deviating sender sees these two auxiliary signals.

The first 1,024 fitting images supply the labeled references. For normalized second-view embeddings $f,f_j$, the stored similarity is
$X_j=\lfloor50\max(0,\min(1,f^\top f_j))\rfloor$.
The verifier can inspect one stored value without access to the representations or the full search result. A report names an index or abstains. Under nominal reporting the sender selects the first maximizer of $X$ using only the scores. The simple pointer skips consultation if the reference label matches $G$ and $X_j\ge25$, consulting the panel otherwise. An evaluation image has 5.965 scores of at least 25 on average, and 37.87\% have none. We assume access to this stored vector. The experiment does not measure the cost of constructing it or how showing a reference might change a human judgment.

\paragraph{Optimization before calibration.}
For each prediction $G$, the silent LP optimizes over all rules that inspect a single coordinate. It maximizes empirical skips subject to two signed class constraints at $0.001$. Setting the skip probability to zero for unobserved coordinate values leaves 47,499 variables. An independent dual check assigns error prices of 16.8 for vehicles and 11.7 for animals. For each prediction and coordinate, the dual objective sums over scores the positive part of the possible skip count minus the priced change in error count. Maximizing over coordinates gives 1816.9 and 2755.6 for the two predictions. Adding $0.001(16.8\cdot2027+11.7\cdot2973)$ yields 4641.3377 skips on 5,000 development images, matching the primal optimum for that sample.

The score LP allows skips only on matching reports and fits one nondecreasing curve per prediction, shared across matching indices. Successive differences of the skip probabilities give nonnegative mixture weights on strict cutoffs $-1,\ldots,50$ for each $G$. Abstention always leads to consultation. On any disagreement the same report maximizes error at all thresholds, either the highest matching score or abstention. This makes the empirical LP exact within this family. For $G=0$ the optimal thresholds are 23 and 27 with weights $0.9865,0.0135$. For $G=1$ they are 23 and 25 with weights $0.009,0.991$. This calculation does not establish optimality of the monotone family or of nominally reporting the first maximum among arbitrary rules.

\paragraph{Calibration.}
In each class we allocate failure probability $0.0015$ to each of four fixed policies (machine, silent LP, simple pointer and score LP) and $0.002,0.015,0.002$ to the three ranks, respectively. The first rank has $k=0$. For the other two we take the largest $k$ satisfying $\PP\{\mathrm{Bin}(n_s,b)\le k\}\le\alpha$ at $b=0.001,0.002$, using the corresponding allocations $\alpha$. The total is $2(4\cdot0.0015+0.002+0.015+0.002)=0.05$. In class order, the signed upper bounds for the four policies are $(0.026062,0.027249)$, $(0.009320,0.007537)$, $(0.004934,0.004272)$ and $(0.004320,0.004883)$, rounded only for display. The original calibrated silent baseline mixes the machine, silent LP and panel. Each single-proposal baseline mixes that proposal with the panel using the same simultaneous bounds.

\begin{table}[ht]
\centering
\caption{Calibration of the pointer mixture on Image~1. For each rule applied alone at its prediction, we give the nominal skips and the maximum harmful skips on evaluation. A skip can add errors only in class $1-G$.}\label{tab:gates}
\small
\begin{tabular}{rrrrrrrr}
\toprule
$G$ & $n_{1-G}$ & $k$ & Strict cutoff & Upper bound & Weight & Nominal skips & Harmful skips\\
\midrule
0 &14,262&0 &37&0.00043565&0&269&0\\
0 &14,262&6 &31&0.00097529&0.97346331&1,788&6\\
0 &14,262&13&28&0.00190660&0.02653669&3,132&11\\
1 &9,738&0 &34&0.00063798&0&614&0\\
1 &9,738&3 &31&0.00097389&0.97199646&1,325&1\\
1 &9,738&7 &29&0.00190614&0.02800354&2,044&1\\
\bottomrule
\end{tabular}
\end{table}

The calibrated LP assigns zero weight to all four fixed policies, so restricting the mixture to ranks gives the same value. Ties matter at the final cutoff of 29, where three calibration scores equal the cutoff and only six exceed it. The selected mixture saturates both excess bounds at $0.001$ to numerical precision. We maximize nominal skips on calibration data subject to these bounds. This objective gives no guarantee on the consultation rate for new images. The evaluation script checks the fixed calibration plan and computes the minimum, maximum and nominal skip probabilities by enumerating all 1,025 reports. A separate implementation reconstructs the fit and calibration from the frozen features and checks the LP duals.

\paragraph{Evaluation and uncertainty.}
The panel makes 67 errors on 6,309 vehicles and 78 on 9,691 animals. The pointer mixture in Table~\ref{tab:gates} has expected worst-case error counts of 68 and 84.133, compared with 69.722 and 81.974 for the original silent mixture. The expected numbers of panel consultations are 12,831.20 and 14,404.18, respectively, equivalent to 38,493.60 and 43,212.53 individual votes. The pointer mixture reduces the consultation rate by 9.83 percentage points relative to this two-proposal silent baseline (paired 95\% interval $[9.24,10.45]$) and by 19.74 points relative to the fixed coordinate ($[19.14,20.36]$). The simple pointer and the trusted maximum each yield 6,164 nominal consultations, although certifying the first maximum requires more than one score inspection.

The 95\% percentile intervals use 2,000 stratified image resamples shared across policies (seed 2026121302). Holding the class counts fixed, we recompute the nominal consultation rate and paired error changes, integrating private randomness. Because the sender sees $G$, we can compute each fixed policy's extrema per image before resampling. For the pointer mixture, the intervals for class error minus the limit are $[-0.100,-0.052]$ and $[-0.079,0.017]$ percentage points for vehicles and animals, respectively. These descriptive intervals condition on development and calibration and make no adjustment for multiple comparisons, dependence among annotations or distribution shift.

\subsection{How much do the candidate rules matter?}\label{app:matched}
We designed the remaining CIFAR-10N comparisons after the original evaluation, retaining the original policies and estimates.

\paragraph{Restricting the original mixture.}
With only the fixed proposals, the LP assigns weights $0.099914$ and $0.117380$ to the simple pointer and fitted score rule and otherwise consults the panel. With only the middle rank for each prediction, both strict cutoffs equal 31. These rules skip 3,113 nominal consultations. Under worst-case reporting they make seven more errors than the panel (one vehicle and six animals). Relative to nominal reporting at the same cutoffs, they make nine more errors. Substituting a higher matching score accounts for two of these and withholding a correction accounts for seven. Both restrictions use the original evaluation images and calibration plan.

Could reallocating failure probability close the gap for the original silent family? We retain the two proposals $G$ and the silent LP, with unused probability assigned to $H$, and grant each of the four signed bounds the entire $\alpha=0.05$. The resulting optimistic endpoints are $(0.02405033,0.02569332)$ for $G$ and $(0.00780074,0.00640434)$ for the silent LP. As $\alpha$ increases the betting threshold $1/\alpha$ decreases, so the endpoint cannot increase. These constraints therefore relax \emph{every} split of $0.05$ among the four bounds. Let $a_j$ be the empirical evaluation skip rate of proposal $j$ and $U^+_{sj}$ its optimistic bound. All four endpoints are strictly positive. Even optimizing directly on evaluation, any mixture satisfying the original calibration inequalities must obey
\[
 1-\sum_j w_j a_j \ \ge\ 1-\eps\min_s\max_j\frac{a_j}{U^+_{sj}}
 \ =\ 0.88083670\quad\text{(rounded)}.
\]
The relaxed LP attains the bound by using the silent LP with weight $0.128193$. This comparison concerns the stated proposals, bounds and observed sample only. The accompanying \texttt{replay.py} reproduces the primary estimates and these diagnostics from aggregate histograms, without image features.

\paragraph{Giving silent policies the same choice of ranks.}
Given prediction $b$, the silent verifier privately selects one of three coordinates $i_{b0},i_{b1},i_{b2}$ labeled $b$ before its single inspection. To choose the coordinates on development data, we find for each candidate and $j\in\{0,1,2\}$ the smallest integer cutoff in $\{-1,\ldots,50\}$ allowing at most $\lfloor 0.001j\,n^{\rm dev}_{1-b}\rfloor$ harmful skips, those with $G=b$ and $H=S=1-b$. For each $j$ we select the coordinate yielding the most development skips at its cutoff, breaking ties by index. Calibration replaces the development cutoffs with thresholds at the same three ranks as the pointer. A second comparison uses $i_{b1}$ across all three ranks.

Both families include four fixed proposals and a panel fallback. Two proposals, the machine and the silent LP, are common to both. The others apply the cutoff of 25 or a monotone mixture of cutoffs to the reported matching score for the pointer and to $X_{i_{b1}}$ for the silent rule. On development data both monotone proposals count harmful skips without credit for helpful skips. On calibration data the paired bounds for the fixed proposals credit guaranteed corrections. For the ranks we bound only harmful skips as in Section~\ref{sec:cal}. Each family maximizes nominal skips under~\eqref{eq:safe} with its original $0.05$ allocation. We also halve all allocations to keep the total across both families at $0.05$.

\paragraph{Why a single reference can suffice.}
Only the preselected reference can cause a harmful skip under the silent rule, so calibration permits lower cutoffs. On the original split the middle rank for $G=0$ checks coordinate 503 and skips above 11. For $G=1$ it checks coordinate 757 and skips above 4 (zero-based indices). Five and two harmful calibration scores exceed the respective cutoffs. With the pointer, six and three harmful maxima exceed the common cutoff of 31. A silent rule can also correct panel errors without relying on the sender to disclose a match.

Together the two middle silent rules avoid $3,468+3,258=6,726$ consultations on evaluation, correcting 24 panel errors and introducing none. The remaining errors comprise 54 vehicles and 67 animals. The middle pointer rules avoid 3,113 nominal consultations but can add seven errors relative to the panel. With all ranks and proposals available, the consultation rates are $57.42\%$ for the silent policy and $80.20\%$ for the pointer policy. The difference of $22.77$ percentage points uses unrounded rates. Its percentile interval uses 2,000 paired resamples of images within each class (seed 2026121302).

\paragraph{Changing the error tolerance.}
Relaxing the tolerance makes the fixed proposals sufficient at both additional values of $\eps$. We vary only the right-hand side of the two risk constraints in~\eqref{eq:safe}, keeping the score functions, six ranks, cutoffs and upper bounds fixed. At $\eps=0.005$ the pointer family consults on $36.93\%$ of images, with vehicle and animal errors of $1.149\%$ and $1.076\%$. The weights on the original silent LP, simple pointer and score LP are $0.1041$, $0.2605$ and $0.6355$. At $\eps=0.010$ the consultation rate falls to $6.76\%$ and the errors are $1.511\%$ and $1.258\%$. The mixture then ignores the report, assigning $0.9594$ to the silent LP and $0.0406$ to the machine.

Proposition~\ref{thm:learn} concerns the cost of approaching the optimum over all policies. For a single rank with $k=0$, the bound in~\eqref{eq:rank} is $1-\alpha^{1/n_s}$. To use that rule at full weight with tolerance $\eps$ requires $n_s\ge\lceil\ln\alpha/\ln(1-\eps)\rceil$. At $\alpha=0.015$ this requires 4,198 observations of the affected class for $\eps=0.001$, 838 for $0.005$ and 418 for $0.010$. These counts apply to one rank rule. We chose 24,000 calibration images for the full comparison.

\subsection{Annotation batches and repeated splits}\label{app:batch}
The file \texttt{side\_info\_cifar10N.csv} groups the images into 5,000 batches of ten. In the original partition, calibration and evaluation share 4,895 batches and 747 worker identifiers. Of 16,000 evaluation images, 15,972 belong to a batch that also contains a calibration image. This overlap identifies shared sources of labels but does not measure correlation between losses.

We compare five permutations of the images with five permutations of the 5,000 batches, using PCG64 seeds 2026121301 through 2026121305 in both cases. The first image split is the original one. For each batch permutation we use 500 batches for fitting, 500 for development, 2,400 for calibration and 1,600 for evaluation. Images retain their order within each batch. We recompute the centering, low-resolution ridge classifier, reference bank, development rules and calibration for each partition from the same frozen features. We omit the two auxiliary signals in these calculations since $G$ is already visible. The splits reuse images and cannot be treated as independent replications.

Splitting by batch separates batches across folds but leaves possible dependence within each fold. As a sensitivity check, we retain one uniformly sampled image per calibration batch (2,400 images) and evaluate on all 16,000 evaluation images. The sampling seed is the split seed plus 10,000. Under i.i.d.\ batches the selected images are i.i.d.\ from the law of a uniform image in a random batch, even if judgments within a batch are dependent. Repeated workers can still compromise this assumption.

\begin{table}[ht]
\centering
\caption{CIFAR-10N consultation rates (\%) over five overlapping splits per row. Entries are medians [minimum, maximum]. The final column gives paired differences in percentage points, computed within splits. Each family has failure budget $\delta$. The last row uses one calibration image per batch. All comparisons are retrospective.}\label{tab:splits}
\small\setlength{\tabcolsep}{5pt}
\begin{tabular}{lrrccc}
\toprule
Split unit & Cal.\ images & $\delta$ & Pointer & Silent & Pointer minus silent\\
\midrule
Image & 24,000 & 0.050 & 78.68 [56.95, 81.92] & 55.28 [48.47, 61.64] & 22.77 [1.67, 30.96]\\
Batch & 24,000 & 0.050 & 78.17 [72.77, 79.64] & 57.72 [56.89, 62.84] & 19.55 [9.93, 21.93]\\
Image & 24,000 & 0.025 & 81.08 [57.91, 83.55] & 56.66 [47.74, 63.13] & 26.63 [$-0.10$, 30.64]\\
Batch & 24,000 & 0.025 & 79.42 [73.56, 82.22] & 60.23 [57.38, 66.34] & 18.19 [10.84, 21.78]\\
Batch & 2,400 & 0.050 & 93.05 [92.62, 95.04] & 90.55 [87.46, 93.71] & 2.96 [$-0.66$, 6.97]\\
\bottomrule
\end{tabular}
\end{table}

With 24,000 calibration images and $\delta=0.05$ per family, the silent rule consulted less often on all ten partitions (Table~\ref{tab:splits}). Both policies met both empirical limits on every split in the table. Restricting the silent rule to one common coordinate per prediction gave median consultation rates of $55.99\%$ for image splits and $62.13\%$ for batch splits.

On the first batch split, the pointer and silent consultation rates were $72.77\%$ and $62.84\%$, respectively. Resampling 1,600 whole evaluation batches in pairs across policies 2,000 times gave an interval of $[9.01,10.86]$ percentage points for the difference. Each batch split still shared between 535 and 550 worker identifiers across calibration and evaluation. With only one calibration image per batch, consultation rates typically exceeded $90\%$ for both policies and the difference changed sign across splits.

\paragraph{Adding the option to use a message.}
An unrestricted verifier can always ignore a message. Comparing two restricted policy families therefore cannot identify the population value of communication. To isolate the effect of adding a message, we retained all silent candidates and added the pointer candidates from the two half-budget fits without changing component bounds. Removing duplicate bounds for the machine and silent LP without reallocating their shares leaves a failure budget of $0.047$. The verifier chooses a branch privately and inspects at most one coordinate. All branches that use a report share the same nominal encoder.

On the original image split, both programs yield a consultation rate of $56.66\%$. Among optimal mixtures, even maximizing the number of calibration skips attributable to a report gives zero. On the first batch split the extra options reduce the rate from $62.72\%$ to $59.37\%$. We then extended this diagnostic to the remaining eight partitions. Only the third image split also showed a reduction, from $58.01\%$ to $48.55\%$. In both cases the optimizer used the report only when $G=1$. All ten combined policies met both empirical limits. The separate-family results motivated this comparison, and the uncertainty calculations do not account for the choice to conduct it (Table~\ref{tab:unscreened-nested}).

\begin{table}[ht]
\centering
\caption{Unscreened nested nominal consultation rates (\%) on CIFAR-10N (16,000 evaluation images per split, $\eps=0.001$, combined budget $\delta=0.047$ from deduplicating two shared fixed rules without reallocation). Image split~1 is the original partition.}\label{tab:unscreened-nested}
\small
\begin{tabular}{crrrr}
\toprule
&\multicolumn{2}{c}{Split by image}&\multicolumn{2}{c}{Split by batch}\\
\cmidrule(lr){2-3}\cmidrule(lr){4-5}
Split & Silent & Combined & Silent & Combined\\
\midrule
1 &56.66&56.66&62.72&\textbf{59.37}\\
2 &53.78&53.78&57.38&57.38\\
3 &58.01&\textbf{48.55}&60.23&60.23\\
4 &47.74&47.74&66.34&66.34\\
5 &63.13&63.13&60.17&60.17\\
\bottomrule
\end{tabular}
\end{table}

\paragraph{Equal calibration sizes.}
To separate the effect of sample size from the choice of sampling unit, we keep the five batch splits, fitted rules and evaluation images fixed. For each split we draw 2,400 of its 24,000 calibration images in three ways. The first samples one per batch. The second samples individual images without replacement. The third samples 240 entire batches without replacement. We use the split seed plus 10,000, 20,000 and 30,000, respectively. All choices are retrospective. The table reports percentage points and uses unrounded rates for differences.

\begin{center}
\small
\begin{tabular}{lrrr}
\toprule
Calibration draw & Pointer minus silent & Nested gains & Largest gain\\
& median [min, max] & out of five & in nested comparison\\
\midrule
One per batch & $2.96\ [-0.66,6.97]$ & 2 & 0.59\\
Individual images & $3.14\ [0.91,4.24]$ & 1 & 0.70\\
Whole batches & $3.15\ [-0.15,9.28]$ & 2 & 2.40\\
\bottomrule
\end{tabular}
\end{center}
The separate fits use $0.05$ per family and the nested comparison uses the same combined allocation of $0.047$ as above. The median reduction from adding pointers is zero for each draw type. Both separate policies and the combined policy met the empirical class limits in all 15 comparisons. The small number of overlapping splits does not support an estimate of the effect of within-batch dependence.

Joining two batches whenever they share any of the three worker identifiers gives one connected component containing all 5,000 batches and 747 workers. No nontrivial split can both preserve all batches and exclude all worker overlap. Appendix~\ref{app:group} gives a calibration method for independent batches, which the observed grouping alone cannot justify.

\paragraph{Alternative nominal reports.}
The only two unscreened splits that benefit from a report use it when $G=1$. Would reporting the best match among animal references help? The nominal sender can do this without observing $G$ because reference labels are public. We first change the nominal report alone, retaining the original policy and the full set of possible deviations. On Batch~1 the saving rises from $3.35$ to $3.38$ percentage points, and on Image~3 from $9.47$ to $9.53$. Refitting with this report again gives a saving on just these two splits. Refitting with the best vehicle match gives none. All combined policies meet both empirical limits (\texttt{nominal\_x\_ablation.py}).

\paragraph{Which policies use the pointer?}
A zero gain could reflect a tie between solutions that use the pointer and others that ignore it. On each of the eight splits with zero gain, the largest fraction of calibration items on which any optimum skips by using the report was zero to solver precision (Table~\ref{tab:split-audit}). The file \texttt{split\_audit.json} contains the component bounds, ties at each cutoff, weights and evaluation counts for both the silent and combined fits. The code in \texttt{export\_split\_audit.py} reconstructs these summaries from aggregate counts.

\begin{table}[ht]
\centering
\caption{Unscreened combined policies in Table~\ref{tab:unscreened-nested}. Entries separated by a slash refer to vehicles and animals in that order. Panel errors are counts. Policy errors are expected counts under worst-case reporting. We show the largest class excess relative to the panel in percentage points. The last column gives the maximum fraction of calibration images skipped via a report among all optimal mixtures.}\label{tab:split-audit}
\small\setlength{\tabcolsep}{5pt}
\begin{tabular}{lrrrrrr}
\toprule
Split & $n_0/n_1$ & Panel & Policy & Risk (\%) & Max excess & Via report\\
\midrule
Image 1 & 6,309/9,691 & 67/78 & 54.09/66.98 & 0.857/0.691 & $-0.114$ & 0\\
Batch 1 & 6,371/9,629 & 57/82 & 51.16/86.76 & 0.803/0.901 & $+0.049$ & 0.197\\
Image 2 & 6,310/9,690 & 55/79 & 50.34/67.51 & 0.798/0.697 & $-0.074$ & 0\\
Batch 2 & 6,394/9,606 & 59/84 & 52.51/71.96 & 0.821/0.749 & $-0.101$ & 0\\
Image 3 & 6,312/9,688 & 48/77 & 46.43/78.26 & 0.736/0.808 & $+0.013$ & 0.308\\
Batch 3 & 6,410/9,590 & 63/74 & 52.42/69.55 & 0.818/0.725 & $-0.046$ & 0\\
Image 4 & 6,379/9,621 & 68/71 & 59.10/62.62 & 0.927/0.651 & $-0.087$ & 0\\
Batch 4 & 6,356/9,644 & 60/73 & 56.34/67.63 & 0.886/0.701 & $-0.056$ & 0\\
Image 5 & 6,323/9,677 & 58/79 & 47.49/74.02 & 0.751/0.765 & $-0.051$ & 0\\
Batch 5 & 6,336/9,664 & 58/84 & 51.36/73.69 & 0.811/0.762 & $-0.105$ & 0\\
\bottomrule
\end{tabular}
\end{table}

\subsection{Which references may the sender report?}\label{app:screened}
The silent verifier can choose its references on development data. We give the pointer verifier the same opportunity. For prediction $b$ we rank the references labeled $b$ by how many consultations they avoid on development, allowing at most $\lfloor0.001\,n^{\rm dev}_{1-b}\rfloor$ harmful skips per reference. Ties go to the smaller index. The set $S_b$ contains the first $m$ in this order, or all available references if there are fewer than $m$. Thus $m=1024$ uses the full bank across both labels.

For $m=1$, the verifier reads the single reference in $S_G$ without a report. For larger banks, the nominal sender reports the first maximizer of $X_j$ over $S_0\cup S_1$ in the original index order. This choice uses no knowledge of $G$. The verifier skips if the report $j$ belongs to $S_G$ and $X_j>\tau_G$. The deviating sender sees $G$ and can name any reference or abstain. Rejected reports lead to consultation.

\begin{table}[ht]
\centering
\caption{Consultation rates (\%) for the middle rank alone on the ten CIFAR-10N splits ($\alpha=0.015$ per class, $\eps=0.001$). We give the median [minimum, maximum] and Image~1 for selective reporting. The three controls show medians. The last columns count splits meeting both empirical limits and those improving over $m=1$.}\label{tab:ucurve}
\small\setlength{\tabcolsep}{4pt}
\begin{tabular}{rccccccrr}
\toprule
$m$ & Adv.\ med.\ [min, max] & Split~1 & Tr.-ord & Tr.-pair0 & Ctrl-1024 & Safe & Beat $m{=}1$\\
\midrule
1 & 58.77 [48.59, 68.36] & 57.96 & 58.77 & 26.37 & 99.81 & 10/10 & 0/10\\
2 & 54.24 [45.78, 62.60] & 54.01 & 54.24 & 21.33 & 99.55 & 9/10 & 8/10\\
4 & 51.22 [44.14, 56.99] & 50.43 & 51.22 & 19.46 & 99.03 & 9/10 & 9/10\\
8 & 47.91 [39.43, 53.49] & 47.74 & 47.91 & 18.10 & 98.08 & 9/10 & 10/10\\
16 & 43.88 [39.24, 51.32] & 41.47 & 43.88 & 16.00 & 95.95 & 10/10 & 10/10\\
32 & 42.66 [33.41, 52.54] & 33.41 & 42.66 & 14.52 & 92.44 & 10/10 & 10/10\\
64 & 38.59 [31.83, 50.78] & 38.33 & 38.59 & 13.64 & 84.36 & 10/10 & 10/10\\
128 & 36.31 [31.02, 47.51] & 47.51 & 36.31 & 12.65 & 70.68 & 10/10 & 10/10\\
256 & 35.06 [31.07, 59.65] & 39.32 & 35.06 & 9.99 & 50.69 & 10/10 & 10/10\\
1024 & 79.74 [57.28, 85.16] & 80.54 & 74.89 & 8.22 & 79.74 & 10/10 & 0/10\\
\bottomrule
\end{tabular}
\end{table}

\paragraph{Choosing a bank.}
For the single rank in Table~\ref{tab:ucurve}, median consultations fall from $58.77\%$ at $m=1$ to $35.06\%$ at $m=256$, then rise to $79.74\%$ with the full bank. On Image~2 the vehicle excess reaches $0.143$ percentage points at $m=2,4$. On Batch~5 the animal excess reaches $0.103$ points at $m=8$. All other entries meet both empirical limits. The choice of nominal report matters. At $m=32$, asking for the best match in the full bank and rejecting it whenever it lies outside $S_G$ raises median consultations from $42.66\%$ to $92.44\%$ (Ctrl-1024).

\paragraph{How much does recalibration cost?}
We keep the ranks, confidence allocations and nominal encoder fixed. In one calibration the verifier must tolerate any report. In the other it can trust the nominal report (Tr.-ord). Both calibrations count harmful skips without crediting corrections. For the full bank, allowing selection raises the consultation rate by a median of $5.04$ percentage points across the ten paired differences. On Image~1 the trusted cutoffs $(30,29)$ rise to $(31,31)$. Consultations increase from $73.225\%$ to $80.544\%$, a difference of $7.32$ percentage points. A separate diagnostic (Tr.-pair0) trusts the report and maximizes calibration skips subject to nonpositive empirical excess in each class. It credits corrections and omits the confidence adjustment. With the full bank this gives a median of $8.22\%$, but only seven splits meet both empirical limits.

\paragraph{Selecting a bank on development data.}
To choose one size $m^*$, we divide the 5,000 development images into five consecutive folds, preserving batches in batch splits. For each held-out fold we rank references on the other four. We pool the held-out scores and choose the size giving the most nominal skips at the development harm limits, breaking ties in favor of smaller banks. Candidates are $1,4,8,16,32,64,128,256,1024$. We then rank the references on all development images and calibrate the selected bank once with the original four proposals and three ranks per prediction. The two score-based proposals use the selected bank. The matched silent family in Table~\ref{tab:screened-splits} may choose different coordinates for different ranks, unlike the single $m=1$ check in Table~\ref{tab:ucurve}.

\paragraph{Letting the verifier choose.}
In the nested comparison the sender reports one index for each of $m=8,16,32,64$. The tuple needs $4+5+6+7=22$ bits under nominal reporting. For each bank the sender can also withhold a match by naming a reference of the other label. The verifier privately draws a bank after receiving the tuple, with $m=1$ as a silent option. The probability $p_m$ of drawing each bank is common to both predictions. Conditional on selecting bank $m$ with $p_m>0$ and observing $G=b$, the verifier uses rank $j$ with probability $\omega_{m,b,j}/p_m$, where $\sum_j\omega_{m,b,j}\le p_m$. It reads at most one score. The remaining branches use the machine, the silent LP or the panel. Allocating $0.001$ to each of the four fixed class bounds and $(0.0003,0.0040,0.0003)$ to the ranks for each bank and prediction gives total failure budget $0.05$. The silent comparator retains only the $m=1$ bank and fixed branches with the same bounds.

Both screened policies meet both empirical limits on each split. The median paired saving is $17.77$ percentage points for the selected bank against matched silence and $20.84$ for the nested mixture against its silent comparator. All designs in this subsection are retrospective. Screening and calibration use separate folds, but workers recur across folds and the ten splits reuse images.

\begin{table}[ht]
\centering
\caption{CIFAR-10N screened policies ($\delta=0.05$, $\eps=0.001$). Ex.\ gives the larger class excess in percentage points. The final column is the minimum fraction of calibration images skipped using a report among optimal nested mixtures. All other rates are consultation percentages.}\label{tab:screened-splits}
\scriptsize\setlength{\tabcolsep}{4pt}
\begin{tabular}{lrrrrrrrrr}
\toprule
Split & Matched sil. & Unscr. & $m^*$ & Dev-$m^*$ & Ex. & Nest.\ sil. & Nest.\ comb. & Ex. & Via report\\
\midrule
Image 1 & 57.42 & 80.20 & 256 & 38.98 & $+0.066$ & 59.19 & 39.31 & $+0.051$ & 0.609\\
Batch 1 & 62.84 & 72.77 & 256 & 31.76 & $+0.063$ & 67.09 & 48.05 & $+0.031$ & 0.518\\
Image 2 & 50.96 & 81.92 & 256 & 46.01 & $+0.033$ & 56.07 & 37.11 & $+0.048$ & 0.632\\
Batch 2 & 56.99 & 74.16 & 256 & 39.90 & $+0.063$ & 68.11 & 39.49 & $+0.036$ & 0.607\\
Image 3 & 55.28 & 56.95 & 256 & 33.85 & $+0.032$ & 62.87 & 34.60 & $+0.033$ & 0.651\\
Batch 3 & 56.89 & 78.47 & 256 & 31.62 & $+0.062$ & 63.68 & 41.64 & $+0.054$ & 0.585\\
Image 4 & 48.47 & 78.68 & 32 & 40.83 & $+0.064$ & 48.40 & 32.90 & $+0.063$ & 0.668\\
Batch 4 & 58.63 & 78.17 & 64 & 45.00 & $+0.043$ & 70.24 & 48.87 & $+0.035$ & 0.514\\
Image 5 & 61.64 & 77.23 & 256 & 34.11 & $+0.063$ & 66.47 & 43.72 & $+0.028$ & 0.564\\
Batch 5 & 57.72 & 79.64 & 128 & 43.26 & $+0.043$ & 66.86 & 46.54 & $+0.032$ & 0.539\\
\midrule
Median & 57.21 & 78.32 & --- & \textbf{39.44} & $+0.063$ & 65.07 & \textbf{40.57} & $+0.035$ & 0.596\\
\bottomrule
\end{tabular}
\end{table}

\paragraph{Where do the extra errors come from?}
We hold each screened policy fixed and sum its two classwise worst-case error counts on the 16,000 evaluation images. As in~\eqref{eq:cap}, the maximizing report rule can differ by class. A single sender need not attain both maxima at once. Let $d_i^0$ denote the nominal skip probability on image $i$ and $d_i^-,d_i^+$ its minimum and maximum over reports. The increase over the nominal expected count is $L+T$, where
\[
 L=\sum_{i:G_i=S_i\ne H_i}(d_i^0-d_i^-),\qquad
 T=\sum_{i:H_i=S_i\ne G_i}(d_i^+-d_i^0).
\]
The first term counts corrections lost when a sender withholds a helpful match. The second counts errors added by substituting a harmful match. A matching reference of maximal score attains every upper extreme for a given bank, and a rejected report attains every lower extreme. In the nested comparison, the sender can choose all four components of the tuple this way without knowing which bank the verifier will inspect. Hence we can average the rank contributions using the fitted weights.

For both screened policies, $L/(L+T)$ is at least $96\%$ on every split. On Image~1, the selected bank loses $40.39$ expected corrections with no added substitutions. On Batch~4, it loses $24.12$ and adds one substitution error. Only one of the twenty fits uses a proposal other than ranks. On Batch~3 the selected bank assigns the score LP weight $0.00054$ (rounded). For that component we use zero as a lower bound on $L$ and count all harmful skips under the worst report as an upper bound on $T$. Even with this allowance the share from omissions exceeds $99\%$ on that split. The script \texttt{cifar\_audit.py} evaluates these quantities from the histograms and weights in \texttt{screened\_pointer.json}.

\section{Retrospective CIFAR-10H comparisons}\label{app:old}
In this four-bit example the sender can usefully choose when to hide the mark if it knows $G$. Revealing $G$ raises the simple pointer's worst errors from $0.748\%$ to $0.987\%$ for vehicles and from $0.415\%$ to $0.622\%$ for animals. The empirical limits are $0.848\%$ and $0.515\%$ and nominal consultations remain at $11.50\%$. With calibration, the pointer mixture consults on $91.66\%$ of images when $G$ is visible and $84.61\%$ with only the record visible.

\paragraph{Which predictions enter the experiment?}
The two public prediction files give different binary labels for 182 images despite identical human votes. We use CIFAR-10H vote counts \citep{cifar} and the ten probabilities in \texttt{resnet-110.csv} distributed by \citet{kerrigan} to compute the prediction, mark, entropy and second-ranked class. After subtracting one from the class labels in \texttt{human\_model\_truth\_cifar10h.csv}, we verified agreement on every label and all ten vote counts. The counts also agree with \texttt{cifar10h-counts.npy}. The predicted probabilities differ on all 10,000 images and the most likely classes differ on 1,021.

As in the reference experiment, classes 2 through 7 (zero based) are animals. The group of the most probable class determines $G$, and the fraction of votes for animals gives the probability of $H=1$. When the maximum probability reaches $0.95$, a mark appears uniformly at one of four locations. We integrate over votes and locations analytically. The verifier observes the prediction and may inspect one bit, without direct access to model confidence.

\paragraph{Fits and baselines.}
The first 5,000 images of a permutation with seed 20261213 form the fitting set, leaving 1,973 vehicles and 3,027 animals for evaluation. The $0.95$ cutoff marks 4,425 evaluation images with \texttt{resnet-110.csv} and would mark 3,882 with the other file. Direct reports are a blank or one of four indices. The simple pointer inspects the named index, defaulting to the first for a blank report. It uses $G$ on a hit and follows $H$ on a miss. A fixed check always inspects the first position. A trusted bit reveals whether the maximum reaches $0.95$ and cannot be withheld. The signal $Z_A$ combines the entropy interval of the ten probabilities (cuts at $0.01,0.1,0.5$ nats) and the binary group of the second-ranked class. We also fit policies for $Z=G$ and $Z=(G,Z_A)$.

\begin{table}[ht]
\centering
\caption{CIFAR-10H nominal consultation rates and worst-case class errors (\%). Row labels indicate the sender's information in addition to the record. All fits use 5,000 images, $K=1$ and $\eps=0.001$. Empirical limits are $0.84827\%$ for vehicles and $0.51509\%$ for animals.}\label{tab:old}
\small\setlength{\tabcolsep}{6pt}
\begin{tabular}{lrrrrrr}
\toprule
 & \multicolumn{3}{c}{No reversal} & \multicolumn{3}{c}{Either output allowed}\\
\cmidrule(lr){2-4}\cmidrule(lr){5-7}
Policy & Consultations & Vehicle & Animal & Consultations & Vehicle & Animal\\
\midrule
Human &100.000&0.74827&0.41509&100.000&0.74827&0.41509\\
Machine &0.000&1.11505&1.02412&0.000&1.11505&1.02412\\
Fixed &77.875&0.67600&0.40986&77.875&0.67600&0.40986\\
Pointer, $X$ only &11.500&0.74827&0.41509&11.500&0.74827&0.41509\\
Pointer, $G$ &11.500&0.98675&0.62170&11.500&0.98675&0.62170\\
Trusted bit &11.500&0.45917&0.39418&11.500&0.45917&0.39418\\
\midrule
Silent LP &56.686&0.85738&0.52168&56.686&0.85738&0.52168\\
Direct, $X$ only &9.028&0.85774&0.52529&9.028&0.85083&0.52529\\
Direct, $Z_A$ &14.684&0.87726&0.54195&14.684&0.87726&0.53085\\
Direct, $G$ &28.876&0.88673&0.53936&28.784&0.88674&0.53934\\
Direct, $(G,Z_A)$ &28.876&0.88673&0.53936&28.811&0.88828&0.53936\\
\bottomrule
\end{tabular}
\end{table}

Every fitted LP solution reported in Table~\ref{tab:old} exceeds both empirical limits. Within each class, record and signal we first average over hidden judgments and then maximize over reports. For the original direct LP allowing either output with $X$ alone, both pointwise intervals for error minus the limit include zero. They are $[-0.095,0.122]$ and $[-0.049,0.161]$ percentage points from 1,000 stratified resamples (seed 20261214), recomputing the worst report each time.

We report the first optimum returned by SciPy's \texttt{linprog} with \texttt{method=highs}, primal and dual tolerances of $10^{-9}$ and no secondary objective. The file \texttt{paired\_h.json} stores the probabilities of outputting one and of consulting, indexed by report, record, prediction and answer.

\paragraph{Sensitivity to LP ties.}
With $X$ alone and no reversal, the choice among development optima affects whether the direct rule meets the vehicle limit. Holding the development objective at its minimum, we vary the solution across the resulting face of the LP in Proposition~\ref{thm:sparse}(1). The evaluation consultation rate stays at $9.02763\%$, but vehicle error ranges from $0.84810\%$ to $0.85774\%$, straddling its $0.84827\%$ limit. Animal error stays at $0.52529\%$, above its $0.51509\%$ limit.

For the lower endpoint in each class, we minimize the sum of auxiliary variables that bound the report losses at each record. For the upper endpoint, we maximize the linear objective for each fixed deterministic report map over the same face and take the largest value. Simultaneous permutations of actual and reported positions preserve both empirical laws, reducing the $5^5=3,125$ maps to 175 representatives. The largest numerical constraint residual was below $1.5\cdot10^{-14}$. As a check, we optimized 40 random linear objectives drawn independently of the evaluation data, obtaining solutions within these ranges. We use evaluation labels only to describe this set of solutions. The policy in Table~\ref{tab:old} was fixed independently of the endpoint calculations.

\paragraph{Recalibration.}
After recalibration, the pointer reduces the consultation rate by 2.50 percentage points relative to the silent LP and 8.34 relative to unconditional consultation (Table~\ref{tab:recal}). We refit under no reversal on the first 2,000 training indices and calibrate on the next 3,000 (1,200 vehicles and 1,800 animals), allocating $0.005$ to each of two class bounds on five proposals. We integrate over all four mark locations per image, maximizing over reports at each location before averaging. Calibration uses the enlarged signal containing $G$. Each proposal is mixed separately with a private fallback to $H$. For a tree that may consult and retain $G$, its probability of outputting $G$ given the artificial reply $1-G$ determines the paired error. We retain the original consultation cost.

\begin{table}[ht]
\centering
\caption{CIFAR-10H recalibration. The initial consultation rate (\%) uses the new fit on 2,000 images. The final rate and class errors (\%) use the calibrated mixture. Weight is the probability of selecting the proposal, with remaining probability assigned to $H$.}\label{tab:recal}
\small
\begin{tabular}{lrrrrrrr}
\toprule
 & & & & \multicolumn{2}{c}{Specified signal} & \multicolumn{2}{c}{Revealed $G$}\\
Policy & Initial rate & Weight & Final rate & Vehicle & Animal & Vehicle & Animal\\
\midrule
Pointer, $X$ only&11.500&0.09428&91.656&0.74827&0.41509&0.77075&0.43457\\
Silent LP&62.170&0.15449&94.156&0.76210&0.42332&0.76210&0.42332\\
Direct, $X$ only&10.144&0.08755&92.133&0.75708&0.41851&0.77670&0.43711\\
Direct, $Z_A$&25.461&0.09464&92.946&0.76336&0.42032&0.77072&0.42407\\
Direct, $G$&32.138&0.10246&93.047&0.76364&0.42368&0.76364&0.42368\\
\bottomrule
\end{tabular}
\end{table}

\paragraph{Using only the signal available to the sender.}
The simple pointer illustrates why calibration can be conservative when it grants the sender extra information. For a mark indicator $M$ and machine error minus human error $\Delta$, integrating over a uniformly sampled human vote gives
\[
 \diff_s^{X}=\pos{\E_s[M\Delta]},\qquad
 \diff_s^{X,G}=\E_s[M\pos{\Delta}].
\]
Since the four positions have identical conditional laws, a sender observing only the position must decide whether to reveal the mark using the average signed loss. Observing $G$ allows separate decisions for the two predictions. Within each class, $G$ fixes the sign of every nonzero change. As in~\eqref{eq:cap}, the maximizing strategy can differ by class even though neither the true label nor the human answer is an input.

In a separate diagnostic, we bound the mean of $M\Delta$ by the same betting procedure at $0.005$ per class, taking the positive part only after constructing the upper bound. The resulting bounds of $0.005751$ and $0.005171$ allow the pointer weight to rise from $0.09428$ to $0.17388$, reducing the consultation rate from $91.66\%$ to $84.61\%$ when the sender sees only $X$. We made this additional comparison after analyzing all 10,000 images. It falls outside the simultaneous family in Table~\ref{tab:recal}.

\section{Sparse passage retrieval on MultiNLI}\label{app:mnli}
How much of a passage address does the verifier need? With 64 reads it can check an entire block of 64 passages, or it can check one reported passage and use the remaining reads elsewhere. We compare both rules on the same passage collections. Each message describes one item.

\paragraph{Items and judgments.}
We pool the matched and mismatched validation sets of MultiNLI~1.0 \citep{williams2018multinli} and retain the 19,647 items with a gold label. Class $S=1$ denotes entailment. We use the second of five recorded judgments for $H$ and repeat the analysis with a majority of the second through fourth judgments, mapping each vote to a binary label first. The respective error rates in classes 0 and 1 are $5.79\%$ and $9.78\%$ for a single vote and $2.20\%$ and $3.57\%$ for the panel. These votes also contribute to the gold label, so the errors measure disagreement with the same crowd's consensus.

The classifier sees only the hypothesis. We fit logistic regression on hashed unigrams and bigrams from the MultiNLI training set and predict entailment at probability $0.38$ or higher. Its class errors are $26.11\%$ and $50.19\%$. We also use the training set to estimate inverse document frequencies for retrieval.

\paragraph{Who can search the collection?}
Within each of five splits, we assign the 6,661 distinct prompts to development (1,050), calibration (3,000) and evaluation (2,611). For each hypothesis we place its premise at a uniform random position among 1,023 distractors sampled without replacement from the other prompts in its partition. The sender can scan all 1,024 cosine similarities. The verifier gains access to a passage and its scores only by inspecting its position. If it had free access to all the similarities, it could reconstruct the nominal report itself.

One read returns $X_j=(c_j,T_j,s_j)$. Here $c_j$ is the TF--IDF cosine similarity between the hypothesis and passage $j$, set to zero below $0.28$. At zero we record $(T_j,s_j)=(-1,0)$. Otherwise the frozen \href{https://huggingface.co/cross-encoder/nli-deberta-v3-xsmall/tree/a150876415327c80daeff35ca6f68f5ed8cf5c24}{\nolinkurl{cross-encoder/nli-deberta-v3-xsmall}} model \citep{he2023debertav3} gives an entailment logit minus the larger of the two other logits, denoted by $v_j$. We use
\[
 T_j=\ind\{v_j\ge0\},\qquad
 s_j=\min\{50,1+\lfloor a_{T_j}|v_j|\rfloor\},\qquad
 (a_0,a_1)=(5.5,8).
\]
The available model snapshot is \texttt{a15087641532} (short revision), with labels contradiction, entailment and neutral in that order. The original scoring script loaded the model by name without pinning the revision. We precompute the scores to evaluate all possible reports offline. A deployed rule would need the model only on inspected passages passing the cosine threshold. The model has been trained on MultiNLI. Across evaluation splits the median number of entries with $s_j\ge25$ per item, averaged within each split, is $0.81$. The median fraction of items with no such entry is $37.55\%$. An item may have several matches.

\paragraph{Messages and omissions.}
Number positions from zero and let $j^*$ be the first maximizer of $c_j$. The sender reports $\lfloor j^*/K\rfloor$ in $\log_2(1024/K)$ bits. The verifier reads all $K$ entries of the indicated block. The silent rule reads the first $K$ positions. At $K=64$ we also transmit $j^*$ in ten bits and sample 63 of the remaining positions uniformly without replacement. The original estimates tabulated in this appendix use one draw per item. For Table~\ref{tab:mnli-main} we leave fitting and calibration unchanged and integrate the evaluation draws. Let $r$ be a score threshold, let $v_*$ be the qualifying score of the addressed passage (or $-1$), and let $n_r$ count the other passages with qualifying score at least $r$. For the best inspected score $V$,
\[
 \Pr(V<r)=\ind\{v_*<r\}\frac{\binom{1023-n_r}{63}}{\binom{1023}{63}}.
\]
Averaging the fitted step function over this distribution gives the exact nominal expectation conditional on the stored records and fitted rule. The conservative risk calculation below is unchanged. With a single vote the median consultation rates for this address rule are $82.79\%$ and $78.33\%$ at the two tolerances. With three votes they are $83.87\%$ and $78.61\%$.

Each rule uses the highest inspected score with $T_j=G$, taking $-1$ if none qualifies. The probability $d_g(v)$ of retaining $G=g$ without consultation is nondecreasing in this score $v$. For a sender who sees $G$, let $v_{\max}$ be the highest qualifying score in the entire collection, again defaulting to $-1$. Both message formats allow the sender to direct the verifier to an entry attaining $v_{\max}$. On disagreements where $G$ errs, the largest possible skip probability is therefore $d_G(v_{\max})$, even for the randomized control. Where $H$ errs, we conservatively allow the sender to withhold all evidence, giving skip probability $d_G(-1)$. This retains any unconditional use of $G$.

The bit counts cover valid addresses only. Withholding all evidence is an extra option in the risk calculation. It can overstate risk if every valid message would expose a useful match, possibly through the random checks. The two schemes thus face the same score extremes in calibration. This comparison cannot measure how much protection against omissions the extra checks would provide if a valid report were compulsory.

\paragraph{Calibration and interpretation.}
For each reporting rule we consider unconditional use of $G$, a cutoff at score 25 and a monotone mixture of cutoffs fitted on development data. The silent family omits the fitted mixture. We add three rank rules per prediction as in Proposition~\ref{prop:cal}. For each class the fixed rules receive $0.002$ each with reporting and $0.003$ each with silence. The ranks receive $0.002$, $0.015$ and $0.002$, giving $\delta=0.05$ separately for each family and setting.

\begin{table}[ht]
\centering
\caption{MultiNLI evaluation across five splits. The ten-bit control with 64 reads uses one draw per item here. Table~\ref{tab:mnli-main} averages over that draw. Consultation rates are medians in percent, with ranges in brackets. Savings are median within-split reductions from silence in percentage points. The two excess columns give maxima across classes and splits in percentage points for the enlarged set of deviations and for nominal reports. The final column replaces the single vote with a three-vote panel and recalibrates the reporting rule.}\label{tab:mnli}
\small\setlength{\tabcolsep}{4pt}
\begin{tabular}{@{}rrrrcrrrr@{}}
\toprule
$\eps$ (\%) & $K$ & Bits & Silent & Report & Savings & Enlarged & Nominal & Panel\\
\midrule
0.5 & 1 & 10 & 98.87 & 82.84 [81.19, 84.58] & 16.03 & 0.488 & 0.245 & 83.92\\
0.5 & 4 & 8 & 98.83 & 82.83 [81.17, 84.58] & 16.00 & 0.488 & 0.245 & 83.89\\
0.5 & 16 & 6 & 98.66 & 82.81 [81.16, 84.57] & 15.85 & 0.488 & 0.245 & 83.86\\
0.5 & 64 & 4 & 97.16 & 82.75 [81.08, 84.54] & 14.32 & 0.488 & 0.245 & 83.81\\
0.5 & 64 & 10 & 97.16 & 82.83 [81.16, 84.52] & 14.20 & 0.488 & 0.245 & 83.90\\
\midrule
1.0 & 1 & 10 & 97.75 & 78.42 [77.66, 79.99] & 19.34 & 0.894 & 0.608 & 78.69\\
1.0 & 4 & 8 & 97.71 & 78.42 [77.64, 79.99] & 19.29 & 0.894 & 0.608 & 78.69\\
1.0 & 16 & 6 & 97.53 & 78.39 [77.63, 79.99] & 19.14 & 0.894 & 0.608 & 78.67\\
1.0 & 64 & 4 & 96.30 & 78.30 [77.54, 79.90] & 18.05 & 0.894 & 0.628 & 78.59\\
1.0 & 64 & 10 & 96.30 & 78.35 [77.64, 79.90] & 18.12 & 0.894 & 0.608 & 78.64\\
\bottomrule
\end{tabular}
\end{table}

With the original single draw per item at $K=64$, subtracting the ten-bit consultation rate from the four-bit rate within each split gives a median of $-0.078$ percentage points (range $[-0.116,0.052]$) at $\eps=0.005$ and $-0.051$ (range $[-0.103,0.076]$) at $\eps=0.010$. Both signs occur at each tolerance. All reporting rules in Table~\ref{tab:mnli} met both empirical limits on all splits for either human benchmark. The silent rule also met both limits with a single vote. With a panel at $K=64$ and $\eps=0.010$, its class-1 excess reached $1.0053$ percentage points on the third split.

Items can share prompts and distractors, and the five splits reuse the same underlying data. The empirical comparisons therefore do not establish population coverage or equivalence of the two message formats. The anonymous score histograms allow \texttt{mnli\_audit.py} to reconstruct the paired differences without access to any passage text.

\section{Numerical verification}\label{app:checks}
\paragraph{Checks for overlapping evidence.}
The program \texttt{incidence.py} enumerates all distinct deterministic skip vectors at a fixed prediction by branching on each possible next read. For the matching, complete graph, cycle and triangles in Section~\ref{sec:examples}, it finds 8, 112, 92 and 84 vectors. At $t=0,10^{-5},10^{-4}$ the direct two-class programs agree with the stated costs to within $10^{-8}$. Separate rational certificates check the primal and dual exposure bounds. The program \texttt{baseline\_audit.py} checks the two signal constructions and averages the 63 additional evaluation reads in Table~\ref{tab:mnli-main} from aggregate counts. The formal checks below concern specific finite arguments. They do not formalize the general sharing result or the proof for overlapping records.

\paragraph{Nonuniform locations.}
The script \texttt{weighted.py} compares the consultation formula in Corollary~\ref{thm:sharp} with 60 single-mark tree LPs on 20 choices of prior and read budget, including the ties in the four-location example. The largest absolute difference was below $2\cdot10^{-15}$. For 18 cases with $q\le4$ it enumerates 55,922 cover and prior combinations before removing redundant sets. It checks minimum exposure and both information endpoints. These finite checks do not establish the joint limit.

\paragraph{Full action flows.}
For each prediction and report, \texttt{solve.py} tracks the records consistent with the verifier's observations and the status of the human answer (unseen, 0 or 1). The root has unit flow, all records and an unseen answer. Each state divides its flow among legal actions. A consultation or inspection passes its share to every possible successor, whereas a terminal action returns a bit. Finding the mark makes further inspection redundant. Until then, the number of eliminated coordinates records the inspection budget used. Each transition either reveals the answer or eliminates a coordinate, so the graph is acyclic.

The flow measures probability over random tapes. There is no factor for the likelihood of an observation because all hidden realizations consistent with a state admit the same incoming paths. Merging such paths preserves terminal probabilities. Sampling actions in proportion to their flow realizes the LP solution, and conversely every mixture of trees induces a feasible flow for the action constraints. The LP weights leaves by joint mass and averages over hidden observations before comparing reports. Its restricted version excludes reversals. We check normalization, independence of the consultation decision from the hidden answer at fixed inputs, cost, class risks, primal feasibility, dual signs, reduced costs and the objective gap.

\paragraph{Unequal accuracies and list channels.}
The script \texttt{boundary.py} compares the five-point hull and its silent restriction with 464 full tree LP solutions for $q=2,3,4$, using positive, negative and zero accuracy gaps and asymmetric blank signals. The largest discrepancy or solver residual is below $8\cdot10^{-12}$. It also enumerates the 809 covers for $q=4,K=2$. For each of the 70 permutation classes it solves the exposure LP and bounds the information minimum using a feasible list distribution and the tangent plane to the convex objective in Appendix~\ref{app:joint}. The largest numerical gap is below $4\cdot10^{-7}$ bits. The three lower boundary vertices agree with Figure~\ref{fig:list}. The same script checks the accuracy perturbation and the two-item example in Appendix~\ref{app:cap}. In addition, \texttt{robust\_budget.py} verifies Corollary~\ref{cor:robust} numerically across 21 small-record ($q=4,K=2$) interval-safe LPs (maximum discrepancy $0$ to solver precision), 36 exact binary-signal realizations, the $q=5,K=2$ bipartite-cover counterexample, and a controlled fixed-$(q,K)$ ($1024,512$) $s$-core communication-cliff sweep across $\lambda\in\{10^{-6},10^{-5},10^{-4}\}$, while \texttt{v6\_theorems.py} checks the closed-form lower bound $\phi_{q,K}$ across 10 exact $s$-core points (error below $3\cdot10^{-16}$), 1,200 random covers, 100 partial-acceptance triples, 90 five-parameter $1/p_{\min}$ instances, 72 product lower-bound instances, and the exact discrete Poisson identity $\E[\Lambda_k^2]=\cosh(4\mu_z\eta^2)$. These finite checks do not establish the limiting arguments.

\paragraph{No-reversal frontier.}
The script \texttt{frontier.py} checks the equal-accuracy case of Proposition~\ref{thm:curve} with 222 labeled-tree comparisons at $q=2,\ldots,5$ and 72 compressed comparisons at $q=1024$. The small grid includes dense and sparse five-state signals, arbitrary blank channels, label permutations by class, full visibility and both laws in 20 learning comparisons with different $q,K,\eps,r$. The large grid includes $K=1,512,1023$. Objective discrepancies and primal and dual errors were all below $3.1\cdot10^{-10}$. These checks recovered the no-reversal coefficient $0.10$ under full visibility. A separate calculation recovered the cost $63/124$ in the two-position comparison.

\paragraph{Checks with reversals.}
With reversals allowed, we considered $q\in\{2,3,4\}$, every $K$ from zero to $q$ and tolerances $\eps\in\{0,0.001,0.0025,0.005,0.01,0.05\}$. At each tolerance we compared three values of $\xi$ ($0,0.02,0.10$), two values of $\theta$ ($0.01,0.06$), full visibility of $G$, and the no-message optimum at $\xi=0.10$. To these 504 cases we added the two unrestricted disagreement examples and 54 tolerances in Theorem~\ref{thm:gap}, namely $i/1000$ for $i=0,\ldots,50$ and $3/620,3/640,1/180$. We separately evaluated the constructive policy using rational weights. The restricted versions of the two disagreement examples, a constant signal, identical judgments and exact two-item checks are in \texttt{audit.py}. The 560 relaxed comparisons have maximum cost error below $2.3\cdot10^{-14}$. The complete grid is in \texttt{theory.json}.

\paragraph{Reduced LP.}
For each row type and prediction in the relaxed model, \texttt{reduced.py} allocates mass to each combination of length and flags in Theorem~\ref{thm:sym}. Since only one branch reaches a terminal action, each branch can use its own simplex scaled by this mass. A binary signal with $K=1$ gives 522 nonnegative variables, 114 equalities and 22 inequalities. We compared the two LPs on 36 additional tables with three signal values. For each interior $(q,K)$ pair with $q=2,3,4$, we generated six tables by normalizing independent exponential entries to sum to one (seed 20261215). We also compared the reduced LP with the formulas in 75 cases at $q=1024$ using $K=1,512,1023$, the three $\xi$ values, $\theta=0.06$, full visibility and allowances $0,0.001,0.0025,0.005,0.05$. We designed these checks after the first grid. Across all 111 comparisons the absolute discrepancies were at most $5.40\times10^{-14}$ and the reduced LP residuals were below $2.03\times10^{-12}$. Under the relaxed action set with full visibility and $\eps=0.001$, the $K=1023$ value is $0.49035950$, lower than the silent value $0.49047852$. The grid with $q\le4$ misses this gain.

\paragraph{Additional identities.}
We checked the fixed marginal tables by summing over the omitted indices for both signal families. We also enumerated the subset channel for $q=2,\ldots,8$, each $1\le K<q$ and $p\in\{K/q,(1+K/q)/2,1\}$. The direct mutual information in these 84 cases agreed with $\tfrac12 d_2(p\Vert K/q)$ to within $10^{-14}$ bits. This enumeration checks the input laws and the channel calculation without simulating asymptotic coding.

\paragraph{Finite communication.}
Using exact fractions, \texttt{rate\_check.py} checks 12,439 record strings, 75,854 rank transformations and 16 small protocols, including 12 pairs $(q,c)$ for which $c$ does not divide $q$. Two controls isolate the effect of following $H$ unconditionally after exhaustion. The checks cover these finite instances. Appendix~\ref{sec:rate} proves the asymptotic result.

\paragraph{Formal scope.}
Using the Lean 4.36.0 standard library, we verified 19 results in \texttt{NormalForm.lean} on the transformation in Section~\ref{sec:excess} and the zero-read case. At fixed prediction, report and tape, the transformed tree returns the same bit for every record and both answers. Its reads follow the original disagreement path, preserving the read budget and distinctness of queries. The file also verifies the zero-read comparisons for finite menus with integer weights on a common denominator. The file \texttt{Proofs.lean} contains seven further lemmas. For deterministic adaptive bit tests, these bound the blank trace length, couple uninspected marks and bound the number of accepted positions on a fixed tape. They also verify the aggregation of a row inequality, the column sum inequality, the signed signal inequality and the algebra of the second bound in Theorem~\ref{thm:gap} over the rationals. 

Six files address the additional finite arguments over the rationals. The file \texttt{Frontier.lean} checks the mixture weights, their cost and risk, and the price comparison giving the second inequality of~\eqref{eq:gain}. In \texttt{Selective.lean} we prove that equality in the range bound with positive range forces a maximizing row to identify one location. The file also checks the excess and cost inequalities behind~\eqref{eq:joint-bound} and their counterparts for partial acceptance. The file \texttt{Covers.lean} verifies that equalizing the response on blanks preserves~\eqref{eq:compact}, derives covers from normalized rows, proves $a\ge t$ and singleton rigidity, and checks the inside-list bound, denominator positivity, $s$-core exposure and star coordinate of Proposition~\ref{prop:envelope}. The file \texttt{Learning.lean} bounds decoding errors on finite lists of pairs, checks the arithmetic of the neighboring tests, and verifies the marginal invariance, cross-class cancellation and risk-to-Hamming inequalities for both the $1/p_{\min}$ and $q\sqrt{|\mathcal Z|}$ lower bounds. Finally, \texttt{RobustBudget.lean} verifies eight lemmas on simplex realizability ($\lambda\le C_{\rm m}\le(1-\Delta)/2$), binary-signal realization, interval monotonicity of normalized menu excess, monotonicity of $C_\lambda$, the worst-case regret decomposition, and feasibility of exposure-$\alpha$ cover mixtures across $[l,u]$. The file \texttt{Weighted.lean} checks five further results over rational lists, including the dual bound with slack, the truncated row inequality, interpolation of the weights at tied probabilities and feasibility of the proposed exposure vector. It takes the threshold split and the relevant endpoint condition as inputs. These eight files leave the probabilistic reductions, entropy inequalities, coding theorems, limit arguments, concentration bounds and numerical solvers outside the formalization.

\section{Relaxing the action restriction}\label{app:free}
How much can the verifier save if it may output either bit at any terminal node? For $0\le\eps\le D$, let $\free$ and $C_{\rm any,silent}$ denote the minimum consultation rates with unrestricted communication and with no message, respectively. Theorem~\ref{thm:direct} still applies, although Section~\ref{sec:excess} need not hold.

\subsection{A lower bound for arbitrary verification trees}
Throughout Appendices~\ref{app:free} and~\ref{app:sym} we use the correctness probabilities of Example 1 and the function $F$ in~\eqref{eq:F}. For an arbitrary signal in this model, let $(A_z,B_z,C_z,D_z)$ be the joint masses of signal $z$ and the four correctness outcomes conditional on a marked record and class. We assume that these vectors agree across marks and classes up to relabeling $z$ within each class. The relabeling serves only to evaluate the constraints separately. The signal on blanks is arbitrary. We use the signed differences
\[
 \gamma_z=B_z-C_z,\quad \nu_z=A_z-D_z,\quad c=\sum_z\nu_z=0.60 .
\]
Since the two disagreement cells have equal mass, $\sum_z\gamma_z=0$. Our bounds depend on two coefficients
\begin{align}
 k_-&=\max_{0\le f\le1}\{f\cdot\gamma:
 0\le f\cdot\gamma\le f\cdot\nu\le c\},\label{eq:minus}\\
 k_+&=\min_{0\le u\le1}\sum_z\pos{(1-u)\gamma_z+u\nu_z}.\label{eq:plus}
\end{align}
The bounds on $f$ apply coordinatewise. Multiplying the signed summands in~\eqref{eq:plus} by any feasible $f_z$ and summing shows $k_-\le k_+$.

\begin{proposition}[Signal bounds]\label{prop:bounds}
For $1\le K<q$ the equal-accuracy model satisfies
\[
 F(k_-)\le\free\le F(k_+),\qquad C_{\rm any,silent}=h(1-\eps/D).
\]
The endpoint claims for $K=0,q$ in Appendix~\ref{app:bits} also hold.
\end{proposition}
\begin{proof}
By Theorem~\ref{thm:direct} it suffices to consider one item. For fixed message row $m$, record $x$ and prediction $b$, we simulate the tree twice, supplying the artificial reply $1-b$ in one simulation and $b$ in the other whenever the verifier consults. The relevant probabilities are
\begin{align*}
 T_b&=\PP(\text{output }b\text{ with reply }1-b),\\
 R_b&=\PP(\text{output }1-b\text{ with reply }b),\\
 J_b&=\PP(\text{skip consultation and output }1-b).
\end{align*}
We suppress $m,x$ and use $T,R,J$ for the averages over a fair $b$. In the simulation with reply $1-b$, the probability of skipping consultation or of consulting and retaining $b$ satisfies
\[
 d_m(x)=T+J,\qquad T\le d_m(x)\le T+R .
\]
This probability bounds the nominal skip probability from above because $G$ is fair given $X$ and the verifier decides whether to consult before observing a reply. The simulation defines a randomized test with at most $K$ reads, even for trees that continue inspecting after consultation.

\paragraph{Excess risk bounds variation across reports.}
For class $s$ the marked excess error mass over following $H$ at signal $z$ equals
\[
 B_z T_{1-s}-C_z T_s + A_z R_s-D_z R_{1-s}.
\]
Using the same rows for corresponding signal labels in the two risk calculations and averaging over classes gives $\gamma_z T+\nu_z R$. On blanks a constant row yields excess $0.10T+0.70R\ge 0.10d_m(0)$. We take the row attaining $w=\max_m d_m(0)$.

For mark $j$, a sender can choose a row attaining $U_j=\max_m d_m(j)$ with probability $f_z$ and one attaining $L_j=\min_m d_m(j)$ otherwise. With $\alpha=f\cdot\gamma$ and $\rho=f\cdot\nu$, the marked excess is at least
\begin{align*}
 &\alpha(T_{\rm hi}-T_{\rm lo})+\rho R_{\rm hi}+(c-\rho) R_{\rm lo}\\
 &\hspace{18mm}\ge\alpha(U_j-L_j).
\end{align*}
The inequality follows from $\rho R_{\rm hi}\ge\alpha J_{\rm hi}$ and $c-\rho\ge0$. Optimizing over $f$ gives, for $W=q^{-1}\sum_j(U_j-L_j)$,
\begin{equation}\label{eq:risk}
 \eps\ge Dw+\frac{k_-}{2}W .
\end{equation}

\paragraph{Inspection limits the gain from variation.}
We couple the blank and all $q$ possible marks using the same prediction and tape. If the test rejects the blank, only a mark at one of the inspected coordinates can change the outcome, so at most $K$ marks pass. If it accepts the blank, at most $q$ pass. Thus each row satisfies
\begin{equation}\label{eq:rowfree}
 \sum_j d_m(j)\le K+(q-K)d_m(0)\le K+(q-K)w .
\end{equation}
To bound $U=\sum_j U_j$, we sum over one maximizing row for each $j$. Retaining its entry $U_j$ and bounding the other entries below by their column minima gives
\[
 U\le K+(q-K)w+(q-1)W,\quad U\le q .
\]
Taking $v=\min\{1-w,(q-1)W/(q-K)\}$ bounds the skip probability by
\[
 \tfrac12 w+U/(2q)\le 1-h+hw+gv .
\]
Equation~\eqref{eq:risk} now implies $Dw+a_{k_-}v\le\eps$. For a single row, $W=0$. At the endpoints, $K=0$ gives $d_m(j)=d_m(0)$ for every $j$, and at $K=q$ the bound $U\le q$ suffices.

\paragraph{Attaining the upper bound.}
In the mixture~\eqref{eq:F} with $k=k_+$, the nominal pointer names the marked coordinate or any valid coordinate on blanks. We modify only the pointer action. Upon finding a mark at the reported coordinate, the verifier reverses $G$ with probability $tu$, where $u$ minimizes~\eqref{eq:plus}. On any other hit it uses $G$. The excess masses at a mark for matching and mismatching reports are, respectively,
\[
 (1-tu)\gamma_z+tu\nu_z,\qquad (1-t)\gamma_z .
\]
Maximizing separately at each $z$ and summing gives $t k_+$, since the mismatch masses sum to zero. Blanks cost no extra risk for this action. The other actions ignore the report, so total worst excess in either class is $Dw+a_{k_+}v$. The nominal cost equals $h-hw-gv$. Setting $v=0$ attains the silent value, including the endpoints.
\end{proof}

\paragraph{The same value for~\eqref{eq:xi}.}
Order the signal labels as $1-s,s$. Then $\gamma=(k,-k)$ and $\nu=(0.29+k,0.31-k)$. Taking $f=(1,0)$ and $u=0$ gives $k_-=k_+=k$. Consequently $\free=\full$ throughout~\eqref{eq:xi}.

\subsection{Where the two bounds separate}\label{sec:gap}
The bounds can separate even for $q=2,K=1$. Consider the following marked signal masses in both classes.
\begin{center}
\begin{tabular}{crrrr}
\toprule
$z$&$A_z$&$B_z$&$C_z$&$D_z$\\
\midrule
1&0.65&0.055&0.045&0.03\\
0&0.05&0.045&0.055&0.07\\
\bottomrule
\end{tabular}
\end{center}
Here $\gamma=(0.01,-0.01)$ and $\nu=(0.62,-0.02)$. The constraint $f\cdot\nu\le 0.60$ gives $k_-=3/310$, attained at $f=(30/31,0)$. The positive part gives $k_+=0.01$.

\begin{theorem}[A strict intermediate frontier]\label{thm:gap}
For this law, $\free=1-z_*/2$, where $z_*$ is the largest $z\in[1/2,2]$ such that, with $w=\pos{z-1}$ and $y=z-w$,
\begin{equation}\label{eq:gap}
\begin{aligned}
 2\eps&\ge 0.10w+(3/310)(2y-1-w),\\
 2\eps&\ge 0.04y-0.03+0.07w .
\end{aligned}
\end{equation}
At $\eps=3/620$ this gives
\[
 F(k_-)=\tfrac12 < \free=\tfrac{125}{248}<\tfrac{63}{124}=F(k_+).
\]
\end{theorem}
The second inequality links a tree's response to a matched hit to its behavior on the other mark with the same random tape. The optimal rule sometimes consults and reverses the reply on a path that nominal reporting never visits. Under no reversal $\kappa=0.01$ and $\full=63/124$, so allowing reversals saves $1/248$ in consultation rate. Appendix~\ref{app:signals} gives a separate pair with identical disagreement statistics and different costs.

\subsection{Proof of the strict intermediate frontier}\label{app:gap}
\begin{proof}[Proof of Theorem~\ref{thm:gap}]
We average a direct policy with the policy that exchanges the two coordinates and the two marked reports. Both policies have the same cost, and convexity of the risk constraints preserves feasibility. The resulting symmetric menu has nominal skip probabilities $w$ on blanks and $y$ on marks. Let $B$ and $L$ denote the class averages of worst excesses conditional on blanks and marks respectively. The maximization separates over records, hence $2\eps\ge B+L$.

Let $d_0=\max_m d_m(0)$ and use subscripts $h,l$ for matching and opposite reports at a fixed mark. Equation~\eqref{eq:rowfree} and symmetry give $d_h+d_l\le1+d_0$, and $d_h\ge y$. The marked range is at least $d_h-d_l$. The first part of the proof of Proposition~\ref{prop:bounds} gives
\[
 B+L\ge 0.10d_0+k_-(2y-1-d_0)\ge 0.10w+k_-(2y-1-w).
\]
The last step uses $d_0\ge w$ and $0.10>k_-$. The bound can be loose because the same row must also specify an action on the other mark.

For the row reporting coordinate 1, we couple the blank, mark 1 and mark 2 using a common tape and prediction and the artificial replies of Proposition~\ref{prop:bounds}. Subscripts $0,h,l$ denote these three records, respectively. Suppose the verifier skips consultation on mark 1 and neither blank event defining $T_0,R_0$ occurs. It must consult on the blank since skipping would trigger one of those events. The paths must therefore diverge at an inspection of coordinate 1 before consultation. With only one inspection, mark 2 produces the blank transcript under either reply, so neither event can occur on mark 2. A union bound gives
\[
 T_l,\ R_l\le 1-y+T_0+R_0\le1-y+10B .
\]
The last step uses the deviation to this row on blanks, and symmetry gives the same bound for the exchanged row. A sender can report a match at signal 1 and the other coordinate at signal 0. Since $T_h+R_h\ge y$, this gives
\[
 L\ge 0.01T_h+0.62R_h-0.01T_l-0.02R_l
 \ge 0.04y-0.03-0.30B.
\]
It follows that $B+L\ge 0.04y-0.03+0.07w$. For fixed $z=w+y$, the two right sides in~\eqref{eq:gap} increase with $w$, with slopes $0.10-3k_-$ and $0.03$. Thus one may replace $w$ by its smallest possible value $\pos{z-1}$ in both necessary inequalities. The fixed-check policy already achieves $z=1/2$.

For any feasible $z$ in the indicated interval with corresponding $w,y$, define $l=1-y+w$, $\Delta=y-l$ and $r=\min\{l,\Delta/62\}$. These quantities are nonnegative, $w\le l$, and $y-w+l=1$. The nominal sender reports the mark when present and an arbitrary coordinate on blanks. The verifier randomizes as follows.
\begin{itemize}
\item With probability $y-w$, it inspects the reported coordinate, using $G$ on a hit and consulting and following $H$ on a miss.
\item With probability $l$, it inspects the other coordinate. On a miss it uses $G$ with conditional probability $w/l$ and otherwise consults and follows $H$. On a hit it consults and returns $1-H$ with conditional probability $r/l$ and otherwise uses $G$. This branch is absent when $l=0$.
\end{itemize}
The blank excess is $0.10w$, and nominal skips are $w,y$. At a mark, $(T_h,R_h)=(y,0)$ and $(T_l,R_l)=(l,r)$. The signal-1 maximum is $0.01y$ since $62r\le\Delta$. The signal-0 maximum is $-0.01l-0.02r$ since $2r\le\Delta$. Both classes therefore have twice their excess equal to
\[
 0.10w+0.01\Delta-0.02r
 =\max\{0.10w+(3/310)\Delta,\ 0.04y-0.03+0.07w\}.
\]
Thus the construction attains the larger of the two bounds. At $\eps=3/620$ the second inequality fixes $z_*=123/124$ while the first allows $z=1$, giving the strict comparison.
\end{proof}

\subsection{Signal and action restrictions}\label{app:signals}
\paragraph{Equal disagreement statistics.}
Both laws use the marked correctness table of Section~\ref{sec:mark} and the blank law of~\eqref{eq:xi}. The table gives the masses for $Z=1$ in each class. Subtracting these from $(0.70,0.10,0.10,0.10)$ gives the masses for $Z=0$.
\begin{center}
\begin{tabular}{lrrrrrr}
\toprule
Law & $A_1$ & $B_1$ & $C_1$ & $D_1$ & $(\nu_1,\nu_0)$ & $k_-=k_+$\\
\midrule
I & 0.09 & 0.07 & 0.03 & 0.01 & $(0.08,0.52)$ & $1/25$\\
II & 0.01 & 0.07 & 0.03 & 0.09 & $(-0.08,0.68)$ & $1/30$\\
\bottomrule
\end{tabular}
\end{center}
Both laws give $\gamma=(0.04,-0.04)$ and agree on the distribution of $(X,G,H,Z)$ because the two agreement cells exchange mass across equally likely classes. They also agree on all disagreements, including which judgment is correct. The bounds in~\eqref{eq:minus}--\eqref{eq:plus} coincide for $f=(1,0)$ and $u=0$ in law I, and for $f=(1,1/6)$ and $u=1/18$ in law II. At $q=4,K=1,\eps=1/60$ the values are $9/16$ and $1/2$. If a verifier must use $G$ when it skips, and must choose from $\{G,H\}$ after consultation, then $J=R=0$ in the simulations. Choosing the higher row whenever $\gamma_z>0$ gives the range bound with coefficient $\sum_z\pos{\gamma_z}=0.04$ regardless of $\nu$. Taking $u=0$ attains this bound, giving $9/16$ for both restricted values.

\paragraph{Full visibility and no side information.}
When $Z=G$, relabeling the marked signal as $1-s,s$ gives $\gamma=(0.10,-0.10)$ and $\nu=(-0.10,0.70)$. The choices $f=(1,1/4)$ and $u=1/8$ give $k_-=k_+=0.075$. Hence the pointer has no value for $q=1024,K=1$ under this law. Under no reversal the coefficient $0.10$ always exceeds the cutoff. For a constant signal both coefficients are zero. Outside the marker family, if $G=H$ almost surely, following $G$ requires neither a message nor consultation.

\paragraph{A separate asymmetric family.}
For the laws of Appendix~\ref{app:partial} with $0\le\theta\le 0.06$, the marked $Z=1$ masses in class $s$ are
\[
 \left(0.35+\theta/2,\ 0.05+\theta/2,\ 0.05-\theta/2,\ 0.06-0.02s-\theta/2\right).
\]
The masses for $Z=0$ are complementary within each marked cell. This family varies a different conditional distribution from~\eqref{eq:xi}. If the sender chooses the high row on $Z=1$ and the low row on $Z=0$ in both classes, the disagreement terms average to $\theta(T_{\rm hi}-T_{\rm lo})$. Each high-row reversal coefficient before the factor $1/2$ is at least $0.29+\theta$, as it subtracts the opposite class's $D_1$ from $A_1$. The analogous low-row coefficient is at least $0.29-\theta$. This gives the lower bound with $k=\theta$. The pointer without reversals has matched and mismatched disagreement masses $\gamma_z$ and $(1-t)\gamma_z$ with $\gamma=(\theta,-\theta)$ in both classes. Thus $F(\theta)$ is exact. Numerical agreement at $\theta=\xi/10$ does not identify the two joint laws.

\section{A second construction for one uniform mark}\label{app:sym}
When the verifier may reverse a judgment, Section~\ref{sec:excess} need not apply. The following construction retains inspections after consultation and covers both action families.

\begin{theorem}[Reduction by position symmetry]\label{thm:sym}
Suppose $X$ is blank or has one mark, both events have positive probability, and conditional on a mark its position is uniform and independent of $(S,G,H,Z)$. For $1\le K<q$, each of $\full$ and $\free$ is the value of an LP whose numbers of variables and constraints are bounded independently of $q,K$ at fixed signal alphabet.
\end{theorem}
\begin{proof}
Averaging the direct menu over simultaneous permutations of actual and reported coordinates, with the same permutations applied to the verifier's inspections, preserves cost by invariance and feasibility by convexity. Only the verifier randomizes in this step. The resulting menu has two types of rows. A report naming a coordinate distinguishes it from the remaining, anonymous coordinates. Under a blank report all coordinates are anonymous. In either case the verifier can inspect anonymous coordinates in a uniformly random order.

Fix a row type and $G$. Once the verifier finds the mark, further reads convey no information, so we can replace the continuation by its terminal action, including consultation if still available. We pad the path of misses to $K$ distinct reads by ignoring any extra observations. If the verifier consults on that path, it makes $d$ reads before consultation and $K-d$ reads afterward, with the latter depending on $H$. Indicators $e$ and $e_b$ specify whether the named coordinate occurs in the prefix or in the suffix for reply $b$, respectively. Both vanish for a blank report. The feasible lengths satisfy
\[
 e+\max_b e_b\le1,\qquad e\le d\le K-\max_b e_b .
\]
Since $K<q$, all such choices are realizable. A verifier that forgoes consultation on the path of misses has $d=K$ and no suffix, but can still consult on a hit.

Suppose the mark is at an anonymous coordinate and the potential answer is $b$. At the start of the row, the probabilities of finding the mark in the prefix and suffix are, respectively,
\[
 (d-e)/m,\qquad (K-d-e_b)/m,
\]
where $m$ counts anonymous coordinates. Conditional on reaching the suffix, the hit probability is $(K-d-e_b)/(m-d+e)$ when the denominator is positive. Multiplying by the probability of a prefix miss gives the second expression. For a mark at the named coordinate the two unconditional probabilities are $e,e_b$, and for a blank both are zero.

Within each segment, a hit on an anonymous coordinate has uniform rank among anonymous reads. After consultation we average terminal actions over those ranks separately for each reply. Before consultation we average the entire action, including whether to consult and how to map each possible reply to an output. This average is independent of the hidden reply. A miss has its own terminal action.

With these actions and flags fixed, including arbitrary legal actions on branches of probability zero, all output and consultation probabilities are affine in $d$. A mixture of the two endpoint lengths thus reproduces every intermediate length. The number of choices of flags, endpoints and terminal actions is bounded independently of $q,K$.

The LP assigns mixture weights to these choices for each row type and prediction. The risk maximum compares two reports on a blank record and three on a marked record (blank, match and mismatch). At fixed $s,z$, every marked position gives the same maximum joint error mass conditional on class. Summing over positions therefore multiplies this maximum by $q$ without merging signal values. The nominal cost uses unconditional record masses, as in~\eqref{eq:lp}.

Conversely, after observing the report type and $G$, the verifier samples the flags, endpoint length and complete terminal maps according to the LP weights. The sample includes both potential suffixes before $H$ is known. The verifier inserts the named coordinate where prescribed and fills the remaining reads in order from a uniform permutation of the anonymous coordinates. If the plan calls for consultation, the observed reply determines the suffix and the terminal map. The probabilities above recover every conditional kernel within the inspection and consultation limits. In the no-reversal program all sampled maps obey the action restriction.
\end{proof}

The timing of a hit matters. In the relaxed model the verifier can reverse a reply it has already observed, and even a miss at an unreported position can be informative. A single hit probability would lose the distinction used in Theorem~\ref{thm:gap}.

\end{document}